\documentclass[10pt,twocolumn,letterpaper]{article}
\PassOptionsToPackage{table}{xcolor}

\usepackage[pagenumbers]{cvpr}
\usepackage[normalem]{ulem}

\definecolor{rwedit}{RGB}{0,135,90}

\newcommand{\fitcolumn}[1]{%
\resizebox{\ifdim\width>\columnwidth\columnwidth\else\width\fi}{!}{#1}}

\usepackage{caption}

\usepackage{graphicx}
\usepackage{multirow}
\usepackage{booktabs, multirow, makecell, xcolor}
\usepackage[table]{xcolor}

\definecolor{wdbest}{RGB}{255,190,196}
\definecolor{wdsecond}{RGB}{255,214,178}
\definecolor{wdthird}{RGB}{255,241,186}

\AtBeginDocument{\addtocontents{toc}{\protect\setcounter{tocdepth}{-10}}}
\makeatletter
\newcommand*\suppl@l@section[2]{%
  \ifnum \c@tocdepth >\z@
    \addvspace{0.8em \@plus 0.5\p@}%
    \@dottedtocline{1}{0em}{2.0em}{\large\textbf{#1}}{\large\textbf{#2}}%
  \fi
}
\newcommand*\suppl@l@subsection[2]{%
  \vskip 0.25em%
  \@dottedtocline{2}{2.0em}{2.6em}{\normalsize #1}{\normalsize #2}%
}
\newcommand{\suppltableofcontents}{%
  \begingroup
    \ifdefined\nolinenumbers\nolinenumbers\fi
    \let\l@section\suppl@l@section
    \let\l@subsection\suppl@l@subsection
    \def\numberline##1{##1\hskip 1em}%
    \@starttoc{toc}%
  \endgroup
}
\newenvironment{supplcontents}{%
  \begingroup
  \ifdefined\nolinenumbers\nolinenumbers\fi
  \par\vspace{0.5em}\noindent
  \hbox to \columnwidth\bgroup
    \hbox to \textwidth\bgroup\hss
      \begin{minipage}[t]{0.95\textwidth}%
      \normalsize
}{%
      \end{minipage}%
    \hss\egroup
  \hss\egroup
  \par\endgroup
}
\makeatother

\definecolor{cvprblue}{rgb}{0.21,0.49,0.74}
\usepackage[pagebackref,breaklinks,colorlinks,allcolors=cvprblue]{hyperref}
\hypersetup{pdfborder={0 0 0}}

\def\confName{CVPR}
\def\confYear{2027}

\title{What if \ldots? Interventional Resimulation of Physical Interactions  from Video}

\author{
Rui Zhang$^{1}$ \quad Yuming Li$^{1}$ \quad Yingbang Zang$^{1}$ \quad Runwu Shi$^{2}$ \quad Jiahang Cao$^{1}$ \\
Mu Nan$^{1}$ \quad Weijian Mai$^{1}$ \quad Dafei Qin$^{1}$ \quad Taku Komura$^{1}$ \quad Andrew F. Luo$^{1,\dagger}$ \\[0.4em]
$^{1}$The University of Hong Kong \qquad $^{2}$Institute of Science Tokyo \\[0.2em]
{\tt\small ruizhang97@connect.hku.hk \quad aluo@hku.hk} \\[0.3em]
{\small \href{https://github.com/kiddoray/UATU}{https://github.com/kiddoray/UATU}}
}

\begin{document}

\maketitle
{\NoHyper\let\thefootnote\relax\footnotetext{$^\dagger$Corresponding author.}\endNoHyper}
\begin{figure*}[!t]
\begin{center}
  \vspace{-1.2em}
  \centering
  \includegraphics[width=0.9\textwidth]{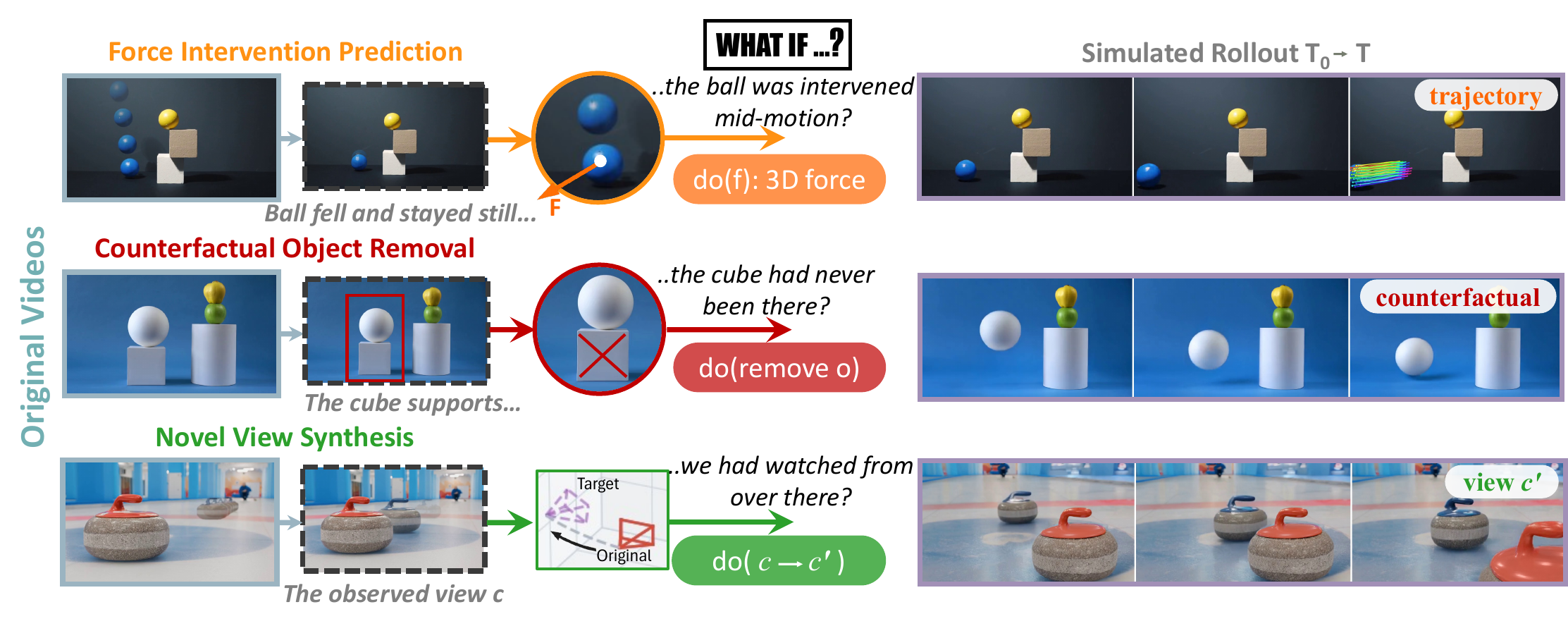}\vspace{-1em}
  \caption{\textbf{Intervention-Guided Physical Interaction Resimulation.} Our model can generate high-fidelity video by conditioning on either a short video clip or a static image, and can perform \uline{force intervention}, \uline{counterfactual object removal}, and \uline{novel view synthesis}. By integrating 3D force vectors or object removal signals into a video clip, we can directly generate the predicted outcomes as video.}
  \label{fig:teaser}
\end{center}
\vspace{-2em}
\end{figure*}

\begin{abstract}

Humans can mentally rewind a physical scene to envision altered outcomes or new viewpoints. Yet existing controllable video models typically steer motion from a static frame or with 2D cues that leave ongoing momentum ambiguous, while physics-based pipelines rely on test-time 3D reconstruction or external simulators. We study physical scene resimulation from video through an end-to-end approach that generates alternative physical outcomes and novel views directly in the video domain. Since real-world ground truth for alternative futures cannot be recorded, we construct a synthetic dataset of video tetrads pairing each dynamic multi-object scene across four settings: the original rollout, a random-time 3D force perturbation, the prior removal of an interacting object, and synchronized novel viewpoints. With this supervision, we propose a framework that couples observed-clip conditioning with explicit control for 3D force intervention and counterfactual object removal, while encoding relative camera poses to re-render full dynamic scenes from new camera views. Extensive benchmarks and human studies demonstrate clear improvements in physical accuracy, counterfactual consistency, and cross-view dynamics, alongside zero-shot generalization to real-world videos. Together, these capabilities provide a video-based interface for exploring alternative outcomes and views of an observed physical scene.
\end{abstract}
\section{Introduction}
\label{sec:intro}

Watching a physical scene unfold naturally invites us to ask \emph{``What if\dots?''} Seeing objects collide and settle, we can mentally rewind the event to envision alternatives: what if a 3D force nudged an object mid-motion, what if a supporting block disappeared, or what if we watched the same interaction from another angle (Fig.~\ref{fig:teaser})? Repurposing content-creation video models~\cite{yang2025cogvideox, wan2025wan, wu2025hunyuanvideo} into world simulators~\cite{brooks2024video, agarwal2025cosmos, ali2025world} requires them to first \emph{perceive} endogenous states from an observed clip, such as ongoing momentum and contact relations, and then \emph{react} to exogenous changes.

Current approaches face a trade-off between physical fidelity and end-to-end generality. On one hand, pipelines that reconstruct 3D geometry or invoke external reasoners and physics engines at test time~\cite{liu2024physgen, chen2025physgen3d, foo2026physical, motamed2026void, yue2026videophysedit} require accurate scene and physical parameter estimation. On the other hand, end-to-end video generators lack a holistic grasp of ongoing 3D interactions: learned controllers~\cite{li2025pisa, gillman2026force, gillman2026goal, narayanan2026phyco, wang2026streaming, chen2026physstream} rely on static-onset training, 2D cues, or velocity, which leave depth forces ambiguous and fail to couple existing momentum with collisions, while camera-controlled models~\cite{bai2025recammaster, park2026redirector, ren2025gen3c} depend on gradual orbits that deform fast interactions when viewpoint jumps.

We bridge this divide through \emph{interventional resimulation of physical interactions from video}, learning end-to-end to generate alternative outcomes and novel views directly in the video domain without 3D reconstruction or simulators at inference. Because real-world videos capture only one factual outcome and existing synthetic benchmarks~\cite{yi2019clevrer, baradel2019cophy} are limited to simple primitives and single views, we construct holistic \emph{video tetrads}~\cite{coumans2016pybullet, greff2022kubric} across multi-object scenarios with diverse interactions~\cite{downs2022google}. Each combines an original video with a \textbf{(1)} random 3D force intervention, \textbf{(2)} the removal of an interacting object, and \textbf{(3)} synchronized stationary novel views under motion-neutral captions. By sharing identical pre-onset frames and omitting motion from text captions, we compel the model to infer causal dynamics directly from visual states and control signals.

With this supervision, we propose a framework called \textbf{UATU} (\textbf{U}nfold \textbf{A}lternative Fu\textbf{tu}res), using a video diffusion transformer~\cite{wan2025wan, jiang2025vace} (Fig.~\ref{fig:arch}). Operating without test-time physics engines or external reasoners, our \emph{intervention branch} conditions on an observed clip and injects encoded 3D force blobs or removal masks into latent channels, composing ongoing momentum with 3D forces and jointly inpainting vanished objects while resimulating downstream collisions. Complementing this, our \emph{reposing branch} conditions on full source-video latents and relative camera poses to directly synthesize novel viewpoints.

Evaluations across twin-paired synthetic benchmarks, natural videos, and human studies show that our model is the only evaluated method to achieve positive causal adherence (Response Ratio) on both force intervention and counterfactual removal, while improving dynamic reposing fidelity and generalizing zero-shot to real videos. Together, these capabilities provide a unified video interface for exploring alternative outcomes and views of observed physical interactions.
\begin{figure*}[t!]
  \centering
  \vspace{-1.2em}\includegraphics[width=\textwidth]{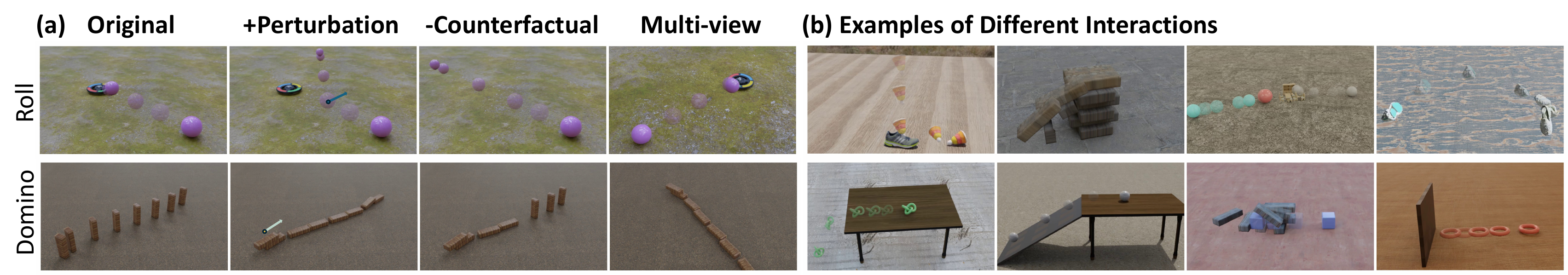}
  \caption{\textbf{Illustration of our simulator-generated video alternatives.} We use Bullet and Kubric/Blender to generate a dataset of physical videos. \textbf{(a)} Each video includes three alternatives, with force perturbation, counterfactual object removal, and novel view renders. \textbf{(b)} We include diverse scenarios that encompass complex interactions.}
  \label{fig:data_construction}
\end{figure*}

\section{Related Work}
\label{sec:related}

\noindent\textbf{Learning Physical Dynamics from Visual Observations.}
Predicting scene evolution is a classic testbed for intuitive physics~\cite{battaglia2013simulation,lerer2016learning}, studied via explicit-state graph networks~\cite{battaglia2016interaction,chang2016compositional,li2018learning,sanchez2020learning,pfaff2020learning,allen2022learning}, ODEs~\cite{yuan2024egode,li2025neural}, and transformers~\cite{yu2024learning,dou2026rigidformer,chen2026physiformer}.
Other works infer dynamics through inverse graphics~\cite{wu2015galileo,wu2017learning}, visual encoders~\cite{watters2017visual,li2020visual,zhu2024latent,garcia2025learning,wang2026physics}, latent slots or particles~\cite{engelcke2019genesis,locatello2020object,wu2022slotformer,daniel2026latent}, and trajectory or kinematic forecasters~\cite{fragkiadaki2015learning,soraki2026objectforesight,thakkar2026forecasting,boduljak2026happens,zhang2026trajloom,zhang2026molmomotion,baumann2026envisioning,stracke2026learning}, while pixel-level predictors span recurrent/ODE~\cite{finn2016unsupervised,villegas2017decomposing,babaeizadeh2017stochastic,denton2018stochastic,park2021vid,babaeizadeh2021fitvid,wang2022predrnn,xu2023controllable} and masked-transformer or diffusion models~\cite{voleti2022mcvd,hoppe2022diffusion,harvey2022flexible,gupta2022maskvit,yu2023magvit,yan2023temporally,li2026learning}.
Alongside synthetic generators~\cite{greff2022kubric}, benchmarks assess outcome prediction~\cite{bakhtin2019phyre,bear2021physion,tung2023physion++}, violation detection~\cite{riochet2018intphys,piloto2022intuitive,bordes2025intphys}, and counterfactual reasoning~\cite{yi2019clevrer,chen2021grounding,ding2021attention,ding2021dynamic}.
Notably, CoPhy~\cite{baradel2019cophy} alters initial configurations to predict counterfactual outcomes, while CWM~\cite{venkatesh2024understanding} probes dynamics via masked counterfactual prompting.
Building on these foundations, we treat an observed clip as the implicit state of a pretrained video generator for interventional multi-view resimulation.

\noindent\textbf{Video Generative Models as World Simulators.}
Built on Diffusion Transformers~\cite{peebles2023scalable} and flow matching~\cite{lipman2022flow}, large video models~\cite{hacohen2024ltx,yang2025cogvideox,wan2025wan,wu2025hunyuanvideo} enable video-based world simulation~\cite{brooks2024video,agarwal2025cosmos,ali2025world}, though benchmarks~\cite{meng2024towards,kang2024far,bansal2025videophy,motamed2026generative,bansal2026videophy,yuan2026likephys,gu2026phyworldbench,jain2026rigidbench,ku2026phyprobe} and probing studies~\cite{garrido2025intuitive,joseph2026interpreting,esmati2026invisible,punzo2026video,li2026video} show that visual realism alone does not guarantee physical fidelity.
Recent works improve physical plausibility via curated post-training~\cite{li2025pisa,wang2026wisa,wu2026motion}, representation alignment~\cite{zhang2026videorepa,chen2026towards,satish2026physvideogenerator,lin2026mmphysvideo,shen2026phantom,wang2026prophy}, reward or preference tuning~\cite{ji2025physmaster,yuan2025improving,wang2025physcorr,le2025gravity,cai2026phygdpo,zhang2026physrvg,zhao2026phyworld}, and LLM/VLM planning~\cite{xue2025phyt2v,yang2025vlipp}, focusing primarily on passive rollouts rather than causal interventions on ongoing interactions.

\noindent\textbf{Physically Controllable Video Generation.}
Control adapters~\cite{zhang2023adding,akkerman2025interdyn} inject interactive dynamics into video models: Force Prompting~\cite{gillman2026force} and related methods condition image-to-video generation on force maps, masks, velocity cues, or goal forces~\cite{romero2025learning,wang2026streaming,chen2026physstream,gillman2026goal}, while PhyCo~\cite{narayanan2026phyco}, OrthoPhys~\cite{wang2026orthophys}, and NewtonGen~\cite{yuan2026newtongen} incorporate physical attributes, orthogonal-view geometry, or neural Newtonian dynamics.
However, methods that start from a single image or text can not observe ongoing momentum from a video clip, and 2D or text cues can leave depth forces ambiguous (\cref{fig:force}(b)).
Trajectory-guided models~\cite{wang2024motionctrl,burgert2025go,geng2025motion,zhang2025tora,xiao2025trajectory,gu2025diffusion,wang2025ati,chu2026wan} steer motion via prescribed warps or tracks, whereas simulator-in-the-loop pipelines~\cite{xie2024physgaussian,liu2024physgen,zhang2024physdreamer,chen2025physgen3d,li2025wonderplay,tan2026physmotion,foo2026physical,wang2026physctrl,liu2026realwonder,li2026gaussian} couple generators with explicit physics solvers through 3D reconstruction and physical parameter estimation.
For editing, video erasing~\cite{zhou2023propainter,dong2026streamerase}, visual side-effect removal~\cite{lee2025generative,miao2026rose}, unified editors~\cite{jiang2025vace,yang2025unified,ju2026editverse}, and track-based editors~\cite{burgert2026motionv2v,lee2026generative} target appearance or prescribed motion, while counterfactual pipelines like VOID~\cite{motamed2026void} and VideoPhysEdit~\cite{yue2026videophysedit} leverage external VLMs or multi-stage simulation.
Instead, we model 3D forces, counterfactual removal, and novel-view replay end-to-end from an observed clip.

\noindent\textbf{Camera-Controlled Re-rendering of Dynamic Scenes.}
Camera-controlled generators inject viewpoints via extrinsics or Pl\"ucker embeddings~\cite{wang2024motionctrl,he2024cameractrl,liu2026omnidirector}, camera/ray positional encodings~\cite{li2026cameras,zhang2026unified,yin2026raype}, or warp priors~\cite{yu2024viewcrafter,ren2025gen3c,wang2026warp,wang2026h}.
For video-to-video re-rendering, geometry-guided methods condition on lifted depth, tracks, or 3D/4D geometric priors~\cite{zhang2025recapture,yu2025trajectorycrafter,hu2025ex,xie2026lavr,lin2026vista4d,liu2026mocam,chen2026full,qiao2026track2view,wizadwongsa2026sierpinskicam}, while geometry-free models learn direct mappings from multi-view data~\cite{van2024generative,bai2025recammaster,park2026redirector}, with extensions to space-time decoupling~\cite{huang2025spacetimepilot,wang2026bullettime}, joint camera-object control~\cite{zhang2026symphomotion,meng2026orthomotion,cao20264director}, and multi-view or multi-shot 4D generation~\cite{wu2025cat4d,wang20254real,wang2026multishotmaster}.
Complementing spatial and multi-view datasets~\cite{bai2025recammaster,bai2025syncammaster,zhou2025omniworld,wang2026spatialvid} and physics-aware novel-view benchmarks~\cite{kim2026physgaia}, we train on paired multi-object interactions to replay consistent dynamics from novel views.

\section{Method}
\label{sec:method}

\begin{figure*}[t]
  \centering
  \vspace{-1em}\includegraphics[width=0.9\textwidth]{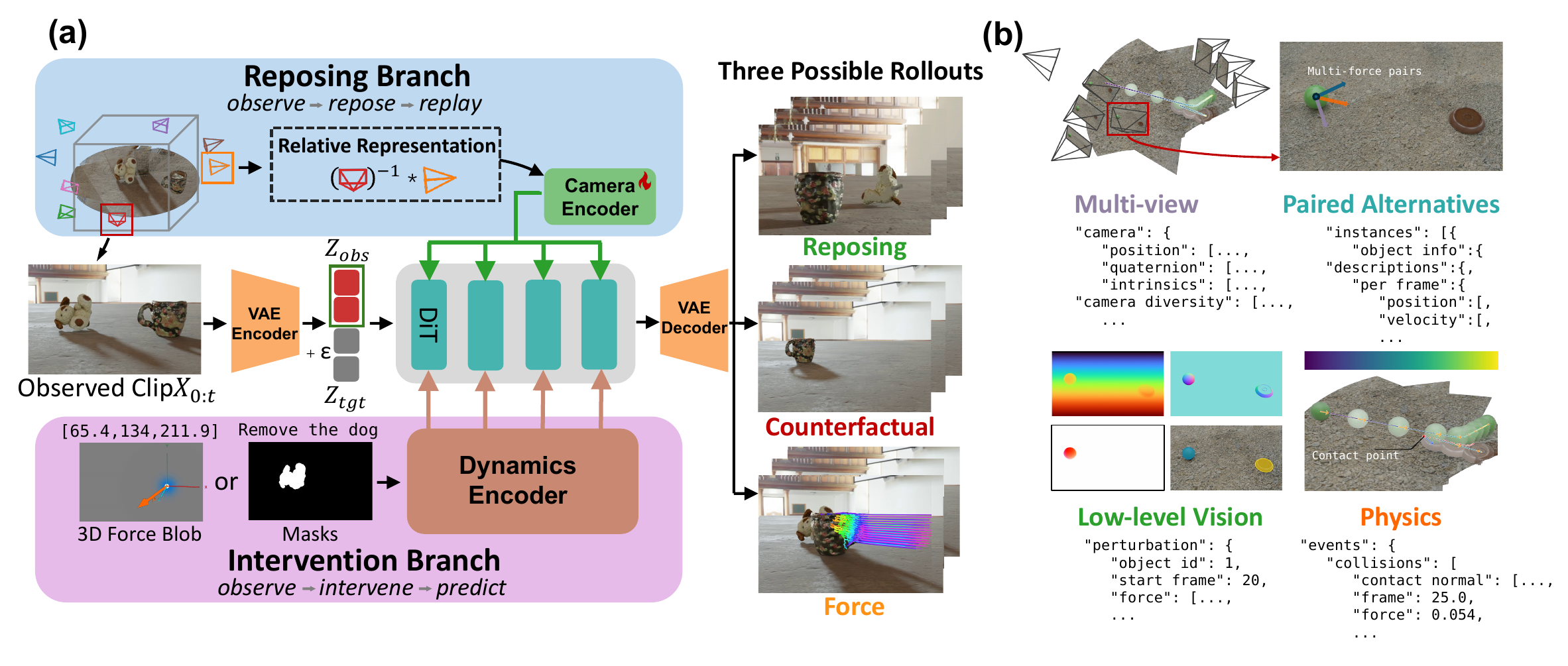}
  \vspace{-2.0em}\caption{\textbf{Our model and dataset.} \textbf{(a)} Our UATU model supports three inputs, including \textbf{view transform} which transforms an entire video sequence, and \textbf{counterfactual removal} \& \textbf{force perturbation} which only affect future frames. \textbf{(b)} We densely annotate our simulations. Including the relative camera transforms; object position/velocity; dense labels including material intrinsics, normal, depth, segmentation, optical flow; as well as object interactions. This yields a dataset capable of supporting future exploration by other researchers.}
  \label{fig:arch}
\end{figure*}

In this section, we first describe the construction of paired supervision via synthetic video tetrads (\cref{sec:method_data}).
We then formalize interventional video resimulation within a unified latent diffusion transformer (\cref{sec:method_problem}), instantiating 3D force prediction (\cref{sec:method_force}), counterfactual object removal (\cref{sec:method_counterfactual}), and direct novel-view reposing (\cref{sec:method_reposing}), followed by our training objectives (\cref{sec:method_loss}).

\subsection{Generating Video Tetrads via Simulation}
\label{sec:method_data}

\noindent\textbf{Limitations of Existing Datasets.}
Existing synthetic physics and controllable generation datasets provide only
partial supervision of physical interactions. Passive dynamics datasets
\cite{yi2019clevrer,li2025pisa} do not include interventions, while
force-controllable datasets
\cite{gillman2026force,narayanan2026phyco,wang2026streaming} typically apply
2D image-plane forces to static initial frames and simple primitives.
Counterfactual datasets
\cite{baradel2019cophy,motamed2026void} provide single-view removal pairs
with limited object diversity, and existing multi-camera video datasets
largely focus on static scenes or gentle human motion
\cite{bai2025recammaster}. None provides coupled supervision of ongoing
momentum, 3D force interventions, counterfactual object removal, and
synchronized multi-view dynamics within the same scene.

\noindent\textbf{Video from Simulation.}
To fill this gap, we construct a dataset of \emph{video tetrads} using
Kubric/Blender~\cite{greff2022kubric} and the PyBullet physics engine
\cite{coumans2016pybullet}. The dataset spans 12 physical scenarios and
contains more than 20K videos (\cref{fig:data_construction}). Objects are
sampled from Kubric primitives and Google Scanned Objects (GSO)
\citep{downs2022google}, with randomized HDRI lighting for visual diversity.
For each shared scene seed and initial state, we generate four coupled
settings:
\begin{enumerate}
    \item \textbf{Original rollout.}
    The scene evolves passively from its initial object poses and velocities.
    \item \textbf{3D force-intervened rollout(s).}
    Starting from the same initial state, we apply a 3D force to a target
    object at a random onset frame $t_0$. The intervened and original videos
    are identical up to frame $t_0-1$; multiple force directions are sampled
    to produce diverse outcomes.
    \item \textbf{Counterfactual rollout.}
    We remove a key interacting object before simulation and rerun the scene
    from the same initial state and camera, isolating the downstream effects
    of its absence.
    \item \textbf{Synchronized multiview rollouts.}
    We render the same simulation simultaneously from 8 or 12 stationary
    cameras surrounding the shared scene.
\end{enumerate}

\noindent\textbf{Dense Annotations.}
Each scene is accompanied by physical and visual annotations, including
per-frame object positions, velocities, and orientations, material properties,
camera parameters, collision events, and perturbations. We also
provide pixel-level instance masks, depth, surface normals, and optical flow
(\cref{fig:arch}(b)). Following PISA~\cite{li2025pisa}, captions are generated
from motion-neutral templates describing only object identities, scene
layout, and ground type. They omit force and outcome information, encouraging
the model to infer dynamics from the observed visual states and control
signals rather than textual motion hints.
\subsection{Problem Formulation}
\label{sec:method_problem}
Let $\mathbf{X} = (\mathbf{X}_0, \dots, \mathbf{X}_{T{-}1}) \in \mathbb{R}^{T \times H \times W \times 3}$ denote an RGB video of $T$ frames at spatial resolution $H \times W$ depicting multi-object physical interactions.
Given an observed video clip $\mathbf{X}_{\text{obs}} = \mathbf{X}_{0:N_{\text{obs}}-1} \in \mathbb{R}^{N_{\text{obs}} \times H \times W \times 3}$ of $N_{\text{obs}}$ frames ($1 \le N_{\text{obs}} \le T$) that implicitly encodes endogenous scene states such as object geometry, velocity, and contact relations, as well as an intervention query $\mathbf{q}$, our goal is to synthesize the corresponding resimulated rollout $\hat{\mathbf{Y}} = (\hat{\mathbf{Y}}_0, \dots, \hat{\mathbf{Y}}_{T{-}1}) \in \mathbb{R}^{T \times H \times W \times 3}$ from the conditional distribution $p_\theta(\mathbf{Y} \mid \mathbf{X}_{\text{obs}}, \mathbf{q})$. Note that for force perturbations, the pre-force frames are unchanged.

Rather than recovering explicit 3D geometry or invoking a physics engine at test time, we parameterize $p_\theta$ directly in the latent space of a pretrained video Diffusion Transformer (DiT) $f_\theta$~\cite{peebles2023scalable,wan2025wan} (\cref{fig:arch}(a)).
Within this unified generative framework, we model different \emph{what-if} queries by instantiating different conditioning pairs $(\mathbf{X}_{\text{obs}}, \mathbf{q})$: spatio-temporal physical interventions inject pixel-aligned latent controls through a dynamics encoder~\cite{jiang2025vace}, whereas viewpoint queries inject source-view latents and relative camera poses through a per-block camera encoder.

\subsection{3D Force Guided Video Perturbations}
\label{sec:method_force}

Given an observed video prefix $\mathbf{X}_{\text{obs}} = \mathbf{X}_{0:t_0-1}$ ($1 \le t_0 < T$, which reduces to single-frame conditioning when $t_0 = 1$) and an external 3D force $\mathbf{q} = (\mathbf{f}, t_0)$ applied to a target object at onset frame $t_0$, the model predicts the post-intervention future $\hat{\mathbf{Y}}_{t_0:T{-}1}$.

\noindent\textbf{3D-Aware Force Blob.}
Prior force-controlled generators~\cite{gillman2026force,wang2026streaming} represent forces as 2D vectors in the image plane, discarding depth components.
Instead, we express $\mathbf{f} = (f_x, f_y, f_z)^\top \in \mathbb{R}^3$ directly in the \emph{camera coordinate frame}, matching how users naturally specify forces on real videos.
Starting at $t_0$, we encode the mass-normalized 3D force as a dense, pixel-aligned RGB control video $\mathbf{B} \in \mathbb{R}^{T \times H \times W \times 3}$ (with 127 representing no force) by placing an isotropic 2D Gaussian at the target object's projected center with an \emph{object-adaptive radius} proportional to its visible area; over an extended temporal window, the Gaussian softly fades so brief forces survive temporal VAE compression (Suppl.~\ref{suppl:repr}).
Crucially, $\mathbf{B}$ depends only on the instantaneous force and camera geometry, never on future trajectories or prior velocity. This forces the model to internally compose ongoing momentum with the 3D force.

\noindent\textbf{Unmasked Latent Conditioning.}
We inject the force signal by  training a video inpainting adapter~\cite{jiang2025vace} as our dynamics encoder. 
We indicate regions to synthesize with a binary mask $\mathbf{M} = (\mathbf{M}_0, \dots, \mathbf{M}_{T{-}1}) \in \{0, 1\}^{T \times H \times W}$, where $0$ marks observed frames ($t < t_0$) and $1$ marks target frames to generate ($t \ge t_0$).
The VAE encodes the observed frames into $\mathbf{z_{obs}} = \mathcal{E}(\mathbf{X} \odot (1 - \mathbf{M}))$ (where $\odot$ denotes element-wise multiplication), and $\mathbf{M}$ is downsampled to the latent grid as $\mathbf{m}_{\text{lat}}$.
We augment these features by encoding $\mathbf{B}$ with the same frozen VAE \emph{without} masking by $\mathbf{M}$:
\begin{equation}
  \mathbf{C}_{\text{dyn}} = \big[\mathbf{z}_{\text{obs}} \,\|\, \mathcal{E}(\mathbf{B}) \,\|\, \mathbf{m}_{\text{lat}}\big],
  \label{eq:vace_context}
\end{equation}
where $\|$ denotes channel-wise concatenation.
The dynamics encoder maps $\mathbf{C}_{\text{dyn}}$ into residual tokens added to the DiT blocks.
Keeping $\mathbf{B}$ unmasked preserves the force onset across the observed-to-predicted boundary so the model perceives the cause alongside observed context before predicting its effect, without extra encoders.

\subsection{Counterfactual Object Removal}
\label{sec:method_counterfactual}

Given an observed prefix $\mathbf{X}_{\text{obs}} = \mathbf{X}_{0:N_{\text{obs}}-1}$ of $N_{\text{obs}}$ pre-interaction frames and a binary mask sequence $\mathbf{q} = \mathbf{M}^{\text{del}} \in \{0, 1\}^{N_{\text{obs}} \times H \times W}$ defining an interacting object to delete, the model synthesizes the full counterfactual rollout $\hat{\mathbf{Y}}_{0:T{-}1}$ in which the target object and its shadows are absent and surviving objects follow the altered physical interactions.

\noindent\textbf{Unified Spatio-Temporal Masking.}
Unlike pipelines that chain external VLMs or per-scene 3D reconstruction to infer counterfactuals~\cite{motamed2026void,yue2026videophysedit}, we cast object removal directly into the same dynamics interface (\cref{eq:vace_context}).
Let $\mathbf{M}^{\text{temp}} \in \{0, 1\}^{T \times H \times W}$ denote the temporal prediction mask ($0$ for $t < N_{\text{obs}}$ and $1$ for $t \ge N_{\text{obs}}$).
We form the unified mask via element-wise union,
\begin{equation}
  \mathbf{M} = \max\big(\mathbf{M}^{\text{temp}},\, \mathbf{M}^{\text{del}}\big),
  \label{eq:cf_mask}
\end{equation}
paired with a null force video ($\mathbf{B} = \mathbf{0}$).
Substituting $(\mathbf{M}, \mathbf{B}=\mathbf{0})$ into \cref{eq:vace_context} erases the removed object across the observed prefix ($\mathbf{X} \odot (1 - \mathbf{M})$) while leaving surviving objects' initial motion intact, training the model end-to-end to jointly inpaint the missing object and resimulate downstream consequences.

\begin{table*}[t]
\centering
\caption{\textbf{Quantitative Evaluation of Dynamics.} We evaluate force-intervened generation and counterfactual editing using trajectory accuracy, intervention response, and motion-mask overlap. \textbf{Target} denotes the perturbed objects for force control and the affected objects for counterfactual editing, while \textbf{all} denotes the full set of evaluated objects in each task. The best (red) and second-best (orange) results are highlighted within each task.}
\label{tab:wan_dynamics}
\begingroup
\setlength{\tabcolsep}{4pt}
\renewcommand{\arraystretch}{1.12}
\resizebox{0.8\textwidth}{!}{%
\begin{tabular}{@{}l cccc cc ccc@{}}
\toprule
\multirow{2}{*}{Method} & \multicolumn{4}{c}{Trajectory} & \multicolumn{2}{c}{Intervention Response} & \multicolumn{3}{c}{Motion Masks} \\
\cmidrule(lr){2-5} \cmidrule(lr){6-7} \cmidrule(lr){8-10}
 & \makecell{ATE (target)\\$\downarrow$} & \makecell{ATE (all)\\$\downarrow$} & \makecell{ATE PISA\\(target) $\downarrow$} & \makecell{Chamfer\\(target) $\downarrow$} & \makecell{Response ratio\\(target) $\uparrow$} & \makecell{Response ratio\\(all) $\uparrow$} & \makecell{Spatial\\IoU $\uparrow$} & \makecell{Spatio-temp.\\IoU $\uparrow$} & \makecell{Weighted\\IoU $\uparrow$} \\

\midrule
\multicolumn{10}{l}{\textbf{(a) Force intervention prediction}} \\
\midrule
Force Prompting & 0.371 & 0.195 & 0.092 & 0.251 & -0.177 & -0.083 & \cellcolor{wdsecond}0.534 & 0.368 & 0.390 \\
StreamForce & \cellcolor{wdsecond}0.368 & \cellcolor{wdsecond}0.186 & 0.090 & 0.248 & -0.110 & -0.022 & 0.528 & 0.286 & \cellcolor{wdsecond}0.397 \\
PhyCo & 0.403 & 0.233 & 0.108 & 0.298 & -0.239 & -0.155 & 0.487 & \cellcolor{wdbest}0.501 & 0.374 \\
VACE & 0.372 & 0.226 & \cellcolor{wdsecond}0.074 & \cellcolor{wdsecond}0.193 & \cellcolor{wdsecond}-0.089 & \cellcolor{wdsecond}-0.018 & 0.446 & 0.310 & 0.320 \\
\textbf{Ours} & \cellcolor{wdbest}\textbf{0.278} & \cellcolor{wdbest}\textbf{0.174} & \cellcolor{wdbest}\textbf{0.070} & \cellcolor{wdbest}\textbf{0.183} & \cellcolor{wdbest}\textbf{0.137} & \cellcolor{wdbest}\textbf{0.134} & \cellcolor{wdbest}\textbf{0.543} & \cellcolor{wdsecond}\textbf{0.421} & \cellcolor{wdbest}\textbf{0.415} \\
\midrule
\multicolumn{10}{l}{\textbf{(b) Counterfactual object removal}} \\
\midrule
VACE & 0.434 & 0.426 & 0.106 & \cellcolor{wdsecond}0.285 & \cellcolor{wdsecond}-0.004 & \cellcolor{wdsecond}-0.004 & 0.327 & 0.201 & 0.220 \\
VOID & \cellcolor{wdsecond}0.340 & \cellcolor{wdsecond}0.333 & \cellcolor{wdsecond}0.102 & 0.298 & -0.874 & -0.874 & \cellcolor{wdsecond}0.468 & \cellcolor{wdbest}0.495 & \cellcolor{wdsecond}0.357 \\
\textbf{Ours} & \cellcolor{wdbest}\textbf{0.219} & \cellcolor{wdbest}\textbf{0.217} & \cellcolor{wdbest}\textbf{0.061} & \cellcolor{wdbest}\textbf{0.139} & \cellcolor{wdbest}\textbf{0.307} & \cellcolor{wdbest}\textbf{0.307} & \cellcolor{wdbest}\textbf{0.493} & \cellcolor{wdsecond}\textbf{0.459} & \cellcolor{wdbest}\textbf{0.367} \\
\bottomrule
\end{tabular}%
}
\endgroup
\end{table*}

\subsection{Direct Video Reposing}
\label{sec:method_reposing}

Given the full source video $\mathbf{X}_{\text{obs}} = \mathbf{X}^{(A)}_{0:T{-}1}$ recorded from a fixed camera $A$ and a relative target pose $\mathbf{q} = \mathbf{P}_{A\to C} = \mathbf{T}_A^{-1}\mathbf{T}_C \in \mathrm{SE}(3)$ (where $\mathbf{T}_A, \mathbf{T}_C \in \mathrm{SE}(3)$ are camera-to-world extrinsics), the model synthesizes $\hat{\mathbf{Y}}^{(C)}_{0:T{-}1}$ replaying the identical physical events from novel viewpoint $C$.

\noindent\textbf{Direct Reposing vs.\ Moving-Camera Interpolation.}
Existing camera-controlled video models~\cite{bai2025recammaster,park2026redirector,ren2025gen3c} typically follow a \emph{smooth camera orbit} from camera $A$ at $t=0$ to camera $C$ at $t=T{-}1$, relying on frame-to-frame pixel continuity anchored at frame~$0$.
In contrast, \emph{direct reposing} jumps immediately to viewpoint $C$ across all frames ($t=0, \dots, T{-}1$), breaking smooth interpolation and requiring 3D spatial reasoning to outpaint unseen regions and synchronize multi-object dynamics from frame~$0$.

\noindent\textbf{Shared Temporal RoPE and Role-Aware Conditioning.}
Let $\mathbf{z}_A = \mathcal{E}(\mathbf{X}^{(A)})$ denote the clean observed view latent and $\mathbf{z}_\sigma^C$ the noisy target view latent at diffusion noise level $\sigma \in [0, 1]$.
Patchifying and concatenating both latents along time forms a token sequence $[\mathbf{x}_\sigma^C;\, \mathbf{x}^A]$ spanning $2T'$ latent frames.
Standard concatenation~\cite{bai2025recammaster} assigns sequential temporal Rotary Position Embeddings (RoPE) ($0, \dots, 2T'{-}1$), which treats the observed clip as a temporally delayed continuation. 
We therefore use \emph{Shared Temporal RoPE}, assigning identical temporal indices $(0, \dots, T'{-}1)$ to aligned target and source frames while keeping spatial RoPE unchanged.
To disambiguate viewpoints at shared timestamps, a per-block linear camera encoder projects the flattened $3\times 4$ pose of $\mathbf{P}_{A\to C}$ onto target tokens and the $3\times 4$ identity pose $\mathbf{I}_{3\times 4}$ onto source tokens, summed with two learnable \emph{role embeddings} ($\mathbf{e}_{\text{tgt}}, \mathbf{e}_{\text{obs}}$).
During training, we also sample \emph{identity pairs} ($A = C$, $\mathbf{P}_{A\to A} = \mathbf{I}_{3\times 4}$) with probability $p_{\text{id}} = 0.1$ to anchor exact motion and appearance preservation.

\subsection{Training Objectives}
\label{sec:method_loss}
Aside from standard flow matching supervision, we add two auxiliary losses.
Full architectural and ablation details are provided in Suppl.~\ref{suppl:train}.

\noindent\textbf{Object-State Proxy Supervision.}
Supervised solely by RGB latent velocity $\mathcal{L}_{\text{flow}}$, the dynamics encoder can act as a shallow appearance residual rather than explicitly tracking perturbed objects, leading to shape drift under rapid motion.
Inspired by diffusion feature alignment~\cite{zhang2026videorepa}, we attach a lightweight training-only MLP head to intermediate dynamics-encoder tokens to decode soft occupancy probabilities $\hat{\mathbf{p}}_k \in [0, 1]^{H' \times W'}$ of the forced object over unobserved future latent frames $k \in \mathcal{K} \subset \{0, \dots, T'{-}1\}$, supervised against spatially pooled ground-truth silhouettes $\mathbf{S}_k \in [0, 1]^{H' \times W'}$:
\begin{equation}
  \mathcal{L}_{\text{proxy}} = \frac{1}{|\mathcal{K}|} \sum_{k \in \mathcal{K}} \big(\mathcal{L}_{\text{BCE}}(\hat{\mathbf{p}}_k, \mathbf{S}_k) + \mathcal{L}_{\text{Dice}}(\hat{\mathbf{p}}_k, \mathbf{S}_k)\big),
  \label{eq:proxy_loss}
\end{equation}
combining binary cross-entropy $\mathcal{L}_{\text{BCE}}$ and soft Dice loss $\mathcal{L}_{\text{Dice}}$. We observe that this improves force accuracy in the model (\cref{tab:ablation}).

\noindent\textbf{Multi-Source Agreement.}
Single-source reposing can hallucinate implausible motion when objects are occluded in source view $A$.
Leveraging our multiview tetrads, with probability $p_{\text{msa}}$ we draw a second distinct source view $B \notin \{A, C\}$ and run two forward passes on the \emph{same} noisy target $\mathbf{z}_\sigma^C$ and noise level $\sigma$ to obtain velocity predictions $\hat{\mathbf{v}}_A$ and $\hat{\mathbf{v}}_B$.
Because their single-step clean estimates $\hat{\mathbf{z}}_C^{(A)} = \mathbf{z}_\sigma^C - \sigma\hat{\mathbf{v}}_A$ and $\hat{\mathbf{z}}_C^{(B)} = \mathbf{z}_\sigma^C - \sigma\hat{\mathbf{v}}_B$ naturally align in target view $C$, penalizing their discrepancy requires no geometric reprojection:
\begin{equation}
  \mathcal{L}_{\text{MSA}} = \mathbb{I}\big[\sigma \in [\sigma_{\min}, \sigma_{\max}]\big]\,\sigma^2 \big\|\hat{\mathbf{v}}_A - \hat{\mathbf{v}}_B\big\|_2^2,
  \label{eq:msa_loss}
\end{equation}
where $\mathbb{I}[\cdot]$ restricts agreement to intermediate noise levels $[\sigma_{\min}, \sigma_{\max}]$.

\begin{figure*}[t]
  \centering
  \includegraphics[width=\textwidth]{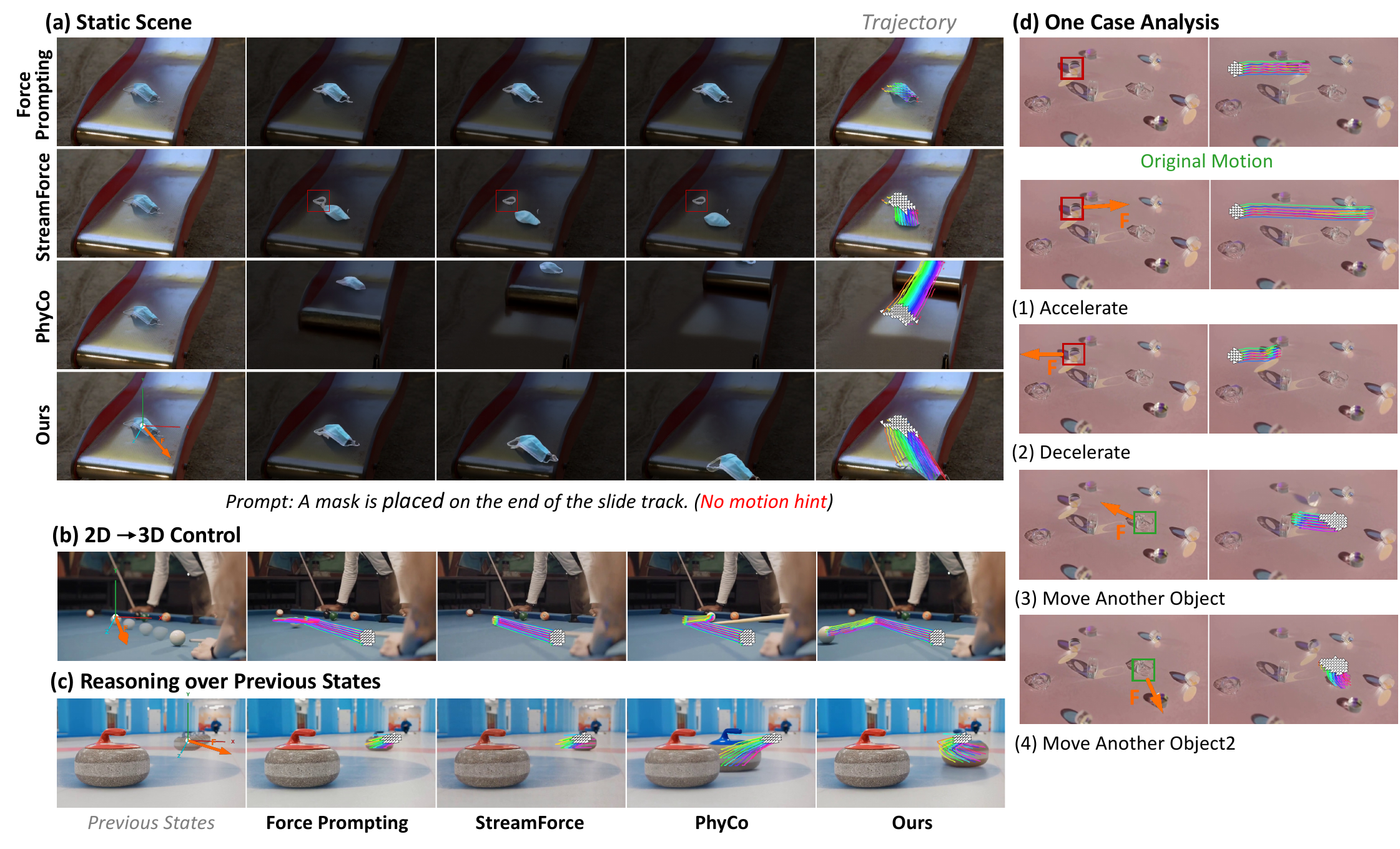}
  \caption{\textbf{Qualitative comparison on 3D force-intervened video prediction.} \textbf{(a)}~Under motion-neutral captions without verb hints, our model responds directly to the force control while preserving rigid object geometry, whereas Force Prompting fails to initiate motion and StreamForce distorts irregular objects. \textbf{(b)}~Given an out-of-plane 3D impulse ($F_z \neq 0$), our 3D force representation steers objects accurately in depth, while 2D baselines misinterpret the push as planar drift. \textbf{(c)}~Conditioned on an unfolding clip, our model couples ongoing momentum with the applied impulse to produce realistic deflected trajectories and secondary collisions. \textbf{(d)} One case analysis of an object originally moving to the \textbf{right}. We apply various perturbations and visualize the last frame and point track. Object trajectory starts are denoted with triangles $\textcolor{black}{\triangleleft}$.}
  \label{fig:force}
\end{figure*}

\section{Results}
\label{sec:exp}

We evaluate our framework on three physical scene resimulation tasks:
force-intervened video prediction (\cref{sec:exp_force}), counterfactual
object removal (\cref{sec:exp_counterfactual}), and dynamic video reposing
(\cref{sec:exp_reposing}). We use held-out synthetic benchmarks for
quantitative evaluation and real-world Pexels videos to assess
zero-shot generalization through perceptual metrics and human preferences
(\cref{sec:exp_human}). We finally ablate the main design choices
(\cref{sec:exp_ablation}).

\subsection{Force Intervention Video Prediction}
\label{sec:exp_force}

\noindent\textbf{Benchmark and Metrics.}
We construct a held-out benchmark of 218 clips across 9 scenarios
(109 cases, each evaluated with two forces); half of the cases come
from OOD scenarios with more complex multi-object dynamics. 
Given the prefix up to frame $t_0-1$, the model predicts the rollout after
a 3D force is applied at $t_0$. Each intervention is paired with an
unperturbed twin sharing the same prefix. We also curate real-world
Pexels videos with 3D force annotations for qualitative evaluation
and the human study (Suppl.~\ref{suppl:bench}).

We report trajectory and shape accuracy
(target/all-object ATE, PISA-scaled ATE~\cite{li2025pisa}, and mask
Chamfer distance), causal response, motion-mask IoU metrics following
Physics-IQ~\cite{motamed2026generative}, and visual quality (MSE,
PSNR, SSIM, LPIPS, and FVD). Causal response is measured by the
Response Ratio over frames $t\geq t_0$:
\begin{equation}
  \mathrm{RR} =
  \frac{
    \operatorname{ATE}(\hat{\mathbf p},\mathbf p^{\mathrm{orig}})
    -
    \operatorname{ATE}(\hat{\mathbf p},\mathbf p^{\mathrm{int}})
  }{
    \operatorname{ATE}(\mathbf p^{\mathrm{orig}},\mathbf p^{\mathrm{int}})
  },
  \label{eq:response_ratio}
\end{equation}
where $\hat{\mathbf p}$, $\mathbf p^{\mathrm{orig}}$, and
$\mathbf p^{\mathrm{int}}$ are the predicted, original, and
intervened trajectories. Positive values indicate that predictions
are closer to the force-intervened outcome.

\noindent\textbf{Baselines.}
We compare with Force Prompting~\cite{gillman2026force},
StreamForce~\cite{wang2026streaming}, PhyCo~\cite{narayanan2026phyco},
and VACE~\cite{jiang2025vace}. For image-to-video baselines, we provide
the ground-truth onset frame and append their generated rollouts to
the observed prefix, matching frame rate and resolution. Further
baseline details are in Suppl.~\ref{suppl:baseline}.

\begin{table}[t]
\centering
\caption{\textbf{Visual quality on the force-intervention benchmark.} We report full-frame reconstruction error (MSE), visual fidelity (PSNR, SSIM, LPIPS), and FVD on held-out scenes. Best and second-best results are highlighted in red and orange, respectively.}
\label{tab2:wan_dynamics_visual}
\resizebox{\linewidth}{!}{%
\begin{tabular}{l ccccc}
\toprule
Method & MSE $\downarrow$ & PSNR $\uparrow$ & SSIM $\uparrow$ & LPIPS $\downarrow$ & FVD $\downarrow$ \\
\midrule
Force Prompting & \cellcolor{wdsecond}112.65 & \cellcolor{wdsecond}28.227 & \cellcolor{wdsecond}0.870 & 0.140 & \cellcolor{wdsecond}164.58 \\
StreamForce & 165.10 & 26.244 & 0.829 & \cellcolor{wdsecond}0.123 & 211.62 \\
PhyCo & 262.08 & 26.905 & 0.800 & 0.192 & 261.67 \\
VACE & 146.59 & 27.555 & 0.842 & 0.138 & 253.83 \\
\textbf{Ours} & \cellcolor{wdbest}\textbf{101.67} & \cellcolor{wdbest}\textbf{28.996} & \cellcolor{wdbest}\textbf{0.871} & \cellcolor{wdbest}\textbf{0.116} & \cellcolor{wdbest}\textbf{120.39} \\
\bottomrule
\end{tabular}
}
\end{table}

\noindent\textbf{Results.}
Our method achieves the lowest trajectory and shape errors
(\cref{tab:wan_dynamics}(a)), reducing target ATE to
\textbf{0.278}, compared with $0.368$ for StreamForce and
$0.371$ for Force Prompting, and Chamfer distance to
\textbf{0.183}. More importantly, it is the only method with
positive Response Ratios (\textbf{+0.137} for target objects and
\textbf{+0.134} for all objects), whereas all baselines are negative. It also achieves the best visual fidelity
(\cref{tab2:wan_dynamics_visual}), with PSNR \textbf{28.996},
SSIM \textbf{0.871}, LPIPS \textbf{0.116}, and FVD
\textbf{120.39}.

The qualitative results (\cref{fig:force}) highlight three capabilities:
responding to controls without motion hints, capturing out-of-plane
($F_z$) forces, and combining the intervention with pre-existing
momentum to produce continued motion and secondary collisions.

\subsection{Counterfactual Object Removal}
\label{sec:exp_counterfactual}

\noindent\textbf{Benchmark and Metrics.}
We construct a held-out benchmark containing 50 paired videos across 5 multi-object
scenarios, and follow the evaluation in \cref{sec:exp_force}.
We also evaluate zero-shot generalization on real-world
Pexels videos (Suppl.~\ref{suppl:bench}).

\noindent\textbf{Baselines.}
We compare with VOID~\cite{motamed2026void}, a multi-stage counterfactual interaction-removal
pipeline, and VACE~\cite{jiang2025vace}, using the video inpainting and completion capability
of Wan2.1-VACE-1.3B. Implementation details are provided in
Suppl.~\ref{suppl:baseline}.

\begin{figure}[htbp]
  \centering
  \includegraphics[width=\linewidth]{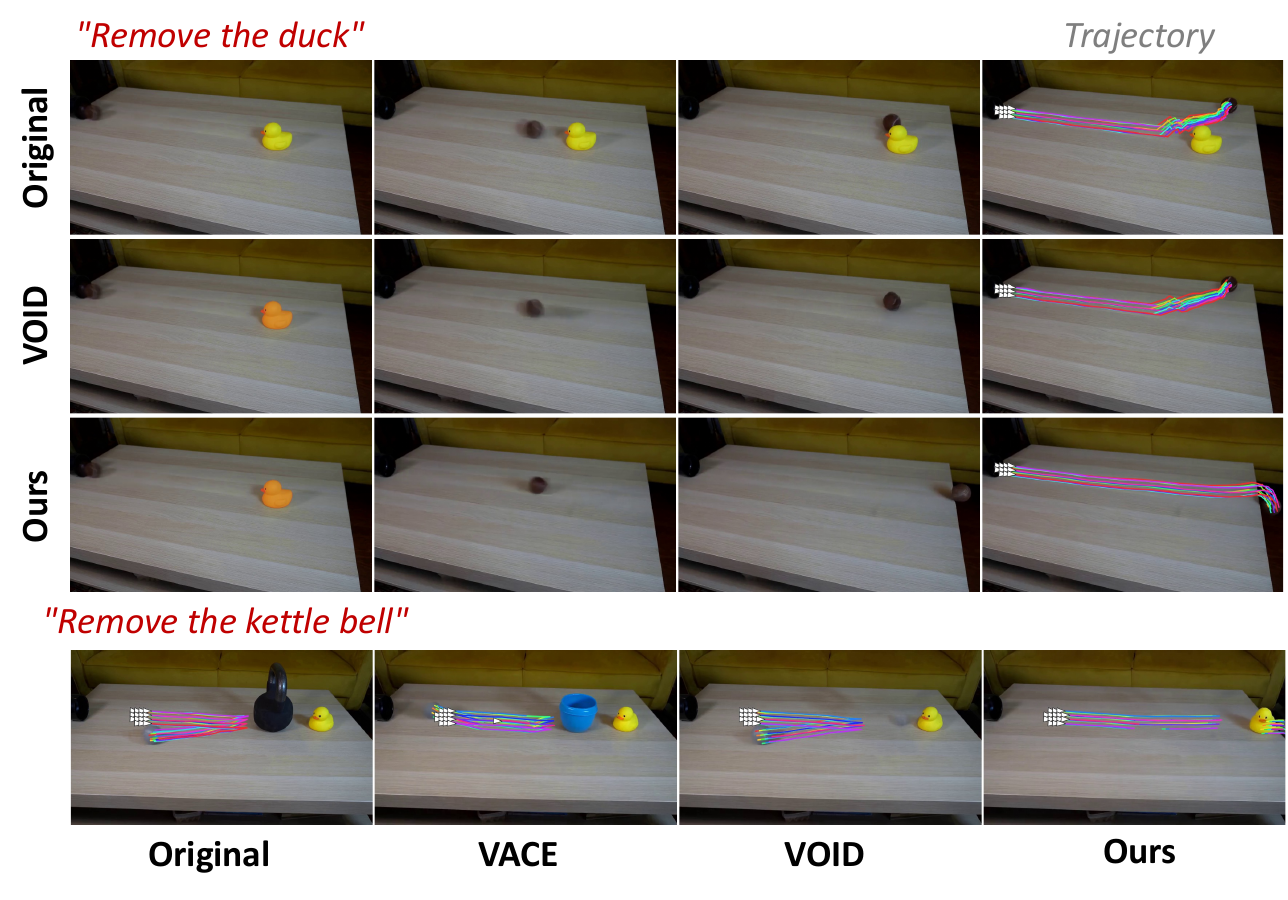}
  \caption{\textbf{Qualitative comparison on counterfactual object removal.} Given an observed interaction and an object-removal mask (\eg, removing the duck, or kettle bell), VACE introduces local visual distortions without updating downstream physics, while VOID erases the target object visually yet replays the original pre-removal trajectories. In contrast, our model cleanly inpaints the removed object and its shadows while end-to-end resimulating physically consistent downstream motion. Object trajectory starts are denoted with triangles $\textcolor{black}{\triangleleft}$.}
  \label{fig:counterfactual}
\end{figure}

\noindent\textbf{Results.}
Our method obtains the lowest affected-object ATE
(\textbf{0.219}, compared with $0.340$ for VOID and $0.434$ for
VACE) and Chamfer distance (\textbf{0.139}, compared with
$0.298$ and $0.285$). It is also the only method with a positive
counterfactual Response Ratio (\textbf{+0.307}), while VOID and
VACE obtain $-0.874$ and $-0.004$, respectively.

As shown in \cref{fig:counterfactual}, VOID can erase an object while
leaving the original interactions largely unchanged; surviving objects
may therefore still react to an obstacle that is no longer present.
VACE can introduce local distortions without consistently updating
subsequent motion. In contrast, our method jointly removes the object
and resimulates the resulting interactions.

\subsection{Video Reposing}
\label{sec:exp_reposing}

\noindent\textbf{Benchmark and Metrics.}
We collect 32 real-world Pexels videos depicting rich object motion and render each under 8 distinct predefined camera transformations ($256$ outputs in total). We assess full-clip visual quality and temporal coherence using five VBench~\cite{huang2024vbench} dimensions (\cref{tab:reposing}): \emph{Imaging Quality}, \emph{Motion Smoothness}, \emph{Subject Consistency}, \emph{Background Consistency}, and \emph{Aesthetic Quality}, complemented by our human preference study (\cref{sec:exp_human}).
Additional benchmark details and synthetic multiview evaluations are provided in Suppl.~\ref{suppl:bench} and Suppl.~\ref{suppl:exp}.

\noindent\textbf{Baselines.}
We compare against GCD~\cite{van2024generative}, which supports direct reposing, alongside two state-of-the-art camera-controlled video re-rendering baselines: ReCamMaster~\cite{bai2025recammaster} and ReDirector~\cite{park2026redirector}. Full details of baseline implementation and camera conversion are in Suppl.~\ref{suppl:baseline}.

\begin{table}[t]
\centering
\caption{\textbf{Quantitative evaluation of dynamic video reposing.} VBench scores averaged over 256 video outputs from 32 real-world Pexels scenes. Best and second-best results are highlighted for quality and consistency metrics. }
\label{tab:reposing}
\setlength{\tabcolsep}{3pt}
\resizebox{\linewidth}{!}{%
\begin{tabular}{@{}l ccccc@{}}
\toprule
Method & \makecell{Imaging\\Qual. $\uparrow$} & \makecell{Motion\\Smooth. $\uparrow$} & \makecell{Subj.\\Consist. $\uparrow$} & \makecell{Backgr.\\Consist. $\uparrow$} & \makecell{Aesthetic\\Qual. $\uparrow$} \\
\midrule
ReCamMaster & \cellcolor{wdsecond}0.581 & \cellcolor{wdsecond}0.993 & \cellcolor{wdsecond}0.925 & 0.924 & \cellcolor{wdbest}\textbf{0.476} \\
ReDirector & 0.580 & 0.992 & 0.914 & \cellcolor{wdsecond}0.939 & 0.470 \\
GCD & 0.460 & 0.988 & 0.873 & 0.934 & 0.393 \\
\textbf{Ours} & \cellcolor{wdbest}\textbf{0.633} & \cellcolor{wdbest}\textbf{0.995} & \cellcolor{wdbest}\textbf{0.947} & \cellcolor{wdbest}\textbf{0.960} & \cellcolor{wdsecond}\textbf{0.470} \\
\bottomrule
\end{tabular}%
}
\end{table}

\begin{figure}[t]
  \centering
  \includegraphics[width=\linewidth]{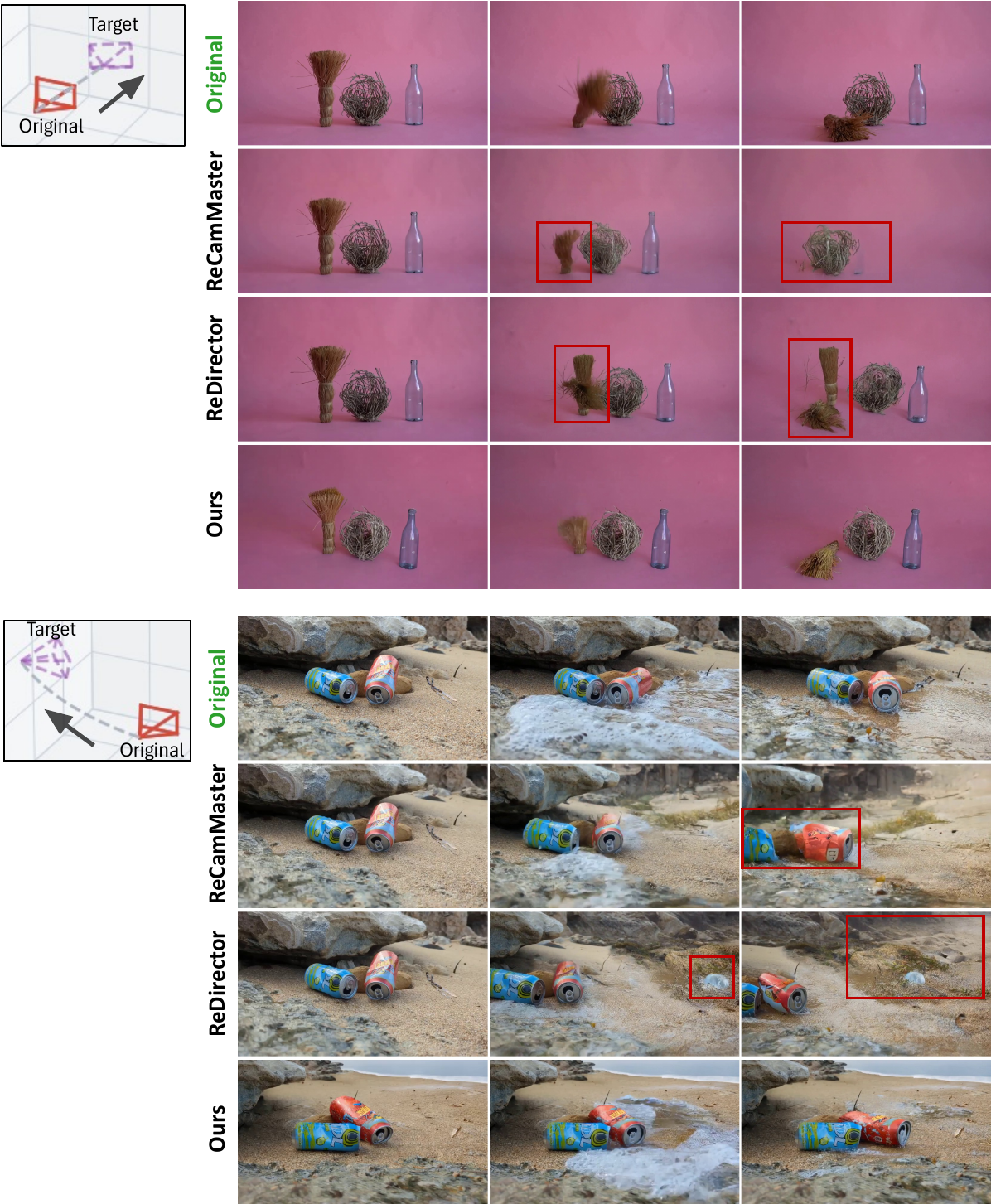}
\caption{\textbf{Qualitative comparison on direct video reposing.} Moving-camera baselines (ReCamMaster and ReDirector) deform or lose thin falling straws (\emph{top}) and introduce abrupt background artifacts around shoreline waves (\emph{bottom}). Our model faithfully preserves object geometry, fluid-object dynamics, and smooth scene outpainting across large viewpoint changes.}
  \vspace{-1.5em}\label{fig:reposing2}
\end{figure}

\noindent\textbf{Results and Analysis.}
As shown in \cref{tab:reposing}, our model achieves the highest Imaging Quality (\textbf{0.633} vs.\ $0.460$ for GCD, $0.581$ for ReCamMaster, and $0.580$ for ReDirector), Motion Smoothness, Subject Consistency, and Background Consistency, while remaining closely competitive in Aesthetic Quality.
Qualitative comparisons in \cref{fig:reposing2} further demonstrate our model's ability to preserve scene dynamics under viewpoint changes.
For falling straws, our method maintains thin-object geometry and physical interactions, whereas baselines exhibit deformation or object disappearance.
For seawater washing over cans, our model preserves fluid motion and naturally outpaints newly revealed regions, while baselines introduce background artifacts.

\subsection{Human Study}
\label{sec:exp_human}

\begin{table}[t]
\centering
\caption{\textbf{Human Study.} We evaluate interventional generation and camera reposing through a human preference study, in which participants select the best result for each evaluation criterion from four alternatives for force control and three for the other two tasks. $n$ denotes the total valid answers. We report the percentage of votes, with the highest preference in each criterion shown in \textbf{bold}.}
\label{tab:human}

\footnotesize
\setlength{\tabcolsep}{3pt}
\renewcommand{\arraystretch}{0.95}
\setlength{\aboverulesep}{0.25ex}
\setlength{\belowrulesep}{0.25ex}

\resizebox{0.95\columnwidth}{!}{%
\begin{tabular}{
@{}l@{\hspace{3pt}}*{12}{c}@{}
}
\toprule

\multicolumn{13}{c}{
\textbf{Force Intervention} ($n=750$ per criterion)
} \\
\midrule
Criterion &
\multicolumn{3}{c}{Ours} &
\multicolumn{3}{c}{\makecell{Force\\Prompting}} &
\multicolumn{3}{c}{\makecell{Stream\\Force}} &
\multicolumn{3}{c}{PhyCo} \\
\midrule
Direction adherence &
\multicolumn{3}{c}{\cellcolor{teal!23}\textbf{60.8}} &
\multicolumn{3}{c}{\cellcolor{teal!5}12.3} &
\multicolumn{3}{c}{\cellcolor{teal!7}18.4} &
\multicolumn{3}{c}{\cellcolor{teal!3}8.5} \\

Physical plausibility &
\multicolumn{3}{c}{\cellcolor{teal!24}\textbf{62.8}} &
\multicolumn{3}{c}{\cellcolor{teal!4}10.4} &
\multicolumn{3}{c}{\cellcolor{teal!6}15.6} &
\multicolumn{3}{c}{\cellcolor{teal!4}11.2} \\

Object integrity &
\multicolumn{3}{c}{\cellcolor{teal!23}\textbf{60.7}} &
\multicolumn{3}{c}{\cellcolor{teal!4}10.8} &
\multicolumn{3}{c}{\cellcolor{teal!6}16.5} &
\multicolumn{3}{c}{\cellcolor{teal!5}12.0} \\

Visual quality &
\multicolumn{3}{c}{\cellcolor{teal!24}\textbf{62.4}} &
\multicolumn{3}{c}{\cellcolor{teal!4}10.6} &
\multicolumn{3}{c}{\cellcolor{teal!6}15.7} &
\multicolumn{3}{c}{\cellcolor{teal!4}11.3} \\

Overall &
\multicolumn{3}{c}{\cellcolor{teal!24}\textbf{63.7}} &
\multicolumn{3}{c}{\cellcolor{teal!4}10.1} &
\multicolumn{3}{c}{\cellcolor{teal!6}17.1} &
\multicolumn{3}{c}{\cellcolor{teal!4}9.1} \\
\midrule
\multicolumn{13}{c}{
\textbf{Counterfactual} ($n=450$ per criterion)
} \\
\midrule
Criterion &
\multicolumn{4}{c}{Ours} &
\multicolumn{4}{c}{VACE} &
\multicolumn{4}{c}{VOID} \\
\midrule
Counterfactual reasoning &
\multicolumn{4}{c}{\cellcolor{teal!29}\textbf{74.4}} &
\multicolumn{4}{c}{\cellcolor{teal!2}5.1} &
\multicolumn{4}{c}{\cellcolor{teal!8}20.5} \\

Scene inpainting &
\multicolumn{4}{c}{\cellcolor{teal!29}\textbf{75.1}} &
\multicolumn{4}{c}{\cellcolor{teal!1}3.3} &
\multicolumn{4}{c}{\cellcolor{teal!8}21.6} \\

Visual quality &
\multicolumn{4}{c}{\cellcolor{teal!30}\textbf{76.0}} &
\multicolumn{4}{c}{\cellcolor{teal!1}3.6} &
\multicolumn{4}{c}{\cellcolor{teal!7}20.4} \\

Overall &
\multicolumn{4}{c}{\cellcolor{teal!30}\textbf{77.1}} &
\multicolumn{4}{c}{\cellcolor{teal!1}3.8} &
\multicolumn{4}{c}{\cellcolor{teal!7}19.1} \\
\midrule

\multicolumn{13}{c}{
\textbf{Reposing} ($n=450$ per criterion)
} \\
\midrule
Criterion &
\multicolumn{4}{c}{Ours} &
\multicolumn{4}{c}{ReCamMaster} &
\multicolumn{4}{c}{ReDirector} \\
\midrule

Motion consistency &
\multicolumn{4}{c}{\cellcolor{teal!29}\textbf{76.7}} &
\multicolumn{4}{c}{\cellcolor{teal!5}14.0} &
\multicolumn{4}{c}{\cellcolor{teal!4}9.3} \\

Scene inpainting &
\multicolumn{4}{c}{\cellcolor{teal!30}\textbf{79.1}} &
\multicolumn{4}{c}{\cellcolor{teal!4}11.3} &
\multicolumn{4}{c}{\cellcolor{teal!4}9.6} \\

Visual quality &
\multicolumn{4}{c}{\cellcolor{teal!31}\textbf{80.4}} &
\multicolumn{4}{c}{\cellcolor{teal!4}11.1} &
\multicolumn{4}{c}{\cellcolor{teal!3}8.5} \\

Overall &
\multicolumn{4}{c}{\cellcolor{teal!31}\textbf{80.4}} &
\multicolumn{4}{c}{\cellcolor{teal!4}10.2} &
\multicolumn{4}{c}{\cellcolor{teal!4}9.4} \\

\bottomrule
\end{tabular}}
\end{table}

We conduct a human preference study across all three tasks, with
55 cases and 30 participants. Participants compare anonymized,
randomly ordered outputs and select the best result for control
adherence, visual quality, and overall preference. We use 4AFC for
force intervention and 3AFC for object removal and reposing.
Our method receives
the highest overall preference in all three tasks: 63.7\% for force
intervention, 77.1\% for object removal, and 80.4\% for reposing.
Further details are provided in Suppl.~\ref{suppl:human}.
\vspace{-0.4em}
\subsection{Ablation Study}
\label{sec:exp_ablation}

We ablate the main design choices in force representation and intervention
training objectives.
The results validate the design of our model. Additional settings are provided in
the supplementary material.

\begin{table}[t]
\centering
\caption{\textbf{Ablation studies on our model.} On force control representation and training objectives on the synthetic benchmark.}
\label{tab:ablation}
\setlength{\tabcolsep}{4pt}
\resizebox{\linewidth}{!}{%
\begin{tabular}{@{}l cccc@{}}
\toprule
\textbf{Intervention Prediction Variants} & \makecell{ATE\\(target) $\downarrow$} & \makecell{Response\\Ratio (target) $\uparrow$} & \makecell{Spatial-IoU\\$\uparrow$} & \makecell{FVD\\$\downarrow$} \\
\midrule
2D Force-Prompting blob & 0.380 & -0.153 & 0.455 & 140.78 \\
w/o object-state proxy task & 0.332 & 0.127 & 0.527 &  121.31 \\
\textbf{Ours (full)} & \cellcolor{wdbest}\textbf{0.278} & \cellcolor{wdbest}\textbf{0.137} & \cellcolor{wdbest}\textbf{0.543} & \cellcolor{wdbest}\textbf{120.39} \\
\bottomrule
\end{tabular}%
}
\end{table}

\vspace{-0.3em}
\section{Conclusion}
\label{sec:conclusion}
We present an end-to-end framework for interventional resimulation of physical interactions from video, facilitated by a large, densely annotated synthetic dataset rendered with a physics engine, covering force perturbations, counterfactual removals, and synchronized novel views.  This enables a video model to perceive ongoing scene states and synthesize alternatives directly in the video domain, functioning as a neural physics engine.
Extensive evaluations across synthetic benchmarks, real-world videos, and human preference studies demonstrate superior causal adherence, physical plausibility, and cross-view motion consistency, offering a unified video-based interface for exploring \emph{``what-if''} scenarios in dynamic physical scenes.

{
    \small
    \bibliographystyle{ieeenat_fullname}
    \bibliography{main}

@String(CVPR= {IEEE Conf. Comput. Vis. Pattern Recog.})

@String(ICCV= {Int. Conf. Comput. Vis.})

@String(AAAI = {AAAI})

@String(CVPR  = {CVPR})

@String(ICCV  = {ICCV})

@inproceedings{downs2022google,
  title={Google scanned objects: A high-quality dataset of 3d scanned household items},
  author={Downs, Laura and Francis, Anthony and Koenig, Nate and Kinman, Brandon and Hickman, Ryan and Reymann, Krista and McHugh, Thomas B and Vanhoucke, Vincent},
  booktitle={2022 international conference on robotics and automation (ICRA)},
  pages={2553--2560},
  year={2022},
  organization={Ieee}
}

@inproceedings{greff2022kubric,
  title={Kubric: A scalable dataset generator},
  author={Greff, Klaus and Belletti, Francois and Beyer, Lucas and Doersch, Carl and Du, Yilun and Duckworth, Daniel and Fleet, David J and Gnanapragasam, Dan and Golemo, Florian and Herrmann, Charles and others},
  booktitle={Proceedings of the IEEE/CVF conference on computer vision and pattern recognition},
  pages={3749--3761},
  year={2022}
}

@misc{coumans2016pybullet,
  title={Pybullet, a python module for physics simulation for games, robotics and machine learning},
  author={Coumans, Erwin and Bai, Yunfei},
  year={2016}
}

@article{battaglia2013simulation,
  title={Simulation as an engine of physical scene understanding},
  author={Battaglia, Peter W and Hamrick, Jessica B and Tenenbaum, Joshua B},
  journal={Proceedings of the national academy of sciences},
  volume={110},
  number={45},
  pages={18327--18332},
  year={2013},
  publisher={National Academy of Sciences}
}

@inproceedings{lerer2016learning,
  title={Learning physical intuition of block towers by example},
  author={Lerer, Adam and Gross, Sam and Fergus, Rob},
  booktitle={International conference on machine learning},
  pages={430--438},
  year={2016},
  organization={PMLR}
}

@article{battaglia2016interaction,
  title={Interaction networks for learning about objects, relations and physics},
  author={Battaglia, Peter and Pascanu, Razvan and Lai, Matthew and Jimenez Rezende, Danilo and others},
  journal={Advances in neural information processing systems},
  volume={29},
  year={2016}
}

@article{chang2016compositional,
  title={A compositional object-based approach to learning physical dynamics},
  author={Chang, Michael B and Ullman, Tomer and Torralba, Antonio and Tenenbaum, Joshua B},
  journal={arXiv preprint arXiv:1612.00341},
  year={2016}
}

@article{li2018learning,
  title={Learning particle dynamics for manipulating rigid bodies, deformable objects, and fluids},
  author={Li, Yunzhu and Wu, Jiajun and Tedrake, Russ and Tenenbaum, Joshua B and Torralba, Antonio},
  journal={arXiv preprint arXiv:1810.01566},
  year={2018}
}

@inproceedings{sanchez2020learning,
  title={Learning to simulate complex physics with graph networks},
  author={Sanchez-Gonzalez, Alvaro and Godwin, Jonathan and Pfaff, Tobias and Ying, Rex and Leskovec, Jure and Battaglia, Peter},
  booktitle={International conference on machine learning},
  pages={8459--8468},
  year={2020},
  organization={Pmlr}
}

@article{pfaff2020learning,
  title={Learning mesh-based simulation with graph networks},
  author={Pfaff, Tobias and Fortunato, Meire and Sanchez-Gonzalez, Alvaro and Battaglia, Peter W},
  journal={arXiv preprint arXiv:2010.03409},
  year={2020}
}

@article{fragkiadaki2015learning,
  title={Learning visual predictive models of physics for playing billiards},
  author={Fragkiadaki, Katerina and Agrawal, Pulkit and Levine, Sergey and Malik, Jitendra},
  journal={arXiv preprint arXiv:1511.07404},
  year={2015}
}

@article{allen2022learning,
  title={Learning rigid dynamics with face interaction graph networks},
  author={Allen, Kelsey R and Rubanova, Yulia and Lopez-Guevara, Tatiana and Whitney, William and Sanchez-Gonzalez, Alvaro and Battaglia, Peter and Pfaff, Tobias},
  journal={arXiv preprint arXiv:2212.03574},
  year={2022}
}

@article{yuan2024egode,
  title={EGODE: An event-attended graph ODE framework for modeling rigid dynamics},
  author={Yuan, Jingyang and Sun, Gongbo and Xiao, Zhiping and Zhou, Hang and Luo, Xiao and Luo, Junyu and Zhao, Yusheng and Ju, Wei and Zhang, Ming},
  journal={Advances in Neural Information Processing Systems},
  volume={37},
  pages={59093--59118},
  year={2024}
}

@article{li2025neural,
  title={Neural force field: Few-shot learning of generalized physical reasoning},
  author={Li, Shiqian and Shen, Ruihong and Tao, Yaoyu and Zhang, Chi and Zhu, Yixin},
  journal={arXiv preprint arXiv:2502.08987},
  year={2025}
}

@inproceedings{garcia2025learning,
  title={Learning physics from video: Unsupervised physical parameter estimation for continuous dynamical systems},
  author={Garcia, Alejandro Castaneda and Warchocki, Jan and Van Gemert, Jan and Brinks, Daan and Tomen, Nergis},
  booktitle={Proceedings of the IEEE/CVF Conference on Computer Vision and Pattern Recognition},
  pages={27924--27933},
  year={2025}
}

@article{wang2026physics,
  title={Physics from Video: Identifiability of Time-Invariant Second-Order ODEs under Minimal Trajectory Conditions},
  author={Wang, Yuanyuan and Wang, Wenjie and Zhang, Kun and Gong, Mingming},
  journal={arXiv preprint arXiv:2606.00115},
  year={2026}
}

@inproceedings{yu2024learning,
  title={Learning flexible body collision dynamics with hierarchical contact mesh transformer},
  author={Yu, Youn-Yeol and Choi, Jeongwhan and Cho, Woojin and Lee, Kookjin and Kim, Nayong and Chang, Kiseok and Woo, ChangSeung and Kim, Ilho and Lee, SeokWoo and Yang, Joon Young and others},
  booktitle={International Conference on Learning Representations},
  volume={2024},
  pages={23367--23394},
  year={2024}
}

@article{dou2026rigidformer,
  title={RigidFormer: Learning Rigid Dynamics using Transformers},
  author={Dou, Zhiyang and Guo, Minghao and Wu, Haixu and Roble, Doug and Stuyck, Tuur and Matusik, Wojciech},
  journal={arXiv preprint arXiv:2605.09196},
  year={2026}
}

@article{chen2026physiformer,
  title={PhysiFormer: Learning to Simulate Mechanics in World Space},
  author={Chen, Yiming and Lan, Yushi and Vedaldi, Andrea},
  journal={arXiv preprint arXiv:2606.27364},
  year={2026}
}

@article{wu2015galileo,
  title={Galileo: Perceiving physical object properties by integrating a physics engine with deep learning},
  author={Wu, Jiajun and Yildirim, Ilker and Lim, Joseph J and Freeman, Bill and Tenenbaum, Josh},
  journal={Advances in neural information processing systems},
  volume={28},
  year={2015}
}

@article{wu2017learning,
  title={Learning to see physics via visual de-animation},
  author={Wu, Jiajun and Lu, Erika and Kohli, Pushmeet and Freeman, Bill and Tenenbaum, Josh},
  journal={Advances in neural information processing systems},
  volume={30},
  year={2017}
}

@article{watters2017visual,
  title={Visual interaction networks: Learning a physics simulator from video},
  author={Watters, Nicholas and Zoran, Daniel and Weber, Theophane and Battaglia, Peter and Pascanu, Razvan and Tacchetti, Andrea},
  journal={Advances in neural information processing systems},
  volume={30},
  year={2017}
}

@inproceedings{li2020visual,
  title={Visual grounding of learned physical models},
  author={Li, Yunzhu and Lin, Toru and Yi, Kexin and Bear, Daniel and Yamins, Daniel and Wu, Jiajun and Tenenbaum, Joshua and Torralba, Antonio},
  booktitle={International conference on machine learning},
  pages={5927--5936},
  year={2020},
  organization={PMLR}
}

@inproceedings{zhu2024latent,
  title={Latent intuitive physics: Learning to transfer hidden physics from a 3d video},
  author={Zhu, Xiangming and Deng, Huayu and Yuan, Haochen and Wang, Yunbo and Yang, Xiaokang},
  booktitle={International Conference on Learning Representations},
  volume={2024},
  pages={46043--46068},
  year={2024}
}

@article{engelcke2019genesis,
  title={Genesis: Generative scene inference and sampling with object-centric latent representations},
  author={Engelcke, Martin and Kosiorek, Adam R and Jones, Oiwi Parker and Posner, Ingmar},
  journal={arXiv preprint arXiv:1907.13052},
  year={2019}
}

@article{locatello2020object,
title={Object-centric learning with slot attention},
author={Locatello, Francesco and Weissenborn, Dirk and Unterthiner, Thomas and Mahendran, Aravindh and Heigold, Georg and Uszkoreit, Jakob and Dosovitskiy, Alexey and Kipf, Thomas},
journal={Advances in neural information processing systems},
volume={33},
pages={11525--11538},
year={2020}
}

@article{wu2022slotformer,
title={Slotformer: Unsupervised visual dynamics simulation with object-centric models},
author={Wu, Ziyi and Dvornik, Nikita and Greff, Klaus and Kipf, Thomas and Garg, Animesh},
journal={arXiv preprint arXiv:2210.05861},
year={2022}
}

@article{daniel2026latent,
title={Latent particle world models: Self-supervised object-centric stochastic dynamics modeling},
author={Daniel, Tal and Qi, Carl and Haramati, Dan and Zadeh, Amir and Li, Chuan and Tamar, Aviv and Pathak, Deepak and Held, David},
journal={arXiv preprint arXiv:2603.04553},
year={2026}
}

@article{finn2016unsupervised,
title={Unsupervised learning for physical interaction through video prediction},
author={Finn, Chelsea and Goodfellow, Ian and Levine, Sergey},
journal={Advances in neural information processing systems},
volume={29},
year={2016}
}

@article{wang2022predrnn,
title={Predrnn: A recurrent neural network for spatiotemporal predictive learning},
author={Wang, Yunbo and Wu, Haixu and Zhang, Jianjin and Gao, Zhifeng and Wang, Jianmin and Yu, Philip S and Long, Mingsheng},
journal={IEEE Transactions on Pattern Analysis and Machine Intelligence},
volume={45},
number={2},
pages={2208--2225},
year={2022},
publisher={IEEE}
}

@article{babaeizadeh2017stochastic,
title={Stochastic variational video prediction},
author={Babaeizadeh, Mohammad and Finn, Chelsea and Erhan, Dumitru and Campbell, Roy H and Levine, Sergey},
journal={arXiv preprint arXiv:1710.11252},
year={2017}
}

@inproceedings{denton2018stochastic,
title={Stochastic video generation with a learned prior},
author={Denton, Emily and Fergus, Rob},
booktitle={International conference on machine learning},
pages={1174--1183},
year={2018},
organization={PMLR}
}

@article{villegas2017decomposing,
title={Decomposing motion and content for natural video sequence prediction},
author={Villegas, Ruben and Yang, Jimei and Hong, Seunghoon and Lin, Xunyu and Lee, Honglak},
journal={arXiv preprint arXiv:1706.08033},
year={2017}
}

@inproceedings{park2021vid,
title={Vid-ode: Continuous-time video generation with neural ordinary differential equation},
author={Park, Sunghyun and Kim, Kangyeol and Lee, Junsoo and Choo, Jaegul and Lee, Joonseok and Kim, Sookyung and Choi, Edward},
booktitle={Proceedings of the AAAI Conference on Artificial Intelligence},
volume={35},
number={3},
pages={2412--2422},
year={2021}
}

@article{babaeizadeh2021fitvid,
title={Fitvid: Overfitting in pixel-level video prediction},
author={Babaeizadeh, Mohammad and Saffar, Mohammad Taghi and Nair, Suraj and Levine, Sergey and Finn, Chelsea and Erhan, Dumitru},
journal={arXiv preprint arXiv:2106.13195},
year={2021}
}

@article{xu2023controllable,
  title={Controllable video generation by learning the underlying dynamical system with neural ode},
  author={Xu, Yucheng and Nanbo, Li and Goel, Arushi and Guo, Zijian and Yao, Zonghai and Kasaei, Hamidreza and Kasaei, Mohammadreze and Li, Zhibin},
  journal={arXiv preprint arXiv:2303.05323},
  year={2023}
}

@article{voleti2022mcvd,
title={Mcvd-masked conditional video diffusion for prediction, generation, and interpolation},
author={Voleti, Vikram and Jolicoeur-Martineau, Alexia and Pal, Chris},
journal={Advances in neural information processing systems},
volume={35},
pages={23371--23385},
year={2022}
}

@article{hoppe2022diffusion,
title={Diffusion models for video prediction and infilling},
author={H{\"o}ppe, Tobias and Mehrjou, Arash and Bauer, Stefan and Nielsen, Didrik and Dittadi, Andrea},
journal={arXiv preprint arXiv:2206.07696},
year={2022}
}

@article{harvey2022flexible,
title={Flexible diffusion modeling of long videos},
author={Harvey, William and Naderiparizi, Saeid and Masrani, Vaden and Weilbach, Christian and Wood, Frank},
journal={Advances in neural information processing systems},
volume={35},
pages={27953--27965},
year={2022}
}

@article{gupta2022maskvit,
title={Maskvit: Masked visual pre-training for video prediction},
author={Gupta, Agrim and Tian, Stephen and Zhang, Yunzhi and Wu, Jiajun and Mart{\'\i}n-Mart{\'\i}n, Roberto and Fei-Fei, Li},
journal={arXiv preprint arXiv:2206.11894},
year={2022}
}

@inproceedings{yu2023magvit,
title={Magvit: Masked generative video transformer},
author={Yu, Lijun and Cheng, Yong and Sohn, Kihyuk and Lezama, Jos{\'e} and Zhang, Han and Chang, Huiwen and Hauptmann, Alexander G and Yang, Ming-Hsuan and Hao, Yuan and Essa, Irfan and others},
booktitle={2023 IEEE/CVF Conference on Computer Vision and Pattern Recognition (CVPR)},
pages={10459--10469},
year={2023},
organization={IEEE}
}

@inproceedings{yan2023temporally,
title={Temporally consistent transformers for video generation},
author={Yan, Wilson and Hafner, Danijar and James, Stephen and Abbeel, Pieter},
booktitle={International Conference on Machine Learning},
pages={39062--39098},
year={2023},
organization={PMLR}
}

@article{li2026learning,
title={Learning How the World Evolves: Extrapolative Video World Models via Latent Dynamics Reasoning},
author={Li, Haodong and Liu, Shaoteng and Wang, Tianyu and Ge, Chongjian and Ji, Sihui and Zhang, Jiahan and Lin, Xin and Lu, Haolin and Lin, Zhe and Chandraker, Manmohan},
journal={arXiv preprint arXiv:2608.09926},
year={2026}
}

@inproceedings{soraki2026objectforesight,
title={Objectforesight: Predicting future 3d object trajectories from human videos},
author={Soraki, Rustin and Bharadhwaj, Homanga and Farhadi, Ali and Mottaghi, Roozbeh},
booktitle={European Conference on Computer Vision},
pages={437--453},
year={2026},
organization={Springer}
}

@inproceedings{thakkar2026forecasting,
title={Forecasting motion in the wild},
author={Thakkar, Neerja and Ginosar, Shiry and Walker, Jacob and Malik, Jitendra and Carreira, Joao and Doersch, Carl},
booktitle={European Conference on Computer Vision},
pages={260--280},
year={2026},
organization={Springer}
}

@inproceedings{boduljak2026happens,
title={What happens next? anticipating future motion by generating point trajectories},
author={Boduljak, Gabrijel and Karazija, Laurynas and Laina, Iro and Rupprecht, Christian and Vedaldi, Andrea},
booktitle={International Conference on Learning Representations},
volume={2026},
pages={126229--126265},
year={2026}
}

@article{zhang2026trajloom,
title={TrajLoom: Dense Future Trajectory Generation from Video},
author={Zhang, Zewei and Xian, Jia Jun Cheng and Liu, Kaiwen and Liang, Ming and Chu, Hang and Chen, Jun and Liao, Renjie},
journal={arXiv preprint arXiv:2603.22606},
year={2026}
}

@article{zhang2026molmomotion,
title={MolmoMotion: Forecasting Point Trajectories in 3D with Language Instruction},
author={Zhang, Jianing and Zheng, Chenhao and Yang, Yajun and Argus, Max and Soraki, Rustin and Han, Winson and Anderson, Taira and Li, Chun-Liang and Liu, Shuo and Duan, Jiafei and others},
journal={arXiv preprint arXiv:2606.18558},
year={2026}
}

@article{baumann2026envisioning,
title={Envisioning the Future, One Step at a Time},
author={Baumann, Stefan Andreas and Wiese, Jannik and Martorella, Tommaso and Kalayeh, Mahdi M and Ommer, Bj{\"o}rn},
journal={arXiv preprint arXiv:2604.09527},
year={2026}
}

@article{stracke2026learning,
title={Learning Long-term Motion Embeddings for Efficient Kinematics Generation},
author={Stracke, Nick and Bauer, Kolja and Baumann, Stefan Andreas and Bautista, Miguel Angel and Susskind, Josh and Ommer, Bj{\"o}rn},
journal={arXiv preprint arXiv:2604.11737},
year={2026}
}

@article{bakhtin2019phyre,
  title={Phyre: A new benchmark for physical reasoning},
  author={Bakhtin, Anton and van der Maaten, Laurens and Johnson, Justin and Gustafson, Laura and Girshick, Ross},
  journal={Advances in Neural Information Processing Systems},
  volume={32},
  year={2019}
}

@article{bear2021physion,
  title={Physion: Evaluating physical prediction from vision in humans and machines},
  author={Bear, Daniel M and Wang, Elias and Mrowca, Damian and Binder, Felix J and Tung, Hsiao-Yu Fish and Pramod, RT and Holdaway, Cameron and Tao, Sirui and Smith, Kevin and Sun, Fan-Yun and others},
  journal={arXiv preprint arXiv:2106.08261},
  year={2021}
}

@article{tung2023physion++,
  title={Physion++: Evaluating physical scene understanding that requires online inference of different physical properties},
  author={Tung, Hsiao-Yu and Ding, Mingyu and Chen, Zhenfang and Bear, Daniel and Gan, Chuang and Tenenbaum, Josh and Yamins, Dan and Fan, Judith and Smith, Kevin},
  journal={Advances in Neural Information Processing Systems},
  volume={36},
  pages={67048--67068},
  year={2023}
}

@article{riochet2018intphys,
  title={Intphys: A framework and benchmark for visual intuitive physics reasoning},
  author={Riochet, Ronan and Castro, Mario Ynocente and Bernard, Mathieu and Lerer, Adam and Fergus, Rob and Izard, V{\'e}ronique and Dupoux, Emmanuel},
  journal={arXiv preprint arXiv:1803.07616},
  year={2018}
}

@article{bordes2025intphys,
  title={Intphys 2: Benchmarking intuitive physics understanding in complex synthetic environments},
  author={Bordes, Florian and Garrido, Quentin and Kao, Justine T and Williams, Adina and Rabbat, Michael and Dupoux, Emmanuel},
  journal={arXiv preprint arXiv:2506.09849},
  year={2025}
}

@article{piloto2022intuitive,
  title={Intuitive physics learning in a deep-learning model inspired by developmental psychology},
  author={Piloto, Luis S and Weinstein, Ari and Battaglia, Peter and Botvinick, Matthew},
  journal={Nature human behaviour},
  volume={6},
  number={9},
  pages={1257--1267},
  year={2022},
  publisher={Nature Publishing Group UK, London}
}

@article{yi2019clevrer,
  title={Clevrer: Collision events for video representation and reasoning},
  author={Yi, Kexin and Gan, Chuang and Li, Yunzhu and Kohli, Pushmeet and Wu, Jiajun and Torralba, Antonio and Tenenbaum, Joshua B},
  journal={arXiv preprint arXiv:1910.01442},
  year={2019}
}

@article{chen2021grounding,
  title={Grounding physical concepts of objects and events through dynamic visual reasoning},
  author={Chen, Zhenfang and Mao, Jiayuan and Wu, Jiajun and Wong, Kwan-Yee Kenneth and Tenenbaum, Joshua B and Gan, Chuang},
  journal={arXiv preprint arXiv:2103.16564},
  year={2021}
}

@article{ding2021attention,
  title={Attention over learned object embeddings enables complex visual reasoning},
  author={Ding, David and Hill, Felix and Santoro, Adam and Reynolds, Malcolm and Botvinick, Matt},
  journal={Advances in neural information processing systems},
  volume={34},
  pages={9112--9124},
  year={2021}
}

@article{ding2021dynamic,
  title={Dynamic visual reasoning by learning differentiable physics models from video and language},
  author={Ding, Mingyu and Chen, Zhenfang and Du, Tao and Luo, Ping and Tenenbaum, Josh and Gan, Chuang},
  journal={Advances in Neural Information Processing Systems},
  volume={34},
  pages={887--899},
  year={2021}
}

@article{lipman2022flow,
title={Flow matching for generative modeling},
author={Lipman, Yaron and Chen, Ricky TQ and Ben-Hamu, Heli and Nickel, Maximilian and Le, Matt},
journal={arXiv preprint arXiv:2210.02747},
year={2022}
}

@inproceedings{peebles2023scalable,
title={Scalable diffusion models with transformers},
author={Peebles, William and Xie, Saining},
booktitle={2023 IEEE/CVF International Conference on Computer Vision (ICCV)},
pages={4172--4182},
year={2023},
organization={IEEE}
}

@inproceedings{yang2025cogvideox,
title={Cogvideox: Text-to-video diffusion models with an expert transformer},
author={Yang, Zhuoyi and Teng, Jiayan and Zheng, Wendi and Ding, Ming and Huang, Shiyu and Xu, Jiazheng and Yang, Yuanming and Hong, Wenyi and Zhang, Xiaohan and Feng, Guanyu and others},
booktitle={International Conference on Learning Representations},
volume={2025},
pages={83048--83077},
year={2025}
}

@article{wan2025wan,
title={Wan: Open and advanced large-scale video generative models},
author={Wan, Team and Wang, Ang and Ai, Baole and Wen, Bin and Mao, Chaojie and Xie, Chen-Wei and Chen, Di and Yu, Feiwu and Zhao, Haiming and Yang, Jianxiao and others},
journal={arXiv preprint arXiv:2503.20314},
year={2025}
}

@article{wu2025hunyuanvideo,
title={Hunyuanvideo 1.5 technical report},
author={Wu, Bing and Zou, Chang and Li, Changlin and Huang, Duojun and Yang, Fang and Tan, Hao and Peng, Jack and Wu, Jianbing and Xiong, Jiangfeng and Jiang, Jie and others},
journal={arXiv preprint arXiv:2511.18870},
year={2025}
}

@article{hacohen2024ltx,
title={Ltx-video: Realtime video latent diffusion},
author={HaCohen, Yoav and Chiprut, Nisan and Brazowski, Benny and Shalem, Daniel and Moshe, Dudu and Richardson, Eitan and Levin, Eran and Shiran, Guy and Zabari, Nir and Gordon, Ori and others},
journal={arXiv preprint arXiv:2501.00103},
year={2024}
}

@article{brooks2024video,
title={Video generation models as world simulators},
author={Brooks, Tim and Peebles, Bill and Holmes, Connor and DePue, Will and Guo, Yufei and Jing, Leo and Schnurr, David and Taylor, Joe and Luhman, Troy and Luhman, Eric and others},
journal={OpenAI Blog},
volume={1},
number={8},
pages={1},
year={2024}
}

@article{agarwal2025cosmos,
title={Cosmos world foundation model platform for physical ai},
author={Agarwal, Niket and Ali, Arslan and Bala, Maciej and Balaji, Yogesh and Barker, Erik and Cai, Tiffany and Chattopadhyay, Prithvijit and Chen, Yongxin and Cui, Yin and Ding, Yifan and others},
journal={arXiv preprint arXiv:2501.03575},
year={2025}
}

@article{ali2025world,
title={World simulation with video foundation models for physical ai},
author={Ali, Arslan and Bai, Junjie and Bala, Maciej and Balaji, Yogesh and Blakeman, Aaron and Cai, Tiffany and Cao, Jiaxin and Cao, Tianshi and Cha, Elizabeth and Chao, Yu-Wei and others},
journal={arXiv preprint arXiv:2511.00062},
year={2025}
}

@article{kang2024far,
title={How far is video generation from world model: A physical law perspective},
author={Kang, Bingyi and Yue, Yang and Lu, Rui and Lin, Zhijie and Zhao, Yang and Wang, Kaixin and Huang, Gao and Feng, Jiashi},
journal={arXiv preprint arXiv:2411.02385},
year={2024}
}

@inproceedings{motamed2026generative,
title={Do generative video models understand physical principles?},
author={Motamed, Saman and Culp, Laura and Swersky, Kevin and Jaini, Priyank and Geirhos, Robert},
booktitle={2026 IEEE/CVF Winter Conference on Applications of Computer Vision (WACV)},
pages={948--958},
year={2026},
organization={IEEE}
}

@inproceedings{bansal2025videophy,
title={Videophy: Evaluating physical commonsense for video generation},
author={Bansal, Hritik and Lin, Zongyu and Xie, Tianyi and Zong, Zeshun and Yarom, Michal and Bitton, Yonatan and Jiang, Chenfanfu and Sun, Yizhou and Chang, Kai-Wei and Grover, Aditya},
booktitle={International Conference on Learning Representations},
volume={2025},
pages={102075--102121},
year={2025}
}

@inproceedings{bansal2026videophy,
title={Videophy-2: A challenging action-centric physical commonsense evaluation in video generation},
author={Bansal, Hritik and Peng, Clark and Bitton, Yonatan and Goldenberg, Roman and Grover, Aditya and Chang, Kai-Wei},
booktitle={International Conference on Learning Representations},
volume={2026},
pages={118456--118470},
year={2026}
}

@article{meng2024towards,
title={Towards world simulator: Crafting physical commonsense-based benchmark for video generation},
author={Meng, Fanqing and Liao, Jiaqi and Tan, Xinyu and Shao, Wenqi and Lu, Quanfeng and Zhang, Kaipeng and Cheng, Yu and Li, Dianqi and Qiao, Yu and Luo, Ping},
journal={arXiv preprint arXiv:2410.05363},
year={2024}
}

@inproceedings{yuan2026likephys,
title={Likephys: Evaluating intuitive physics understanding in video diffusion models via likelihood preference},
author={Yuan, Jianhao and Pizzati, Fabio and Pinto, Francesco and Kunze, Lars and Laptev, Ivan and Newman, Paul and Torr, Philip and De Martini, Daniele},
booktitle={International Conference on Learning Representations},
volume={2026},
pages={129700--129722},
year={2026}
}

@inproceedings{gu2026phyworldbench,
title={$PhyWorldBench$: A Comprehensive Evaluation of Physical Realism in Text-to-Video Models},
author={Gu, Jing and Liu, Xian and Zeng, Yu and Nagarajan, Ashwin and Zhu, Fangrui and Hong, Daniel and Fan, Yue and Yan, Qianqi and Zhou, Kaiwen and Liu, Ming-Yu and others},
booktitle={International Conference on Learning Representations},
volume={2026},
pages={75130--75164},
year={2026}
}

@article{ku2026phyprobe,
title={PhyProbe: Rethinking Physical Consistency Evaluation in Generated Videos},
author={Ku, Max and Fan, Jiaojiao and Hao, Zekun and Ferroni, Francesco and Wang, Heng and Chen, Wenhu and Liu, Ming-Yu and Chattopadhyay, Prithvijit},
journal={arXiv preprint arXiv:2609.38377},
year={2026}
}

@article{jain2026rigidbench,
title={Rigidbench: Evaluating rigid-body physics in video generation models},
author={Jain, Swarnim and Wu, Shangzhe},
journal={arXiv preprint arXiv:2608.15555},
year={2026}
}

@article{garrido2025intuitive,
title={Intuitive physics understanding emerges from self-supervised pretraining on natural videos},
author={Garrido, Quentin and Ballas, Nicolas and Assran, Mahmoud and Bardes, Adrien and Najman, Laurent and Rabbat, Michael and Dupoux, Emmanuel and LeCun, Yann},
journal={arXiv preprint arXiv:2502.11831},
year={2025}
}

@article{punzo2026video,
title={Do Video Foundation Models Understand Intuitive Physics? A Layerwise Probing Analysis},
author={Punzo, Samuele and Caselli, Niccol{\`o} and Pantelidis, Ippokratis and Massafra, Francesco and Sardo, Salvatore Lo and Salehi, Mohammadreza},
journal={arXiv preprint arXiv:2606.09646},
year={2026}
}

@article{esmati2026invisible,
title={The Invisible Hand of Physics: When Video Diffusion Models Know More Than They Show},
author={Esmati, Parsa and Nath, Somjit and Hofmann, Katja and Nowrouzezahrai, Derek and Kahou, Samira Ebrahimi and Mirmehdi, Majid},
journal={arXiv preprint arXiv:2606.05328},
year={2026}
}

@article{joseph2026interpreting,
title={Interpreting physics in video world models},
author={Joseph, Sonia and Garrido, Quentin and Balestriero, Randall and Kowal, Matthew and Fel, Thomas and Bakhtiari, Shahab and Richards, Blake and Rabbat, Mike},
journal={arXiv preprint arXiv:2602.07050},
year={2026}
}

@article{li2026video,
title={Why Do Video Diffusion Models Violate Physics? Unveiling the Flaws in Attention Mechanisms},
author={Li, Yueyan and Wang, Haibo and Yuan, Caixia and Wang, Xiaojie},
journal={arXiv preprint arXiv:2609.23658},
year={2026}
}

@article{li2025pisa,
title={Pisa experiments: Exploring physics post-training for video diffusion models by watching stuff drop},
author={Li, Chenyu and Michel, Oscar and Pan, Xichen and Liu, Sainan and Roberts, Mike and Xie, Saining},
journal={arXiv preprint arXiv:2503.09595},
year={2025}
}

@article{wang2026wisa,
title={Wisa: World simulator assistant for physics-aware text-to-video generation},
author={Wang, Jing and Ma, Ao and Cao, Ke and Zheng, Jun and Feng, Jiasong and Zhang, Zhanjie and Pang, Wanyuan and Liang, Xiaodan},
journal={Advances in Neural Information Processing Systems},
volume={38},
pages={5388--5416},
year={2026}
}

@article{wu2026motion,
title={Motion attribution for video generation},
author={Wu, Xindi and Paschalidou, Despoina and Gao, Jun and Torralba, Antonio and Leal-Taix{\'e}, Laura and Russakovsky, Olga and Fidler, Sanja and Lorraine, Jonathan},
journal={arXiv preprint arXiv:2601.08828},
year={2026}
}

@article{zhang2026videorepa,
title={Videorepa: Learning physics for video generation through relational alignment with foundation models},
author={Zhang, Xiangdong and Liao, Jiaqi and Zhang, Shaofeng and Meng, Fanqing and Wan, Xiangpeng and Yan, Junchi and Cheng, Yu},
journal={Advances in Neural Information Processing Systems},
volume={38},
pages={122647--122676},
year={2026}
}

@article{chen2026towards,
title={Towards physical understanding in video generation: A 3d point regularization approach},
author={Chen, Yunuo and Cao, Junli and Goel, Vidit and Korolev, Sergei and Jiang, Chenfanfu and Ren, Jian and Tulyakov, Sergey and Kag, Anil},
journal={Advances in Neural Information Processing Systems},
volume={38},
pages={102842--102866},
year={2026}
}

@article{satish2026physvideogenerator,
title={PhysVideoGenerator: Towards Physically Aware Video Generation via Latent Physics Guidance},
author={Satish, Siddarth Nilol Kundur and Jaiswal, Devesh and Chen, Hongyu and Bakshi, Abhishek},
journal={arXiv preprint arXiv:2601.03665},
year={2026}
}

@article{lin2026mmphysvideo,
title={MMPhysVideo: Scaling Physical Plausibility in Video Generation via Joint Multimodal Modeling},
author={Lin, Shubo and Zhang, Xuanyang and Cheng, Wei and Hu, Weiming and Yu, Gang and Gao, Jin},
journal={arXiv preprint arXiv:2604.02817},
year={2026}
}

@article{shen2026phantom,
title={Phantom: Physics-infused video generation via joint modeling of visual and latent physical dynamics},
author={Shen, Ying and Xiong, Jerry and Yu, Tianjiao and Lourentzou, Ismini},
journal={arXiv preprint arXiv:2604.08503},
year={2026}
}

@inproceedings{wang2026prophy,
title={Prophy: Progressive physical alignment for dynamic world simulation},
author={Wang, Zijun and Hu, Panwen and Wang, Jing and Zhang, Terry Jingchen and Cheng, Yuhao and Chen, Long and Yan, Yiqiang and Jiang, Zutao and Li, Hanhui and Liang, Xiaodan},
booktitle={Proceedings of the IEEE/CVF Conference on Computer Vision and Pattern Recognition},
pages={14492--14501},
year={2026}
}

@article{yuan2025improving,
title={Improving the physics of video generation with vjepa-2 reward signal},
author={Yuan, Jianhao and Zhang, Xiaofeng and Friedrich, Felix and Beltran-Velez, Nicolas and Hall, Melissa and Askari-Hemmat, Reyhane and Han, Xiaochuang and Ballas, Nicolas and Drozdzal, Michal and Romero-Soriano, Adriana},
journal={arXiv preprint arXiv:2510.21840},
year={2025}
}

@article{le2025gravity,
title={What about gravity in video generation? Post-Training Newton's Laws with Verifiable Rewards},
author={Le, Minh-Quan and Zhu, Yuanzhi and Kalogeiton, Vicky and Samaras, Dimitris},
journal={arXiv preprint arXiv:2512.00425},
year={2025}
}

@inproceedings{cai2026phygdpo,
title={Phygdpo: Physics-aware groupwise direct preference optimization for physically consistent text-to-video generation},
author={Cai, Yuanhao and Li, Kunpeng and Jia, Menglin and Wang, Jialiang and Sun, Junzhe and Liang, Feng and Chen, Weifeng and Juefei-Xu, Felix and Wang, Chu and Thabet, Ali and others},
booktitle={European Conference on Computer Vision},
pages={91--109},
year={2026},
organization={Springer}
}

@article{wang2025physcorr,
title={Physcorr: Dual-reward dpo for physics-constrained text-to-video generation with automated preference selection},
author={Wang, Peiyao and Wang, Weining and Li, Qi},
journal={arXiv preprint arXiv:2511.03997},
year={2025}
}

@inproceedings{zhang2026physrvg,
  title={Physrvg: Physics-aware unified reinforcement learning for video generative models},
  author={Zhang, Qiyuan and Gong, Biao and Tan, Shuai and Zhang, Zheng and Shen, Yujun and Zhu, Xing and Li, Yuyuan and Yao, Kelu and Shen, Chunhua and Zou, Changqing},
  booktitle={European Conference on Computer Vision},
  pages={149--166},
  year={2026},
  organization={Springer}
}

@article{zhao2026phyworld,
title={PhyWorld: Physics-Faithful World Model for Video Generation},
author={Zhao, Pu and Lin, Juyi and Rupprecht, Timothy and Akbari, Arash and Yang, Chence and Chowdhury, Rahul and Motamedi, Elaheh and Akbari, Arman and He, Yumei and Wang, Chen and others},
journal={arXiv preprint arXiv:2605.19242},
year={2026}
}

@article{ji2025physmaster,
title={Physmaster: Mastering physical representation for video generation via reinforcement learning},
author={Ji, Sihui and Chen, Xi and Tao, Xin and Wan, Pengfei and Zhao, Hengshuang},
journal={arXiv preprint arXiv:2510.13809},
year={2025}
}

@inproceedings{xue2025phyt2v,
title={Phyt2v: Llm-guided iterative self-refinement for physics-grounded text-to-video generation},
author={Xue, Qiyao and Yin, Xiangyu and Yang, Boyuan and Gao, Wei},
booktitle={2025 IEEE/CVF Conference on Computer Vision and Pattern Recognition (CVPR)},
pages={18826--18836},
year={2025},
organization={IEEE}
}

@inproceedings{yang2025vlipp,
title={Vlipp: Towards physically plausible video generation with vision and language informed physical prior},
author={Yang, Xindi and Li, Baolu and Zhang, Yiming and Yin, Zhenfei and Bai, Lei and Ma, Liqian and Wang, Zhiyong and Cai, Jianfei and Wong, Tien-Tsin and Lu, Huchuan and others},
booktitle={2025 IEEE/CVF International Conference on Computer Vision (ICCV)},
pages={12360--12370},
year={2025},
organization={IEEE}
}

@inproceedings{zhang2023adding,
title={Adding conditional control to text-to-image diffusion models},
author={Zhang, Lvmin and Rao, Anyi and Agrawala, Maneesh},
booktitle={2023 IEEE/CVF International Conference on Computer Vision (ICCV)},
pages={3813--3824},
year={2023},
organization={IEEE}
}

@article{gillman2026force,
title={Force prompting: Video generation models can learn and generalize physics-based control signals},
author={Gillman, Nate and Herrmann, Charles and Freeman, Michael and Aggarwal, Daksh and Luo, Evan and Sun, Deqing and Sun, Chen},
journal={Advances in Neural Information Processing Systems},
volume={38},
pages={103174--103201},
year={2026}
}

@article{wang2026streaming,
title={Streaming Video Generation with Streaming Force Control},
author={Wang, Hanhui and Xie, Yiming and Feng, Haiwen and Lv, Zhaoyang and Wang, Shenlong and Jiang, Huaizu},
journal={arXiv preprint arXiv:2606.07508},
year={2026}
}

@article{chen2026physstream,
title={PhysStream: Streaming Physics-Grounded Video Generation with Structured Scene Memory and Fine-Grained Motion Control},
author={Chen, Chuhao and Wonka, Peter and Wang, Chaoyang and Wang, Chen and Feng, Qiao and Tulyakov, Sergey and Liu, Lingjie},
journal={arXiv preprint arXiv:2609.17521},
year={2026}
}

@inproceedings{gillman2026goal,
title={Goal force: Teaching video models to accomplish physics-conditioned goals},
author={Gillman, Nate and Zhou, Yinghua and Tang, Zitian and Luo, Evan and Chakravarthy, Arjan and Aggarwal, Daksh and Freeman, Michael and Sun, Chen},
booktitle={Proceedings of the IEEE/CVF Conference on Computer Vision and Pattern Recognition},
pages={20077--20087},
year={2026}
}

@inproceedings{akkerman2025interdyn,
title={Interdyn: Controllable interactive dynamics with video diffusion models},
author={Akkerman, Rick and Feng, Haiwen and Black, Michael J and Tzionas, Dimitrios and Abrevaya, Victoria Fern{\'a}ndez},
booktitle={2025 IEEE/CVF Conference on Computer Vision and Pattern Recognition (CVPR)},
pages={12467--12479},
year={2025},
organization={IEEE}
}

@article{romero2025learning,
title={Learning to generate object interactions with physics-guided video diffusion},
author={Romero, David and Bermudez, Ariana and Li, Hao and Pizzati, Fabio and Laptev, Ivan},
journal={arXiv e-prints},
pages={arXiv--2510},
year={2025}
}

@article{narayanan2026phyco,
title={PhyCo: Learning Controllable Physical Priors for Generative Motion},
author={Narayanan, Sriram and Jiang, Ziyu and Narasimhan, Srinivasa and Chandraker, Manmohan},
journal={arXiv preprint arXiv:2604.28169},
year={2026}
}

@article{wang2026orthophys,
title={OrthoPhys: Physically Plausible Video Generation with Orthogonal-View Geometry Guidance},
author={Wang, Cong and Zhu, Hanxin and Tang, Xiao and Luo, Jiayi and Jin, Xin and Chen, Long and Chen, Zhibo},
journal={arXiv preprint arXiv:2603.18639},
year={2026}
}

@inproceedings{yuan2026newtongen,
  title={Newtongen: Physics-consistent and controllable text-to-video generation via neural newtonian dynamics},
  author={Yuan, Yu and Wang, Xijun and Wickremasinghe, Tharindu and Nadir, Zeeshan and Ma, Bole and Chan, Stanley},
  booktitle={International Conference on Learning Representations},
  volume={2026},
  pages={12847--12878},
  year={2026}
}

@inproceedings{liu2024physgen,
title={Physgen: Rigid-body physics-grounded image-to-video generation},
author={Liu, Shaowei and Ren, Zhongzheng and Gupta, Saurabh and Wang, Shenlong},
booktitle={European Conference on Computer Vision},
pages={360--378},
year={2024},
organization={Springer}
}

@inproceedings{chen2025physgen3d,
title={Physgen3d: Crafting a miniature interactive world from a single image},
author={Chen, Boyuan and Jiang, Hanxiao and Liu, Shaowei and Gupta, Saurabh and Li, Yunzhu and Zhao, Hao and Wang, Shenlong},
booktitle={2025 IEEE/CVF Conference on Computer Vision and Pattern Recognition (CVPR)},
pages={6178--6189},
year={2025},
organization={IEEE}
}

@inproceedings{zhang2024physdreamer,
title={Physdreamer: Physics-based interaction with 3d objects via video generation},
author={Zhang, Tianyuan and Yu, Hong-Xing and Wu, Rundi and Feng, Brandon Y and Zheng, Changxi and Snavely, Noah and Wu, Jiajun and Freeman, William T},
booktitle={European Conference on Computer Vision},
pages={388--406},
year={2024},
organization={Springer}
}

@inproceedings{xie2024physgaussian,
title={Physgaussian: Physics-integrated 3d gaussians for generative dynamics},
author={Xie, Tianyi and Zong, Zeshun and Qiu, Yuxing and Li, Xuan and Feng, Yutao and Yang, Yin and Jiang, Chenfanfu},
booktitle={2024 IEEE/CVF Conference on Computer Vision and Pattern Recognition (CVPR)},
pages={4389--4398},
year={2024},
organization={IEEE}
}

@inproceedings{tan2026physmotion,
title={Physmotion: Physics-grounded dynamics from a single image},
author={Tan, Xiyang and Jiang, Ying and Li, Xuan and Zong, Zeshun and Xie, Tianyi and Yang, Yin and Jiang, Chenfanfu},
booktitle={2026 International Conference on 3D Vision (3DV)},
pages={806--818},
year={2026},
organization={IEEE}
}

@inproceedings{foo2026physical,
title={Physical simulator in-the-loop video generation},
author={Foo, Lin Geng and Huang, Mark He and Lattas, Alexandros and Moschoglou, Stylianos and Beeler, Thabo and Theobalt, Christian},
booktitle={Proceedings of the IEEE/CVF Conference on Computer Vision and Pattern Recognition},
pages={4301--4311},
year={2026}
}

@inproceedings{li2025wonderplay,
title={Wonderplay: Dynamic 3d scene generation from a single image and actions},
author={Li, Zizhang and Yu, Hong-Xing and Liu, Wei and Yang, Yin and Herrmann, Charles and Wetzstein, Gordon and Wu, Jiajun},
booktitle={2025 IEEE/CVF International Conference on Computer Vision (ICCV)},
pages={9080--9090},
year={2025},
organization={IEEE}
}

@article{wang2026physctrl,
title={Physctrl: Generative physics for controllable and physics-grounded video generation},
author={Wang, Chen and Chen, Chuhao and Huang, Yiming and Dou, Zhiyang and Liu, Yuan and Gu, Jiatao and Liu, Lingjie},
journal={Advances in Neural Information Processing Systems},
volume={38},
pages={167907--167932},
year={2026}
}

@article{liu2026realwonder,
title={Realwonder: Real-time physical action-conditioned video generation},
author={Liu, Wei and Chen, Ziyu and Li, Zizhang and Wang, Yue and Yu, Hong-Xing and Wu, Jiajun},
journal={arXiv preprint arXiv:2603.05449},
year={2026}
}

@inproceedings{li2026gaussian,
title={Learning physics-grounded 4D dynamics with neural Gaussian force fields},
author={Li, Shiqian and Shen, Ruihong and Ni, Junfeng and Pan, Chang and Zhang, Chi and Zhu, Yixin},
booktitle={International Conference on Learning Representations},
volume={2026},
pages={81165--81207},
year={2026}
}

@article{yue2026videophysedit,
title={VideoPhysEdit: Physical Counterfactual Video Editing via Rigid-Body Physical Scene Reconstruction},
author={Yue, Conghan and Chen, Yuanjie and Han, Yue and Gao, Ya and Xiao, Yunyan and Zhang, WeiYao and Chen, Zhineng},
journal={arXiv preprint arXiv:2609.35134},
year={2026}
}

@inproceedings{wang2024motionctrl,
title={Motionctrl: A unified and flexible motion controller for video generation},
author={Wang, Zhouxia and Yuan, Ziyang and Wang, Xintao and Li, Yaowei and Chen, Tianshui and Xia, Menghan and Luo, Ping and Shan, Ying},
booktitle={ACM SIGGRAPH 2024 Conference Papers},
pages={1--11},
year={2024}
}

@article{wang2025ati,
title={Ati: Any trajectory instruction for controllable video generation},
author={Wang, Angtian and Huang, Haibin and Fang, Jacob Zhiyuan and Yang, Yiding and Ma, Chongyang},
journal={arXiv preprint arXiv:2505.22944},
year={2025}
}

@inproceedings{burgert2025go,
title={Go-with-the-flow: Motion-controllable video diffusion models using real-time warped noise},
author={Burgert, Ryan and Xu, Yuancheng and Xian, Wenqi and Pilarski, Oliver and Clausen, Pascal and He, Mingming and Ma, Li and Deng, Yitong and Li, Lingxiao and Mousavi, Mohsen and others},
booktitle={2025 IEEE/CVF Conference on Computer Vision and Pattern Recognition (CVPR)},
pages={13--23},
year={2025},
organization={IEEE}
}

@inproceedings{xiao2025trajectory,
title={Trajectory attention for fine-grained video motion control},
author={Xiao, Zeqi and Ouyang, Wenqi and Zhou, Yifan and Yang, Shuai and Yang, Lei and Si, Jianlou and Pan, Xingang},
booktitle={International Conference on Learning Representations},
volume={2025},
pages={102934--102948},
year={2025}
}

@inproceedings{gu2025diffusion,
title={Diffusion as shader: 3d-aware video diffusion for versatile video generation control},
author={Gu, Zekai and Yan, Rui and Lu, Jiahao and Li, Peng and Dou, Zhiyang and Si, Chenyang and Dong, Zhen and Liu, Qifeng and Lin, Cheng and Liu, Ziwei and others},
booktitle={Proceedings of the Special Interest Group on Computer Graphics and Interactive Techniques Conference Conference Papers},
pages={1--12},
year={2025}
}

@inproceedings{zhang2025tora,
title={Tora: Trajectory-oriented diffusion transformer for video generation},
author={Zhang, Zhenghao and Liao, Junchao and Li, Menghao and Dai, Zuozhuo and Qiu, Bingxue and Zhu, Siyu and Qin, Long and Wang, Weizhi},
booktitle={2025 IEEE/CVF Conference on Computer Vision and Pattern Recognition (CVPR)},
pages={2063--2073},
year={2025},
organization={IEEE}
}

@inproceedings{geng2025motion,
title={Motion prompting: Controlling video generation with motion trajectories},
author={Geng, Daniel and Herrmann, Charles and Hur, Junhwa and Cole, Forrester and Zhang, Serena and Pfaff, Tobias and Lopez-Guevara, Tatiana and Aytar, Yusuf and Rubinstein, Michael and Sun, Chen and others},
booktitle={2025 IEEE/CVF Conference on Computer Vision and Pattern Recognition (CVPR)},
pages={1--12},
year={2025},
organization={IEEE}
}

@article{chu2026wan,
title={Wan-move: Motion-controllable video generation via latent trajectory guidance},
author={Chu, Ruihang and He, Yefei and Chen, Zhekai and Zhang, Shiwei and Xu, Xiaogang and WANG, Dingdong and Yi, Hongwei and Liu, Xihui and Zhao, Hengshuang and Liu, Yu and others},
journal={Advances in Neural Information Processing Systems},
volume={38},
pages={404--432},
year={2026}
}

@inproceedings{zhou2023propainter,
title={Propainter: Improving propagation and transformer for video inpainting},
author={Zhou, Shangchen and Li, Chongyi and Chan, Kelvin CK and Loy, Chen Change},
booktitle={Proceedings of the IEEE/CVF international conference on computer vision},
pages={10477--10486},
year={2023}
}

@inproceedings{lee2025generative,
title={Generative omnimatte: Learning to decompose video into layers},
author={Lee, Yao-Chih and Lu, Erika and Rumbley, Sarah and Geyer, Michal and Huang, Jia-Bin and Dekel, Tali and Cole, Forrester},
booktitle={2025 IEEE/CVF Conference on Computer Vision and Pattern Recognition (CVPR)},
pages={12522--12532},
year={2025},
organization={IEEE}
}

@article{miao2026rose,
title={Rose: Remove objects with side effects in videos},
author={Miao, Chenxuan and Feng, Yutong and Zeng, Jianshu and Gao, Zixiang and Liu, Hantang and Yan, Yunfeng and Qi, Donglian and Chen, Xi and Wang, Bin and Zhao, Hengshuang},
journal={Advances in Neural Information Processing Systems},
volume={38},
pages={149140--149162},
year={2026}
}

@article{dong2026streamerase,
title={StreamErase: Towards Ultra-Fast Streaming Video Erasing},
author={Dong, Zhuobai and Tu, Xiaobing and Zhang, Xiantao and Ren, Jinkui and Wang, Yinggui and Ma, Yue and Zhang, Linfeng},
journal={arXiv preprint arXiv:2610.20137},
year={2026}
}

@inproceedings{jiang2025vace,
title={Vace: All-in-one video creation and editing},
author={Jiang, Zeyinzi and Han, Zhen and Mao, Chaojie and Zhang, Jingfeng and Pan, Yulin and Liu, Yu},
booktitle={2025 IEEE/CVF International Conference on Computer Vision (ICCV)},
pages={17191--17202},
year={2025},
organization={IEEE}
}

@inproceedings{ju2026editverse,
title={Editverse: Unifying image and video editing and generation with in-context learning},
author={Ju, Xuan and Wang, Tianyu and Zhou, Yuqian and Zhang, He and Liu, Qing and Zhao, Cherry and Zhang, Zhifei and Li, Yijun and Cai, Yuanhao and Liu, Shaoteng and others},
booktitle={International Conference on Learning Representations},
volume={2026},
pages={137234--137255},
year={2026}
}

@article{yang2025unified,
title={Unified video editing with temporal reasoner},
author={Yang, Xiangpeng and Xie, Ji and Yang, Yiyuan and Huang, Yan and Xu, Min and Wu, Qiang},
journal={arXiv e-prints},
pages={arXiv--2512},
year={2025}
}

@inproceedings{burgert2026motionv2v,
title={Motionv2v: Editing motion in a video},
author={Burgert, Ryan and Herrmann, Charles and Cole, Forrester and Ryoo, Michael S and Wadhwa, Neal and Voynov, Andrey and Ruiz, Nataniel},
booktitle={Proceedings of the IEEE/CVF Conference on Computer Vision and Pattern Recognition},
pages={35988--35997},
year={2026}
}

@inproceedings{lee2026generative,
title={Generative video motion editing with 3d point tracks},
author={Lee, Yao-Chih and Zhang, Zhoutong and Huang, Jiahui and Wang, Jui-Hsien and Lee, Joon-Young and Huang, Jia-Bin and Shechtman, Eli and Li, Zhengqi},
booktitle={Proceedings of the IEEE/CVF Conference on Computer Vision and Pattern Recognition},
pages={18306--18318},
year={2026}
}

@article{motamed2026void,
  title={Void: Video object and interaction deletion},
  author={Motamed, Saman and Harvey, William and Klein, Benjamin and Van Gool, Luc and Yuan, Zhuoning and Cheng, Ta-Ying},
  journal={arXiv preprint arXiv:2604.02296},
  year={2026}
}

@article{baradel2019cophy,
  title={Cophy: Counterfactual learning of physical dynamics},
  author={Baradel, Fabien and Neverova, Natalia and Mille, Julien and Mori, Greg and Wolf, Christian},
  journal={arXiv preprint arXiv:1909.12000},
  year={2019}
}

@inproceedings{venkatesh2024understanding,
  title={Understanding physical dynamics with counterfactual world modeling},
  author={Venkatesh, Rahul and Chen, Honglin and Feigelis, Kevin and Bear, Daniel M and Jedoui, Khaled and Kotar, Klemen and Binder, Felix and Lee, Wanhee and Liu, Sherry and Smith, Kevin A and others},
  booktitle={European Conference on Computer Vision},
  pages={368--387},
  year={2024},
  organization={Springer}
}

@article{he2024cameractrl,
title={Cameractrl: Enabling camera control for text-to-video generation},
author={He, Hao and Xu, Yinghao and Guo, Yuwei and Wetzstein, Gordon and Dai, Bo and Li, Hongsheng and Yang, Ceyuan},
journal={arXiv preprint arXiv:2404.02101},
year={2024}
}

@article{liu2026omnidirector,
title={Omnidirector: General multi-shot camera cloning without cross-paired data},
author={Liu, Jiwen and Li, Shujuan and Fang, Zhixue and Li, Xiaohan and Zhou, Yan and Meng, Zijie and Zhang, Zhimin and Luo, Yawen and Zhang, Guoxin and Liu, Yu-Shen and others},
journal={arXiv preprint arXiv:2606.13432},
year={2026}
}

@article{li2026cameras,
title={Cameras as relative positional encoding},
author={Li, Ruilong and Yi, Brent and Liu, Junchen and Gao, Hang and Ma, Yi and Kanazawa, Angjoo},
journal={Advances in Neural Information Processing Systems},
volume={38},
pages={15984--16009},
year={2026}
}

@inproceedings{zhang2026unified,
title={Unified camera positional encoding for controlled video generation},
author={Zhang, Cheng and Li, Boying and Wei, Meng and Cao, Yan-Pei and Gambardella, Camilo and Phung, Dinh and Cai, Jianfei},
booktitle={Proceedings of the IEEE/CVF Conference on Computer Vision and Pattern Recognition},
pages={38027--38037},
year={2026}
}

@article{yin2026raype,
title={RayPE: Ray-Space Positional Encoding for 3D-Aware Video Generation},
author={Yin, Minghao and Lu, Jiahao and Hu, Wenbo and Zhao, Wang and Ying, Shan and Han, Kai},
journal={arXiv preprint arXiv:2606.27345},
year={2026}
}

@article{yu2024viewcrafter,
title={Viewcrafter: Taming video diffusion models for high-fidelity novel view synthesis},
author={Yu, Wangbo and Xing, Jinbo and Yuan, Li and Hu, Wenbo and Li, Xiaoyu and Huang, Zhipeng and Gao, Xiangjun and Wong, Tien-Tsin and Shan, Ying and Tian, Yonghong},
journal={arXiv preprint arXiv:2409.02048},
year={2024}
}

@inproceedings{ren2025gen3c,
title={Gen3c: 3d-informed world-consistent video generation with precise camera control},
author={Ren, Xuanchi and Shen, Tianchang and Huang, Jiahui and Ling, Huan and Lu, Yifan and Nimier-David, Merlin and M{\"u}ller, Thomas and Keller, Alexander and Fidler, Sanja and Gao, Jun},
booktitle={2025 IEEE/CVF Conference on Computer Vision and Pattern Recognition (CVPR)},
pages={6121--6132},
year={2025},
organization={IEEE}
}

@article{wang2026warp,
title={Warp-as-History: Generalizable Camera-Controlled Video Generation from One Training Video},
author={Wang, Yifan and He, Tong},
journal={arXiv preprint arXiv:2605.15182},
year={2026}
}

@article{wang2026h,
title={$h$-control: Training-Free Camera Control via Block-Conditional Gibbs Refinement},
author={Wang, Yuzhu and Ye, Xi and Su, Duo and Xu, Yangyang and Zhu, Jun},
journal={arXiv preprint arXiv:2605.11871},
year={2026}
}

@inproceedings{zhang2025recapture,
title={Recapture: Generative video camera controls for user-provided videos using masked video fine-tuning},
author={Zhang, David Junhao and Paiss, Roni and Zada, Shiran and Karnad, Nikhil and Jacobs, David E and Pritch, Yael and Mosseri, Inbar and Shou, Mike Zheng and Wadhwa, Neal and Ruiz, Nataniel},
booktitle={2025 IEEE/CVF Conference on Computer Vision and Pattern Recognition (CVPR)},
pages={2050--2062},
year={2025},
organization={IEEE}
}

@inproceedings{yu2025trajectorycrafter,
title={Trajectorycrafter: Redirecting camera trajectory for monocular videos via diffusion models},
author={Yu, Mark and Hu, Wenbo and Xing, Jinbo and Shan, Ying},
booktitle={2025 IEEE/CVF International Conference on Computer Vision (ICCV)},
pages={100--111},
year={2025},
organization={IEEE}
}

@article{hu2025ex,
title={Ex-4d: Extreme viewpoint 4d video synthesis via depth watertight mesh},
author={Hu, Tao and Peng, Haoyang and Liu, Xiao and Ma, Yuewen},
journal={arXiv preprint arXiv:2506.05554},
year={2025}
}

@inproceedings{lin2026vista4d,
title={Vista4d: Video reshooting with 4d point clouds},
author={Lin, Kuan Heng and Liu, Zhizheng and Salamanca, Pablo and Kant, Yash and Burgert, Ryan and Xu, Yuancheng and Namekata, Koichi and Zhao, Yiwei and Zhou, Bolei and Goldblum, Micah and others},
booktitle={Proceedings of the IEEE/CVF Conference on Computer Vision and Pattern Recognition},
pages={32671--32682},
year={2026}
}

@article{wizadwongsa2026sierpinskicam,
title={SierpinskiCam: Camera-Controlled Video Retaking with Sierpinski Triangle Pattern Cues},
author={Wizadwongsa, Suttisak and Nam, Hyelin and Suwajanakorn, Supasorn and Park, Jeong Joon},
journal={arXiv preprint arXiv:2606.17310},
year={2026}
}

@inproceedings{liu2026mocam,
title={Mocam: Unified novel view synthesis via structured denoising dynamics},
author={Liu, Haofeng and Zhou, Yang and Wang, Ziheng and Xu, Zhengbo and Peng, Zhan and Ma, Jie and Liang, Jun and He, Shengfeng and Li, Jing},
booktitle={European Conference on Computer Vision},
pages={354--372},
year={2026},
organization={Springer}
}

@article{xie2026lavr,
title={Lavr: Scene latent conditioned generative video trajectory re-rendering using large 4d reconstruction models},
author={Xie, Mingyang and Khan, Numair and Wang, Tianfu and Dhingra, Naina and Nam, Seonghyeon and Yang, Haitao and Hui, Zhuo and Metzler, Christopher and Vedaldi, Andrea and Pirsiavash, Hamed and others},
journal={arXiv preprint arXiv:2601.14674},
year={2026}
}

@article{qiao2026track2view,
title={Track2View: 4D-Consistent Camera-Controlled Video Generation via Paired 3D Point Tracks},
author={Qiao, Feng and An, Zhaochong and Xiong, Zhexiao and Belongie, Serge and Jacobs, Nathan},
journal={arXiv preprint arXiv:2606.15534},
year={2026}
}

@article{chen2026full,
title={Full-4D: Generating Full-Scope 4D Scenes from a Single-View Video},
author={Chen, Tingxi and Hao, Ke and Chen, Yabo and Cheng, Zhengxue and Xie, Rong and Song, Li and Huang, Haibin and Zhang, Chi and Li, Xuelong},
journal={arXiv preprint arXiv:2605.25500},
year={2026}
}

@inproceedings{van2024generative,
title={Generative camera dolly: Extreme monocular dynamic novel view synthesis},
author={Van Hoorick, Basile and Wu, Rundi and Ozguroglu, Ege and Sargent, Kyle and Liu, Ruoshi and Tokmakov, Pavel and Dave, Achal and Zheng, Changxi and Vondrick, Carl},
booktitle={European Conference on Computer Vision},
pages={313--331},
year={2024},
organization={Springer}
}

@inproceedings{bai2025recammaster,
title={Recammaster: Camera-controlled generative rendering from a single video},
author={Bai, Jianhong and Xia, Menghan and Fu, Xiao and Wang, Xintao and Mu, Lianrui and Cao, Jinwen and Liu, Zuozhu and Hu, Haoji and Bai, Xiang and Wan, Pengfei and others},
booktitle={2025 IEEE/CVF International Conference on Computer Vision (ICCV)},
pages={14834--14844},
year={2025},
organization={IEEE}
}

@inproceedings{park2026redirector,
title={Redirector: Creating any-length video retakes with rotary camera encoding},
author={Park, Byeongjun and Kim, Byung-Hoon and Chung, Hyungjin and Ye, Jong Chul},
booktitle={Proceedings of the IEEE/CVF Conference on Computer Vision and Pattern Recognition},
pages={11163--11173},
year={2026}
}

@inproceedings{bai2025syncammaster,
title={Syncammaster: Synchronizing multi-camera video generation from diverse viewpoints},
author={Bai, Jianhong and Xia, Menghan and Wang, Xintao and Yuan, Ziyang and Liu, Zuozhu and Hu, Haoji and Wan, Pengfei and Zhang, Di},
booktitle={International Conference on Learning Representations},
volume={2025},
pages={58038--58060},
year={2025}
}

@article{zhou2025omniworld,
title={Omniworld: A multi-domain and multi-modal dataset for 4d world modeling},
author={Zhou, Yang and Wang, Yifan and Zhou, Jianjun and Chang, Wenzheng and Guo, Haoyu and Li, Zizun and Ma, Kaijing and Li, Xinyue and Wang, Yating and Zhu, Haoyi and others},
journal={arXiv preprint arXiv:2509.12201},
year={2025}
}

@inproceedings{wang2026spatialvid,
title={Spatialvid: A large-scale video dataset with spatial annotations},
author={Wang, Jiahao and Yuan, Yufeng and Zheng, Rujie and Lin, Youtian and Gao, Jian and Chen, Lin-Zhuo and Bao, Yajie and Zeng, Chang and Zhou, Yanxi and Long, Xiao-Xiao and others},
booktitle={Proceedings of the IEEE/CVF Conference on Computer Vision and Pattern Recognition},
pages={42592--42603},
year={2026}
}

@article{huang2025spacetimepilot,
title={Spacetimepilot: Generative rendering of dynamic scenes across space and time},
author={Huang, Zhening and Jeong, Hyeonho and Chen, Xuelin and Gryaditskaya, Yulia and Wang, Tuanfeng Y and Lasenby, Joan and Huang, Chun-Hao},
journal={arXiv preprint arXiv:2512.25075},
year={2025}
}

@inproceedings{wang2026bullettime,
title={Bullettime: Decoupled control of time and camera pose for video generation},
author={Wang, Yiming and Zhang, Qihang and Cai, Shengqu and Wu, Tong and Ackermann, Jan and Kuang, Zhengfei and Zheng, Yang and Raji{\v{c}}, Frano and Tang, Siyu and Wetzstein, Gordon},
booktitle={Proceedings of the IEEE/CVF Conference on Computer Vision and Pattern Recognition},
pages={18319--18330},
year={2026}
}

@inproceedings{zhang2026symphomotion,
title={Symphomotion: Joint control of camera motion and object dynamics for coherent video generation},
author={Zhang, Guiyu and Chen, Yabo and Xiang, Xunzhi and Huang, Junchao and Wang, Zhongyu and Jiang, Li},
booktitle={Proceedings of the IEEE/CVF Conference on Computer Vision and Pattern Recognition},
pages={11127--11137},
year={2026}
}

@article{meng2026orthomotion,
title={OrthoMotion: Disentangling Camera and Subject Motion via Geometry Semantics Orthogonal Attention},
author={Meng, Zijie},
journal={arXiv preprint arXiv:2606.22835},
year={2026}
}

@article{cao20264director,
title={4Director: Controlling Video World Models with Rigid 3D Geometry},
author={Cao, Wei and Zhang, Hao and Voleti, Vikram and Wu, Yuqun and Vainer, Shimon and Boss, Mark and Liu, Yaoyao and others},
journal={arXiv preprint arXiv:2610.02160},
year={2026}
}

@inproceedings{wang20254real,
title={4real-video-v2: Fused view-time attention and feedforward reconstruction for 4d scene generation},
author={Wang, Chaoyang and Mirzaei, Ashkan and Goel, Vidit and Menapace, Willi and Siarohin, Aliaksandr and Vinella, Avalon and Vasilkovsky, Michael and Skorokhodov, Ivan and Shakhrai, Vladislav and Korolev, Sergey and others},
booktitle={Proceedings of the 39th International Conference on Neural Information Processing Systems},
pages={165995--166019},
year={2025}
}

@inproceedings{wang2026multishotmaster,
title={Multishotmaster: A controllable multi-shot video generation framework},
author={Wang, Qinghe and Shi, Xiaoyu and Li, Baolu and Bian, Weikang and Liu, Quande and Lu, Huchuan and Wang, Xintao and Wan, Pengfei and Gai, Kun and Jia, Xu},
booktitle={Proceedings of the IEEE/CVF Conference on Computer Vision and Pattern Recognition},
pages={16268--16278},
year={2026}
}

@inproceedings{wu2025cat4d,
title={Cat4d: Create anything in 4d with multi-view video diffusion models},
author={Wu, Rundi and Gao, Ruiqi and Poole, Ben and Trevithick, Alex and Zheng, Changxi and Barron, Jonathan T and Holynski, Aleksander},
booktitle={Proceedings of the IEEE/CVF Conference on Computer Vision and Pattern Recognition},
pages={26057--26068},
year={2025}
}

@inproceedings{kim2026physgaia,
title={Physgaia: A physics-aware benchmark with multi-body interactions for dynamic novel view synthesis},
author={Kim, Mijeong and Kim, Gunhee and Choi, Jungyoon and Roh, Wonjae and Han, Bohyung},
booktitle={Proceedings of the IEEE/CVF Conference on Computer Vision and Pattern Recognition},
pages={22604--22614},
year={2026}
}

@inproceedings{huang2024vbench,
  title={Vbench: Comprehensive benchmark suite for video generative models},
  author={Huang, Ziqi and He, Yinan and Yu, Jiashuo and Zhang, Fan and Si, Chenyang and Jiang, Yuming and Zhang, Yuanhan and Wu, Tianxing and Jin, Qingyang and Chanpaisit, Nattapol and others},
  booktitle={2024 IEEE/CVF Conference on Computer Vision and Pattern Recognition (CVPR)},
  pages={21807--21818},
  year={2024},
  organization={IEEE}
}
}

\clearpage
\maketitlesupplementary

\begin{supplcontents}
\noindent This supplementary document provides dataset construction details, architecture and training formulations, benchmark and evaluation protocols, baseline implementation details, human-study design, and additional experimental analyses for \textbf{UATU}. 
\vspace{0.8em}\par
\noindent\rule{\linewidth}{0.8pt}\par
\vspace{0.4em}
\noindent{\Large\textbf{Contents}}\par
\noindent\rule{\linewidth}{0.4pt}\par
\vspace{-1.2em}
\suppltableofcontents
\vspace{0.5em}\par
\noindent\rule{\linewidth}{0.8pt}\par
\end{supplcontents}
\clearpage

\appendix
\addtocontents{toc}{\protect\setcounter{tocdepth}{2}}

\section{Data Construction}
\label{suppl:data}
In this section, we detail the simulation pipeline, video tetrad generation, quality filtering, prompt construction, and multi-modal annotations of our synthetic dataset introduced in \cref{sec:method_data}, and compare it against existing benchmarks in \cref{tab:suppl_dataset_comp}.

\begin{table*}[t]
\centering
\caption{\textbf{Comparison with representative physics, controllable video, and multi-camera datasets.} Our dataset is the first to couple passive rollouts, ongoing-motion 3D force interventions, counterfactual object removals, and synchronized multi-view renderings within the same dynamic multi-object scenes, accompanied by comprehensive 3D physical state/contact logs and dense pixel-level visual maps.}
\label{tab:suppl_dataset_comp}
\begingroup
\setlength{\tabcolsep}{4.5pt}
\renewcommand{\arraystretch}{1.12}
\resizebox{\textwidth}{!}{%
\begin{tabular}{@{}l l l cccc ll@{}}
\toprule
\multirow{2}{*}{\textbf{Dataset}} & \multirow{2}{*}{\textbf{Interaction Scenarios}} & \multirow{2}{*}{\textbf{3D Object Assets}} & \multicolumn{4}{c}{\textbf{Coupled Supervision Axes}} & \multicolumn{2}{c}{\textbf{Annotations}} \\
\cmidrule(lr){4-7} \cmidrule(lr){8-9}
 & & & \makecell{Ongoing\\Prefix} & \makecell{Force\\Control} & \makecell{CF\\Removal} & \makecell{Sync.\\Multi-View} & \makecell{Physical States\\\& Contacts} & \makecell{Dense Pixel\\Maps} \\
\midrule
CLEVRER~\cite{yi2019clevrer} & Planar collisions & Simple primitives & -- & -- & QA only & -- & 3D states, events & Seg. \\
CoPhy~\cite{baradel2019cophy} & Towers, balls, collision (3) & Simple primitives & -- & -- & $\checkmark$ & -- & 3D poses & Seg., Depth \\
Physion~\cite{bear2021physion} & 8 stability/contact scenarios & Everyday meshes & -- & -- & -- & -- & 3D states, contacts & Seg., Depth, Normal, Flow \\
Kubric (MOVi)~\cite{greff2022kubric} & Multi-object toss/fall & Primitives + GSO & -- & -- & -- & -- & 3D states, $m,\mu,e$, contacts & Seg., Depth, Normal, Flow \\
PISA~\cite{li2025pisa} & Free-fall drop & GSO meshes & -- & -- & -- & -- & 2D bboxes & Seg., Depth \\
\midrule
Force Prompting~\cite{gillman2026force} & poke \& wind & Balls, plants, cloth flags & -- & 2D & -- & -- & 2D poke params & -- \\
PhyCo~\cite{narayanan2026phyco} & Rigid/deformable impacts & Simple primitives & -- & 2D & -- & -- & $m, \mu, e$, 2D force & Seg., Depth \\
StreamForce~\cite{wang2026streaming} & Streaming tabletop pokes & Balls, cloth flags & $\checkmark$ & 2D & -- & -- & 2D force maps & -- \\
VOID~\cite{motamed2026void} & Collisions, falls, support; human–object & GSO + HUMOTO & -- & -- & $\checkmark$ & -- & -- & Seg. \\
ReCamMaster~\cite{bai2025recammaster} & General 3D animations & Unreal environments & -- & -- & -- & $\checkmark$ & Camera poses & -- \\
SynCamVideo~\cite{bai2025syncammaster} & Human actions & 3D characters + scenes & -- & -- & -- & $\checkmark$ & Camera poses & -- \\
\midrule
\rowcolor{wdbest!35}
\textbf{Ours (Video Tetrads)} & \textbf{12 interaction scenarios} & \textbf{Primitives + GSO (1K+) + Real-object porting} & $\checkmark$ & \textbf{3D (multi)} & $\checkmark$ & $\checkmark$\textbf{ (8--12)} & \textbf{3D states, $m,\mu,e$, contacts, $\mathbf{f}$} & \textbf{Seg., Depth, Normal, Flow} \\
\bottomrule
\end{tabular}%
}
\endgroup
\end{table*}

\subsection{Simulation Pipeline and Scenario Settings}
\begin{figure*}[t!]
  \centering
\includegraphics[width=\textwidth]{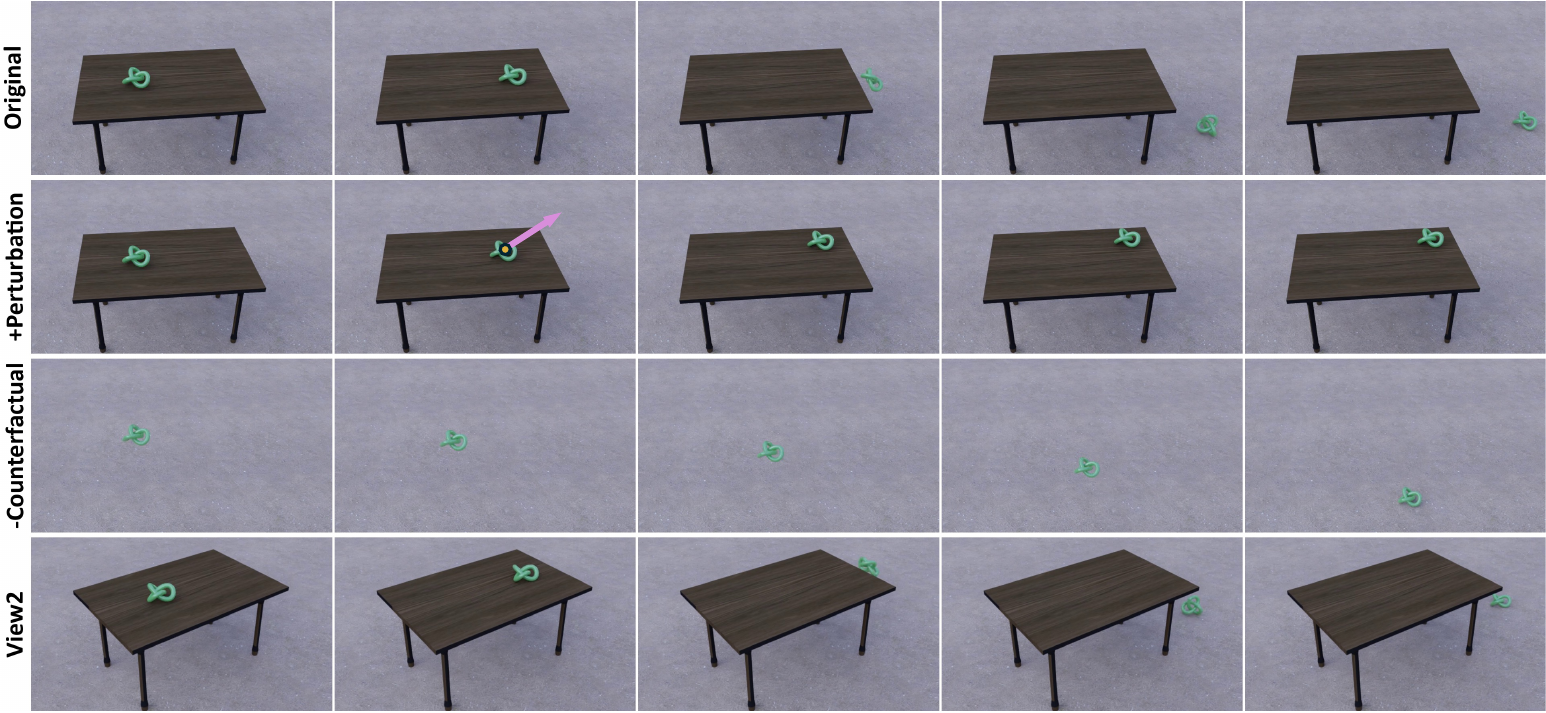}
  \caption{\textbf{Example 1 of the Video Data Tetrad.}}
  \label{suppl_fig:A1}
\end{figure*}

\noindent \textbf{Simulation Dependency.}
We build our data generation pipeline on Kubric~\cite{greff2022kubric}, coupling PyBullet~\cite{coumans2016pybullet} rigid-body simulation with Blender physically based rendering to synthesize videos of $T=81$ frames at $832\times 480$ resolution and $16$\,fps.
Objects are drawn from two complementary repositories:  
(1)~KuBasic geometric primitives (spheres, cubes, cylinders, cones, tori, gears, \etc) assigned Principled BSDF materials (\emph{metal}, \emph{rubber}, \emph{plastic}, \emph{matte}, \emph{glossy}) and distinct palette colors; and (2)~$1{,}030$ high-resolution scanned household items from Google Scanned Objects (GSO)~\cite{downs2022google} spanning diverse categories
(\cref{suppl_fig:A1}).

Kubric sets the same uniform density ($\rho = 1.0$) for every GSO object by default, regardless of category or material.
To produce more realistic physical interactions, we parameterize GSO object masses from mesh volume scaled by category- and material-specific densities (specific gravity $0.3\text{--}2.7$, \eg, plush/fabric $0.3\text{--}0.6$, wood $0.7$, ABS plastic $1.1\text{--}1.2$, glass/ceramic $2.4$, aluminum $2.7$, with $\pm 10\%$ per-instance variance).
We also randomly rescale each object and scale its mass proportionally ($m \propto s^3$).
Lateral friction $\mu$ and restitution $e$ are also category-parameterized.
To bridge the visual gap to natural videos, scenes are illuminated by randomized PolyHaven HDRI environment maps (with random azimuth rotation in $[-\pi/4, \pi/4]$) over 4K PBR ground planes 
featuring diffuse, normal, roughness, and displacement maps aligned with an underlying static physics collider.
For high-speed or sloped interactions, we enable continuous collision detection (CCD) via swept-sphere radii in PyBullet to prevent inter-object tunneling.

\noindent\textbf{Physical Interaction Scenarios.}
To cover diverse motion primitives, support relations, and multi-body contact chains, our dataset spans $12$ structured scenarios totaling over $20$K videos:
\begin{itemize}
    \item \textbf{Planar Rolling and Multi-Body Collisions (3 scenarios):} (1)~single rolling ball colliding with a static GSO/primitive obstacle, (2)~two rolling balls (free mutual collision or obstacle-mediated), (3)~multiple rolling balls (up to 4) interacting with central obstacles. 
    \item \textbf{Sliding, Edge Drop, and Ramp Dynamics (4 scenarios):} (4)~planar multi-object sliding under surface friction (\texttt{slide}), (5)~sliding impacts against rigid walls and static barriers (\texttt{slide\_collide}), (6)~elevated platform sliding where objects slide across a wooden table and topple off its edge under gravity (\texttt{slide\_down}), and (7)~table-to-incline transitions where objects slide onto a $25^\circ$ wooden ramp and accelerate downward (\texttt{slide\_slope}).
    \item \textbf{Aerial and Ballistic Impacts (3 scenarios):} (8)~vertical free-fall onto stacked static objects (\texttt{fall}), (9)~3D parabolic launches toward static targets (\texttt{parabola}), and (10)~radial throws where $3\text{--}6$ objects converge from the periphery onto central ground (\texttt{throw}).
    \item \textbf{Chain Reactions and Structural Collapse (2 scenarios):} (11)~domino cascades (\texttt{domino}, $4\text{--}12$ blocks arranged along straight lines, S-curves, circles, spirals, or zigzags); (12) multi-layer stacked block towers (\texttt{jenga} and \texttt{jenga\_collide}, 
    layers perturbed under direct force pushes or sliding object impacts).
\end{itemize}

\begin{figure*}[t!]
  \centering
\includegraphics[width=\textwidth]{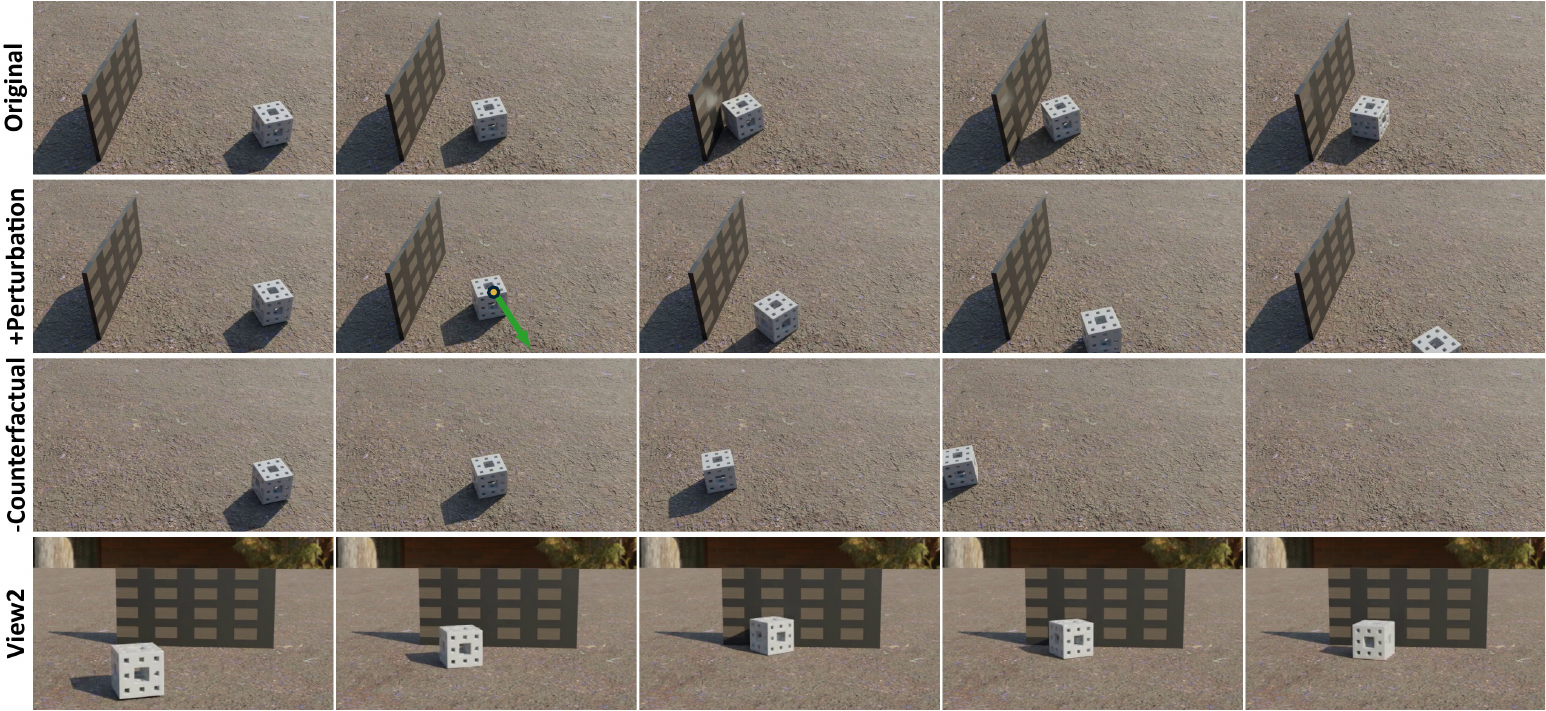}
  \caption{\textbf{Example 2 of the Video Data Tetrad.}}
  \label{suppl_fig:A2}
\end{figure*}

\begin{figure*}[t!]
  \centering
\includegraphics[width=\textwidth]{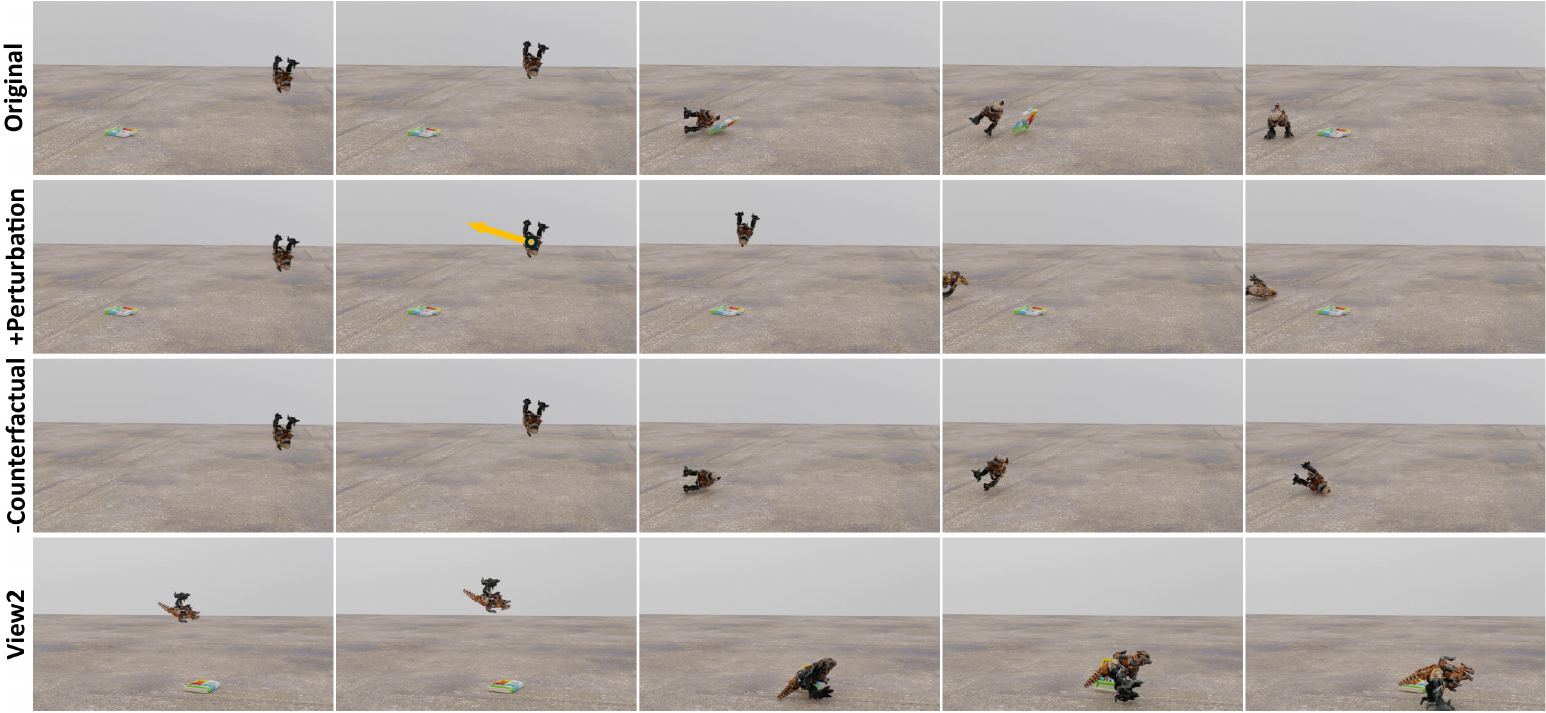}
  \caption{\textbf{Example 3 of the Video Data Tetrad.}}
  \label{suppl_fig:A3}
\end{figure*}

\subsection{Coupled Video Tetrad Generation}
From each shared random seed, asset configuration, lighting setup, and settled initial state, we generate four coupled rollouts (\cref{suppl_fig:A1,suppl_fig:A2,suppl_fig:A3}):
\begin{enumerate}
    \item \textbf{Original passive rollout:} Simulated forward for $T=81$ frames solely from the initial object poses and velocities without external intervention.
    \item \textbf{Random-time 3D force-intervened rollouts:} Cloned from the identical initial state and stepped identically up to a randomized onset frame $t_0$ (\eg, $t_0 \in \{4, \ldots, 24\}$ for ongoing motion), guaranteeing bit-identical observations over frames $0 \dots t_0{-}1$. At $t_0$, a 3D force $\mathbf{F} = m\mathbf{a}$ is applied to a target object's center of mass over a short force window $\Delta t_{\text{imp}} \in \{1, \dots, 3\}$ frames via PyBullet. Target world velocity increments are sampled within scenario-appropriate ranges
    and lower-bounded to overcome static friction 
    on planar surfaces. Force directions span full 3D space, including out-of-plane and vertical components ($F_z \neq 0$, \eg, sampled orthogonal to instantaneous 3D velocity $\mathbf{v}$ in ballistic scenes) as well as planar deflections. Using deterministic sub-seeds, we simulate multiple force variants per base scene to supervise distinct causal outcomes from the exact same observed prefix clip.
    \item \textbf{Counterfactual object-removal rollout:} Crucially, camera intrinsics and extrinsics are determined and locked \emph{after} initial object placement but \emph{before} counterfactual deletion, ensuring pixel-exact viewpoint alignment with the original clip. We then remove one key interacting object, such as a static obstacle, collision partner, supporting table, or stacked tower, while preserving the RNG stream and initial kinematic states of all surviving objects, isolating the downstream causal consequences of its absence.
    \item \textbf{Synchronized multiview rollouts:} Replaying the identical 3D physical simulation, we render $N_v \in \{8, 12\}$ synchronized stationary cameras oriented toward the shared scene look-at center. Retaining the primary setup camera as anchor view~1, the remaining $N_v{-}1$ views are sampled either along uniform horizontal circular arcs or across a wide spherical azimuth--elevation dome (\texttt{anchor\_wide}, spanning $\pm 90^\circ$ in azimuth around the anchor and $[5^\circ, 55^\circ]$ in elevation) at matched viewing distance.
\end{enumerate}

\subsection{Data Curation, Filtering, and Prompt Design}
\noindent\textbf{Quality Control and Physical Filtering.}
Unconstrained procedural simulation frequently produces degenerate clips (\eg, off-screen interactions, or severe motion aliasing). 
Therefore, we enforce five automated quality gates during simulation and dataset curation:
(1)~\emph{Collision-free spawning and pre-roll settling}: objects are placed via 3D bounding-box rejection sampling, and static stacks/towers undergo a $200$-frame physics pre-roll ($t \in [-200, 0]$) with stability verification (rejecting towers with residual displacement $>0.05$\,m or angular velocity $>0.2$\,rad/s prior to $t=0$);
(2)~\emph{Minimum projected area}~\cite{li2025pisa}: newly placed objects must occupy $>2.5\%$ of the $832\times 480$ image area via rejection sampling so targets remain clearly resolvable;
(3)~\emph{Automatic camera dolly-out}: after object placement, a perspective camera 
frames the joint 3D bounding box (augmented with analytic trajectory bounds for parabolic arcs and platforms) and iteratively dollies backward in $0.15$\,m increments (up to $50$ steps) until all interacting objects lie strictly within the camera frustum;
(4)~\emph{Bounded image-plane speed}: we filter out clips with extreme displacements ($>100$\,px/frame) or negligible projected force effects so object motion remains well-resolved at $16$\,fps under $4\times$ temporal VAE compression; and
(5)~\emph{PyBullet contact verification}: we inspect non-ground contact forces to confirm genuine inter-object collisions in multi-body and counterfactual pairs, ensuring that removing an obstacle or applying an force meaningfully alters downstream dynamics.

\noindent\textbf{Motion-Neutral Caption Templates.}
Standard text-to-video captions typically narrate action outcomes (\eg, \emph{``a red ball is pushed left and knocks over a bottle''}). In interventional resimulation, such prompts allow models to shortcut visual state estimation via text priors or conflict with user-specified counterfactuals and 3D forces.
Following PISA~\cite{li2025pisa}, we generate captions deterministically from scene metadata using scenario-specific, \emph{motion-neutral templates} that describe only object identities/counts (mapped from GSO category descriptions and primitive color/shape labels), static structural arrangements (\eg, stacked Jenga layer counts, domino curve topology, or wooden table/ramp geometry), and PBR ground surface type
(\eg, \emph{``On a concrete ground, a toy figure is placed on the ground, a red and a blue ball roll.''}).
All force timings, 3D force directions, and post-intervention collision outcomes are strictly omitted from text, compelling the model to infer causal physics directly from observed visual context and latent control signals.

\begin{figure}[t]
  \centering
  \includegraphics[width=\linewidth]{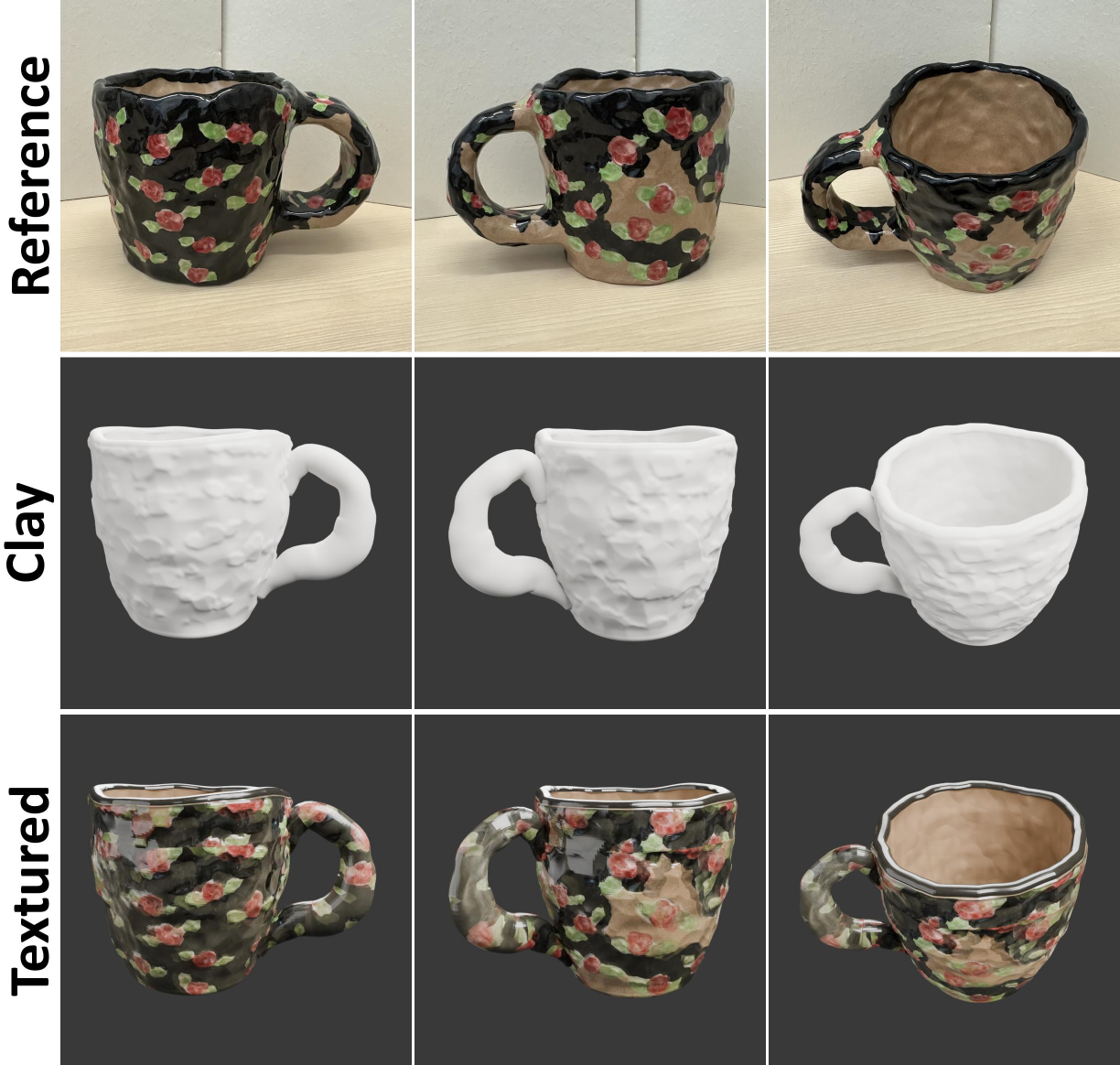}
  \caption{\textbf{Visualization of Handmade Rose Mug}. Real-to-sim asset porting. Top: reference smartphone photos. Middle: reconstructed geometry (untextured). Bottom: textured asset rendered from the calibrated camera of each photo.}
  \label{suppl_fig:real2sim}
\end{figure}

\begin{figure*}[htbp]
  \centering
\includegraphics[width=\textwidth]{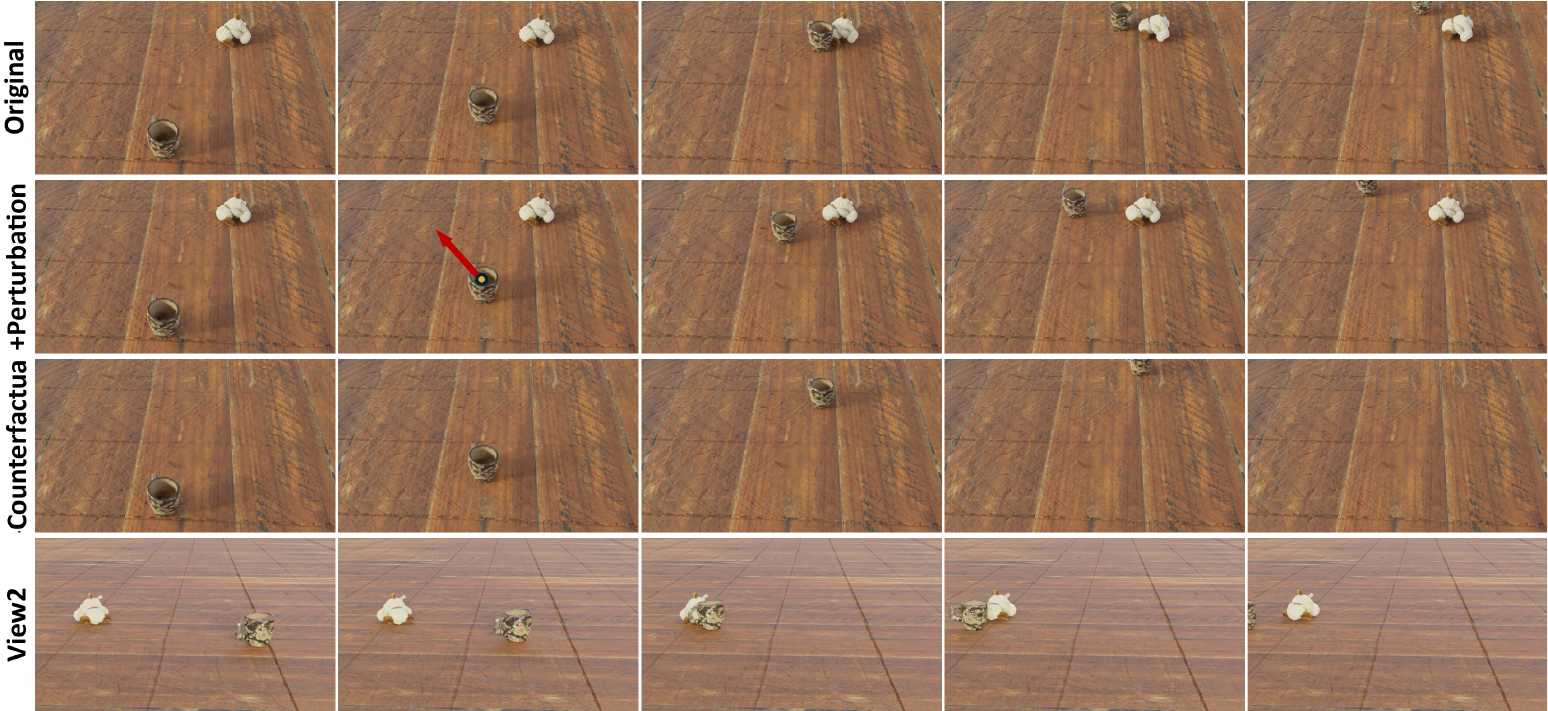}
  \caption{\textbf{Example of the Real-world Object Video Tetrad.}}
  \label{suppl_fig:A4}
\end{figure*}

\subsection{Dense Annotations and Broader Research Utility}
\noindent\textbf{Multi-Modal Scene Annotations.}
As illustrated in \cref{fig:arch}(b), every simulated scene and camera view exports synchronized metadata and dense pixel-aligned arrays:
\begin{itemize}
    \item \textbf{6-DoF Kinematics and Projected Tracks:} Per-frame 3D world positions, orientations (quaternions), 3D bounding boxes, visual centers, linear/angular velocities, and projected 2D pixel centroids for all static and dynamic instances.
    \item \textbf{Physical and Material Intrinsics:} Mesh geometry statistics (vertex/face counts, surface area, volume), parameterized mass, lateral friction $\mu$, restitution $e$, and surface/HDRI lighting parameters.
    \item \textbf{Causal Interventions and 3D Contact Logs:} Exact perturbation records (target instance ID, onset/end frames, 3D world and camera-space force vectors, mass-normalized acceleration, and onset 3D/2D coordinates) alongside frame-snapped PyBullet 3D collision events recording interacting object pairs, 3D contact points, projected 2D contact coordinates, surface contact normals, and peak contact forces.
    \item \textbf{Calibrated Multi-View Camera Geometry:} Per-view $4\times 4$ camera-to-world extrinsics, camera intrinsics (focal length, sensor size, horizontal/vertical FoV), look-at anchor points, and exact $\mathrm{SE}(3)$ relative poses across views.
    \item \textbf{Dense Pixel-Level Visual Maps:} Losslessly compressed per-frame instance segmentation masks, metric depth maps, camera/world surface normals, and forward/backward optical flows.
\end{itemize}

\noindent\textbf{Enabling Future Research.}
Beyond training and benchmarking our unified interventional resimulation framework, releasing these densely annotated video tetrads opens several avenues for future research:
(1)~\emph{Visual system identification and inverse physics}, where coupled passive, force-perturbed, and contact-logged rollouts provide identifiable supervision for estimating latent mass ratios, friction coefficients, and unobserved 3D forces from video;
(2)~\emph{Mechanistic probing and feature alignment of video world models}, leveraging aligned 3D object states, depth, normals, silhouettes, and exact collision timestamps to probe internal DiT representations~\cite{garrido2025intuitive,ku2026phyprobe} or design physics-grounded auxiliary objectives~\cite{zhang2026videorepa};
(3)~\emph{Dynamic 4D reconstruction and geometry-consistent rendering}, offering synchronized wide-baseline multiview ground truth under fast rigid-body collisions, severe occlusions, and cast shadows where static-scene or slow-motion benchmarks fall short; and
(4)~\emph{Causal and counterfactual multimodal reasoning}, extending visual question answering and VLM world-modeling benchmarks~\cite{yi2019clevrer,baradel2019cophy} from simple planar primitives to realistic 3D scanned assets, arbitrary-time 3D forces, and multi-view observations.

\subsection{Porting Real-World Objects into Kubric}
\label{suppl:real2sim}
Beyond procedural primitives and GSO scans, we design a lightweight utility that ports arbitrary real-world objects into our simulation pipeline (\cref{suppl_fig:A4}).
Given any textured mesh (GLB/glTF/OBJ), obtained, \eg, from smartphone photogrammetry, image-to-3D generation, or manual modeling, the script produces a Kubric \texttt{FileBasedObject} that can be loaded through the same asset interface as GSO items.
Specifically, it
(1)~converts the mesh to Kubric's Z-up metric frame, rescales it to a user-specified real-world size, and re-centers it at its center of mass;
(2)~computes mass and the full inertia tensor from the mesh volume and a material density, following the density scheme of \cref{suppl:data};
(3)~builds a convex decomposition for PyBullet collision with V-HACD, so that concave objects such as cups and bowls retain their cavities;
(4)~writes a URDF with mass, inertia, lateral friction $\mu$, and restitution $e$; and
(5)~packages the render mesh, collision geometry, URDF, and metadata (bounds, mass, material parameters) into an asset archive with a manifest readable by \texttt{kb.AssetSource}.

As a case study, we reconstruct a handmade glazed ceramic mug from only $11$ casual handheld smartphone photos captured against three different backgrounds (\cref{suppl_fig:real2sim}).
Because such sparse, specular captures defeat standard multi-view stereo, we fit a shape prior: a surface of revolution for the body and a swept tube for the handle.
We jointly calibrate per-image cameras by maximizing silhouette IoU together with an annotated rim constraint (mean IoU $0.94$), project the photos into a UV texture atlas with visibility-aware blending, and fill unobserved regions by patch-based synthesis.
The resulting asset simulates plausibly in our PyBullet setup: it settles upright after a drop and retains small objects dropped into its cavity.
This reconstruction relies on object-specific priors; for general objects we recommend standard photogrammetry or image-to-3D models followed by our porting script.

\clearpage

\section{Implementation and Training Details}
\label{suppl:train}

In this section, we describe the architecture design, intervention signal construction, training objectives, and optimization settings for both branches of our framework.

\subsection{Architecture and Model Adaptation}
\label{suppl:arch}

\noindent\textbf{Backbone.}
Our framework builds on the pretrained Wan2.1-1.3B video diffusion transformer~\cite{wan2025wan}, generating videos of $T=81$ frames at $832\times 480$ resolution ($16$\,fps).
A frozen 3D causal VAE compresses RGB videos into latent tensors of shape $C \times T' \times H' \times W' = 16 \times 21 \times 60 \times 104$ ($4\times$ temporal and $8\times 8$ spatial compression), which are patchified with kernel $(1, 2, 2)$ into $21 \times 30 \times 52 = 32{,}760$ spatiotemporal tokens of hidden dimension $D = 1536$ across $30$ DiT blocks, conditioned on a frozen umT5-XXL text encoder.

\noindent\textbf{Intervention Signal Injection.}
For 3D force prediction and counterfactual object removal, we instantiate our dynamics encoder on top of the $15$-block VACE adapter~\cite{jiang2025vace}, which takes a $96$-channel conditioning tensor $\mathbf{C}_{\text{dyn}} = [\mathbf{z}_{\text{obs}} \,\|\, \mathcal{E}(\mathbf{B}) \,\|\, \mathbf{m}_{\text{lat}}] \in \mathbb{R}^{96 \times 21 \times 60 \times 104}$ (\texttt{[observed 16 | target 16 | mask 64]}) (\cref{eq:vace_context}) and injects projected skip residuals into every even DiT block ($0, 2, \dots, 28$).
In standard video continuation, masked target regions are filled with neutral gray ($\approx 0$ after normalization to $[-1, 1]$), leaving all $16$ target channels degenerate.
Repurposing these $16$ channels to carry the VAE-encoded 3D force blob $\mathcal{E}(\mathbf{B})$ preserves the pretrained $96$-channel interface without introducing external control encoders.
We freeze the entire $30$-block main DiT, VAE, and text encoder, fully fine-tuning only the dynamics encoder's 3D patch-embedding stem 
($0.59\text{M}$ parameters) to adapt to the new target channel semantics while attaching rank-$64$ LoRA adapters ($\alpha=64$, $46.9\text{M}$ parameters) to attention, feed-forward, and input/output projection layers across all $15$ dynamics blocks, totaling $47.5\text{M}$ trainable parameters ($2.2\%$ parameter overhead).

\noindent\textbf{View Signal Injection.}
Following ReCamMaster~\cite{bai2025recammaster}, we condition novel-view synthesis on clean source-view latents $\mathbf{z}_A = \mathcal{E}(\mathbf{X}^{(A)})$ concatenated with noisy target latents $\mathbf{z}_\sigma^C$ along the temporal dimension ($2T' = 42$ latent frames) under \emph{Shared Temporal RoPE}, assigning identical temporal indices $(0, \dots, T'{-}1)$ to synchronized target and source frames while keeping spatial RoPE unchanged.
Within each DiT block, a zero-initialized linear camera encoder ($\mathbb{R}^{12} \to \mathbb{R}^{1536}$), an identity-initialized linear projector ($\mathbb{R}^{1536} \to \mathbb{R}^{1536}$), and learnable binary role embeddings ($\mathbf{e}_{\text{tgt}}, \mathbf{e}_{\text{obs}} \in \mathbb{R}^{1536}$) inject relative camera poses ($\mathbf{P}_{A\to C}$ on target tokens and $\mathbf{I}_{3\times 4}$ on source tokens) prior to full 3D self-attention.
We train the camera encoders, projectors, role embeddings, patch embedding, and self-attention layers while keeping cross-attention and feed-forward layers frozen.

\subsection{3D Force Blob and Mask Construction}
\label{suppl:repr}

\noindent\textbf{3D-Aware Force Blob Rendering.}
Given a 3D force applied to an object of mass $m$ at onset frame $t_0$ over $\Delta t_{\text{imp}}$ frames, we express the force in camera coordinates as $\mathbf{f} = (f_x, f_y, f_z)^\top$ ($+x$: right, $+y$: down, $+z$: away from camera).
To normalize across diverse object scales and densities, we compute mass-normalized components $\mathbf{f}/m$, clip each axis to $[-a_{\max}, a_{\max}]$ ($a_{\max} = 300$, derived from the dataset distribution), and map them affinely onto $[0, 255]$ to obtain $\mathbf{c}_{\text{rgb}} \in [0, 255]^3$, where neutral gray $127$ encodes zero force ($\mathbf{f} = \mathbf{0}$).
At frame $t_0$, we extract the target object's visible mask area $A$ and set an object-adaptive Gaussian radius $r = \operatorname{clip}(0.7\sqrt{A/\pi},\, 12,\, 30)$ pixels centered at its projected 2D centroid $\mathbf{p}_0$.
Because a brief force ($\Delta t_{\text{imp}} \in \{1, \dots, 3\}$ frames) can be attenuated by $4\times$ temporal VAE compression, we render $\mathbf{B}$ over an extended temporal fade window of  $L_{\text{fade}} = 12\Delta t_{\text{imp}} + 16$ frames ($t \in [t_0, \min(t_0 + L_{\text{fade}}, T))$).
To encode the temporal decay of the intervention, at relative offset $\tau = t - t_0$, the Gaussian amplitude fades linearly as $\alpha(\tau) = 1 - \tau / L_{\text{fade}}$, while its center $\mathbf{p}(\tau)$ drifts with linearly decaying speed along the projected instantaneous force direction (computed purely from camera projection of $\frac{1}{2}(\mathbf{f}/m)\Delta t^2$, without accessing prior object velocity or future ground-truth trajectories). With spatial kernel $g_\tau(\mathbf{u}) = \exp\big({-}\|\mathbf{u} - \mathbf{p}(\tau)\|_2^2 / (2r^2)\big)$ at pixel $\mathbf{u} \in \mathbb{R}^2$, each frame is rendered as
\begin{equation}
  \mathbf{B}_t(\mathbf{u}) = \operatorname{clip}\!\big(127 + \alpha(\tau)\, g_\tau(\mathbf{u})\,(\mathbf{c}_{\text{rgb}} - 127),\, 0,\, 255\big),
\end{equation}
remaining uniform gray ($127$) outside $[t_0, t_0 + L_{\text{fade}})$ and across all frames for passive continuation.

\noindent\textbf{Conditioning Mask Construction.}
Let $\mathbf{M} \in \{0, 1\}^{T \times H \times W}$ denote the pixel-level synthesis mask ($0$: observed context, $1$: target region to generate).
For \emph{force-intervened and passive prediction}, $\mathbf{M}_t = \mathbf{0}$ for $t < t_0$ and $\mathbf{M}_t = \mathbf{1}$ for $t \ge t_0$; each unperturbed twin clip inherits the exact onset $t_0$ of its paired force-perturbed clip so both supervise identical prediction horizons.
For \emph{counterfactual object removal}, given $N_{\text{obs}}$ pre-interaction context frames (sampled prior to the first collision or support drop, typically $2\text{--}7$ frames depending on scenario), we take the union $\mathbf{M}_t = \max(\mathbf{M}^{\text{temp}}_t, \mathbf{M}^{\text{del}}_t)$ of the future mask $\mathbf{M}^{\text{temp}}_t = \mathbb{I}[t \ge N_{\text{obs}}]$ and the removed object's instance mask $\mathbf{M}^{\text{del}}_t$.
In $\mathbf{X} \odot (1 - \mathbf{M})$, all $\mathbf{M}=1$ pixels are replaced with neutral gray before VAE encoding into $\mathbf{z}_{\text{obs}}$, while $\mathbf{M}$ is spatially pixel-unshuffled ($8\times 8$) and temporally downsampled ($4\times$) to form the $64$-channel latent mask $\mathbf{m}_{\text{lat}}$.

\begin{figure*}[htbp]
  \centering
  \includegraphics[width=\linewidth]{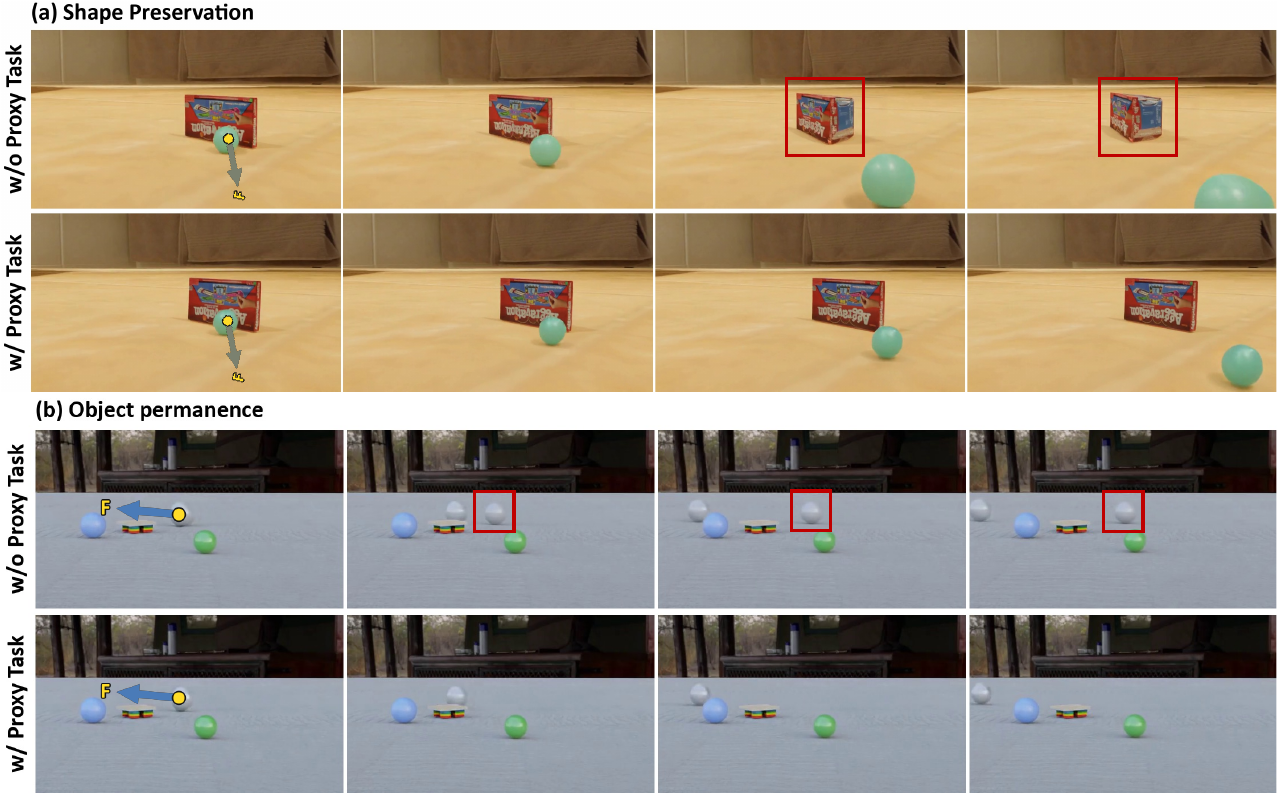}
  \caption{\textbf{Additional Ablation Results on Intervention Branch.} With object-state proxy supervision, \textbf{UATU} improves on both shape preservation and object permanence.}
  \label{suppl_fig:B_proxy}
\end{figure*}

\begin{figure*}[htbp]
  \centering
  \includegraphics[width=\linewidth]{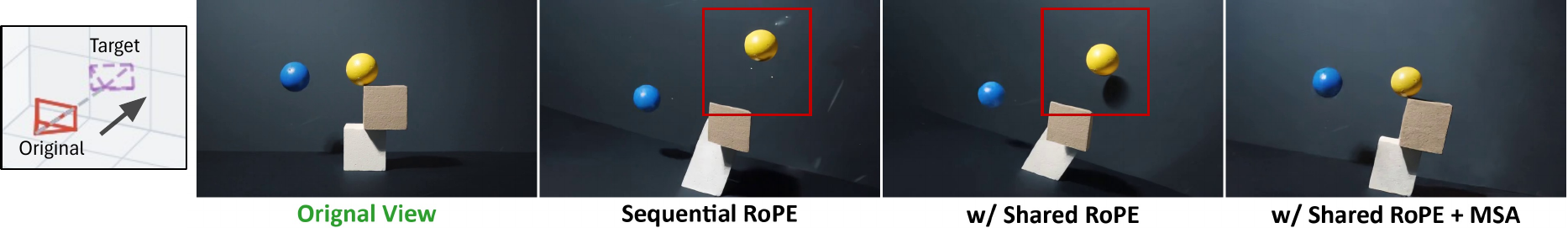}
  \caption{\textbf{Additional Ablation Results on Reposing Branch.} With MSA (Multi-Source Agreement) supervision, \textbf{UATU} maintains better spatial composition between objects. }
  \label{suppl_fig:B_msa}
\end{figure*}

\subsection{Training Objectives}
\label{suppl:objective}

\noindent\textbf{Flow Matching with Bridge-Aware Target Masking.}
Under rectified flow matching~\cite{lipman2022flow}, given clean target latent $\mathbf{z}_0 = \mathcal{E}(\mathbf{Y})$, Gaussian noise $\boldsymbol{\epsilon} \sim \mathcal{N}(\mathbf{0}, \mathbf{I})$, and noise level $\sigma \in [0, 1]$, we construct noisy latents $\mathbf{z}_\sigma = (1 - \sigma)\mathbf{z}_0 + \sigma\boldsymbol{\epsilon}$ and train the model to predict the target velocity $\mathbf{v} = \boldsymbol{\epsilon} - \mathbf{z}_0$.
Standard full-latent flow matching minimizes
\begin{equation}
  \mathcal{L}_{\text{flow}} = \frac{w(\sigma)}{C T' H' W'} \big\|\hat{\mathbf{v}}_\theta - \mathbf{v}\big\|_2^2,
  \label{eq:loss_flow_full}
\end{equation}
where $w(\sigma)$ is the Wan timestep weighting function.
In interventional tasks, however, observed context regions ($\mathbf{M}=0$) are already supplied via $\mathbf{z}_{\text{obs}}$ and moving foreground objects occupy a small fraction of the canvas; supervising all latents wastes gradient capacity on copying observed frames.
We therefore project $\mathbf{M}$ onto the latent grid $\tilde{\mathbf{M}} \in \{0, 1\}^{T' \times H' \times W'}$ aligned with the causal VAE's temporal grouping ($\mathcal{G}_0 = \{0\}$ and $\mathcal{G}_k = \{4k{-}3, 4k{-}2, 4k{-}1, 4k\}$ for $k = 1, \dots, T'{-}1$).
Because the onset $t_0$ (or $N_{\text{obs}}$) is randomly sampled at frame resolution rather than multiples of $4$, the transition boundary often falls inside a 4-frame chunk $\mathcal{G}_{k^\star}$, producing a \emph{mixed bridge latent} that straddles observed states and noisy future frames.
To ensure smooth motion transitions across this boundary, we take the temporal maximum across each chunk ($\max_{t \in \mathcal{G}_k} \mathbf{M}_t$) followed by nearest-neighbor spatial downsampling to $H' \times W'$, supervising both future latents and any mixed bridge token via \emph{target-region MSE}:
\begin{equation}
  \mathcal{L}_{\text{react}} = \frac{w(\sigma)}{C\,\|\tilde{\mathbf{M}}\|_1} \big\|\tilde{\mathbf{M}} \odot (\hat{\mathbf{v}}_\theta - \mathbf{v})\big\|_2^2.
  \label{eq:loss_react}
\end{equation}

\noindent\textbf{Auxiliary Proxy and Multi-Source Supervision.}
In the intervention branch, to encourage explicit object-state tracking under rapid motion, we tap intermediate tokens ($D=1536$) at the eighth dynamics encoder block (index~$7$, prior to residual injection) and apply a lightweight training-only MLP head 
that unpacks $2\times 2$ spatial logits per token onto the $T' \times H' \times W'$ grid.
On force-intervened samples, $\mathcal{L}_{\text{proxy}}$ (\cref{eq:proxy_loss}) supervises these logits against $8\times 8$ average-pooled ground-truth forced-object silhouettes over unobserved future latent frames, weighted by $\sigma^2$ to prioritize high-noise trajectory planning and warmed up via $r(s) = \min(s/100, 1)$ over optimizer steps $s$. The MLP head is discarded at inference.
As shown in \cref{suppl_fig:B_proxy}, proxy supervision improves object-shape preservation and reduces temporal flickering in predictions under force interventions.

In the reposing branch, on multiview training steps we draw a second distinct source camera $B \notin \{A, C\}$ with probability $p_{\text{msa}} = 0.25$ and apply $\mathcal{L}_{\text{MSA}}$ (\cref{eq:msa_loss}) over intermediate noise levels $[\sigma_{\min}, \sigma_{\max}] = [0.2, 0.8]$ from shared noisy target latents $\mathbf{z}_\sigma^C$, regularizing cross-view dynamic consistency without test-time cost. 
Direct reposing requires jointly recovering the spatial arrangement and motion of multiple objects from a single source view. MSA provides additional cross-view supervision, improving spatial coherence and motion consistency (\cref{suppl_fig:B_msa}).

\noindent\textbf{Total Training Objectives.}
Combining the primary flow-matching losses with each branch's auxiliary regularizer yields the overall training objectives:
\begin{align}
  \mathcal{L}_{\text{int}} &= \mathcal{L}_{\text{react}} + \lambda_{\text{proxy}}\, r(s)\,\sigma^2\,\mathcal{L}_{\text{proxy}}, \label{eq:loss_int} \\
  \mathcal{L}_{\text{repose}} &= \mathcal{L}_{\text{flow}} + \lambda_{\text{msa}}\,\mathcal{L}_{\text{MSA}}, \label{eq:loss_repose}
\end{align}
where $\lambda_{\text{proxy}} = 0.1$ (with $\mathcal{L}_{\text{proxy}} = 0$ on passive and removal samples) and $\lambda_{\text{msa}} = 0.1$.

\subsection{Training Data and Optimization}
\label{suppl:optimization}

\noindent\textbf{Datasets and Curriculum.}
The intervention branch is trained on $\sim$$14.6\text{K}$ paired passive-and-perturbed clips ($\approx 1{:}2$ original-to-perturbed ratio sharing matched pre-onset prefixes and motion-neutral captions) and $\sim$$10.8\text{K}$ paired original-and-counterfactual removal clips ($\approx 1{:}1$ ratio).
We select 9 scenarios for training and hold out the other 3 scenarios (\texttt{multi\_rolling\_balls}, \texttt{slide\_collide}, and \texttt{slide\_slope} that depict more complex compositional object motions) for further evaluation.
Training follows a progressive curriculum from single-object rolling and sliding primitives to multi-body GSO collisions and support structures.
The reposing branch is trained on synchronized multiview interaction subsets across our physical scenarios ($8\text{--}12$ stationary cameras per scene, with dynamic identity-pair sampling $A=C$ at probability $p_{\text{id}} = 0.1$), mixed with general multi-camera human-motion videos from SynCamVideo~\cite{bai2025syncammaster} ($30\%$ mixing ratio) to retain open-domain visual priors.

\noindent\textbf{Optimization and Inference.}
All models are trained in $\mathrm{BF16}$ mixed precision with gradient checkpointing using AdamW ($\text{lr}=1\times 10^{-4}$, weight decay $0.01$, effective batch size $16$) under the Wan rectified flow schedule ($1{,}000$ training timesteps, shift $5.0$).
At inference, we generate $81$-frame $832\times 480$ videos using $50$ sampling steps 
and classifier-free text guidance scale $5.0$. 

\clearpage

\section{Benchmarks}
\label{suppl:bench}

We evaluate \textbf{UATU} across paired synthetic physical benchmarks
and curated real-world Pexels video benchmarks covering all three tasks. 
All benchmark clips are standardized to $T=81$ frames at $832\times 480$ resolution and $16$\,fps.

\subsection{Synthetic Benchmarks}
\begin{figure*}[htbp]
  \centering
\includegraphics[width=\textwidth]{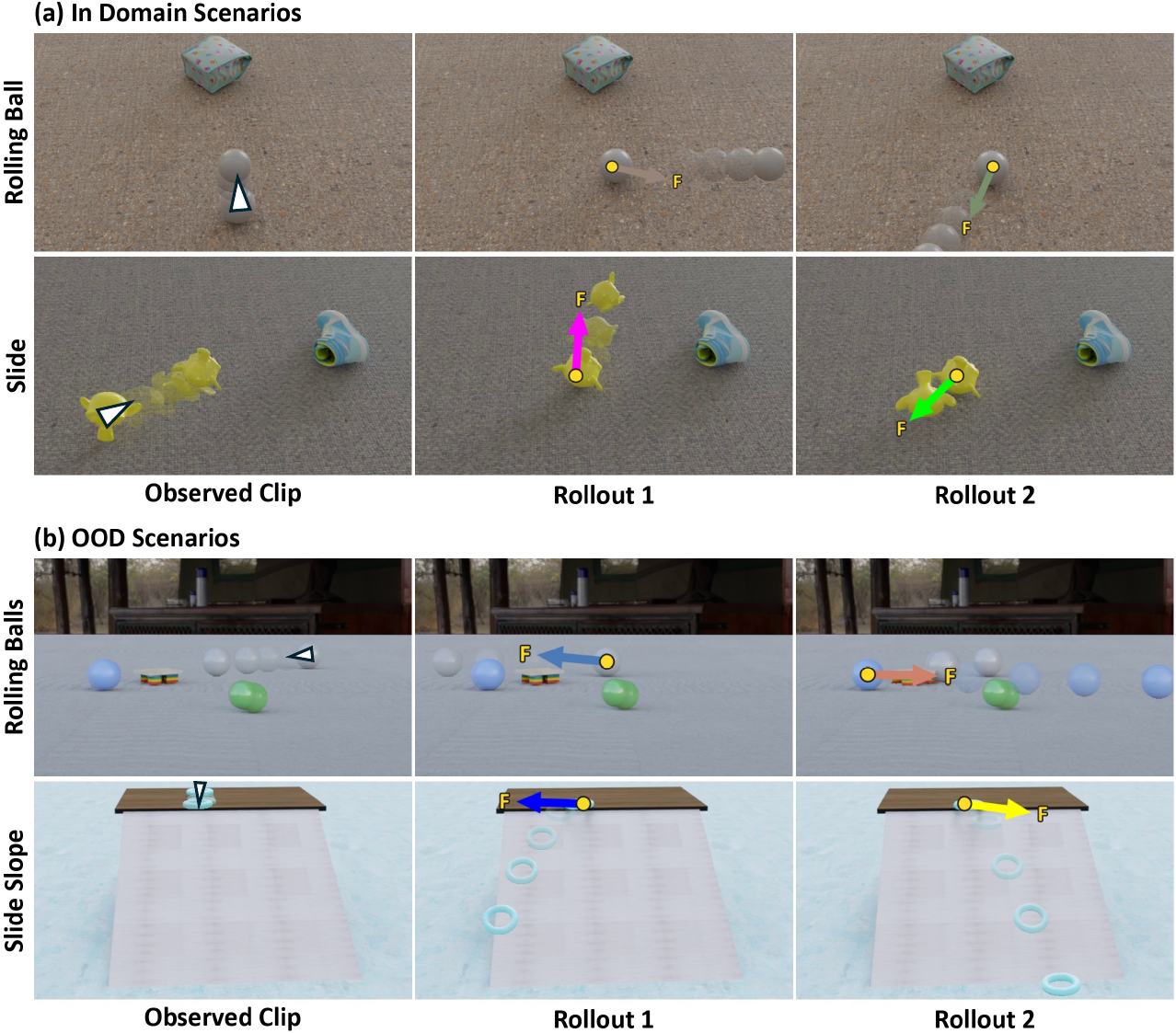}
  \caption{\textbf{Synthetic Force Intervention Benchmark.} Object trajectory starts are denoted with triangles $\textcolor{black}{\triangleleft}$.}
  \label{suppl_fig:C_synthetic_force_benchmark}
\end{figure*}

Held-out synthetic scenes are generated with our Kubric/PyBullet simulation pipeline (\cref{suppl:data}) using disjoint random seeds, object configurations, and HDRI/surface appearances unseen during training.

\noindent\textbf{Force Intervention Benchmark.}
The force benchmark contains $218$ evaluation clips across $9$ physical scenarios.
To evaluate both in-distribution fidelity and compositional generalization, the $9$ scenarios combine seen interaction primitives ($1$ to $2$ rolling objects with $0$ or $1$ static obstacle (\texttt{rolling\_ball(s)}), flat-surface sliding (\texttt{slide}), and table-edge drop (\texttt{slide\_down})) with held-out out-of-distribution (OOD) scenarios featuring harder multi-object collisions and inclined-plane friction dynamics (\texttt{multi\_rolling\_balls}, \texttt{slide\_collide} and \texttt{slide\_slope}, accounting for roughly half of the test clips) (\cref{suppl_fig:C_synthetic_force_benchmark}).
To evaluate force-direction adherence and target-object localization, we construct $109$ base dynamic scenes, each simulated under two distinct 3D force interventions applied to either the same object or different objects, with onset $t_0 \in \{4, \ldots, 16\}$.
Each intervened clip is paired with a non-intervened counterpart that shares the same initial state and identical frames over $[0, t_0)$.

\noindent\textbf{Counterfactual Object Removal Benchmark.}
\begin{figure*}[htbp]
  \centering
\includegraphics[width=\textwidth]{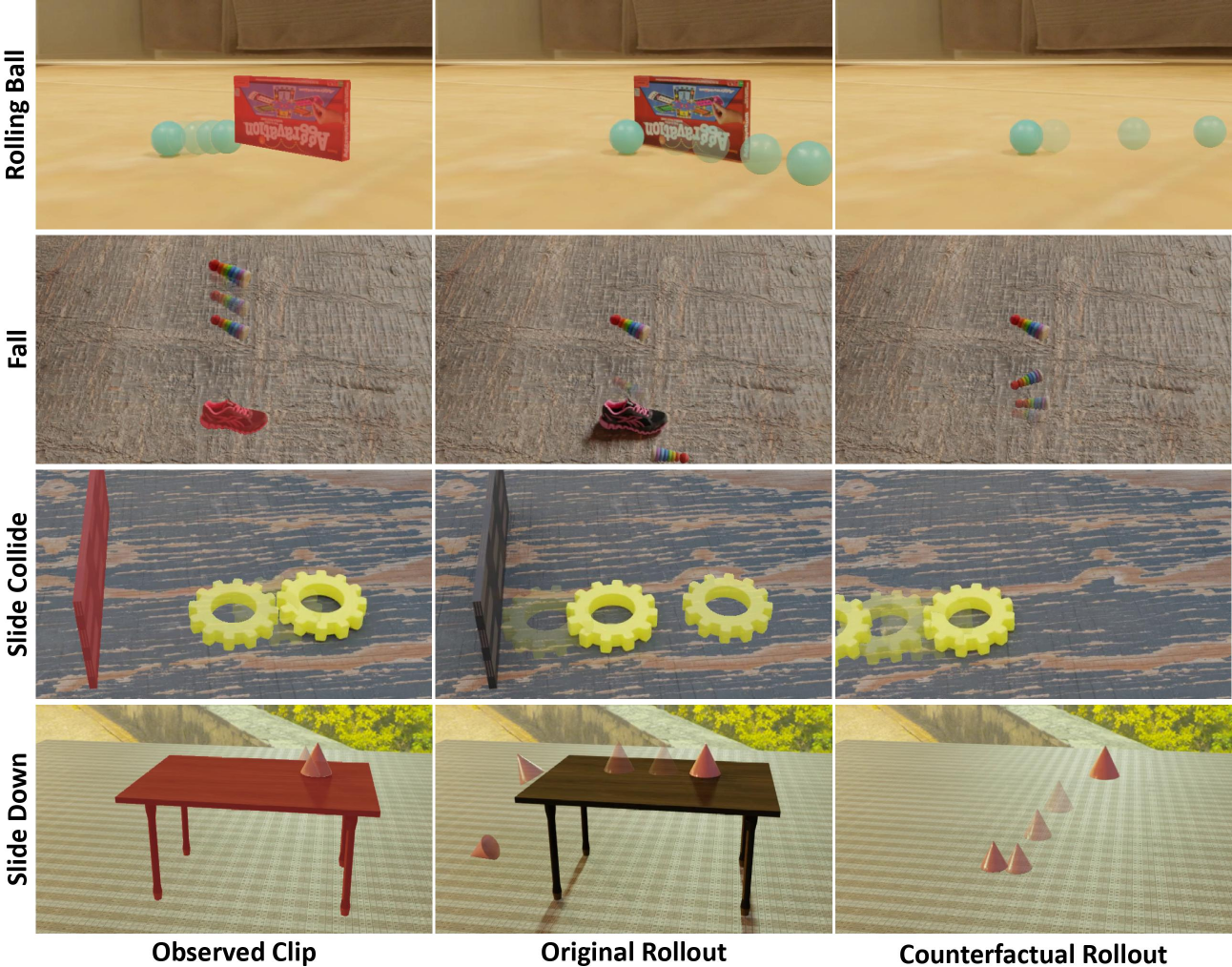}
  \caption{\textbf{Synthetic Counterfactual Object Removal Benchmark.} The removed object is denoted in translucent \textcolor{red}{red} mask.}
  \label{suppl_fig:C_synthetic_counterfactual_benchmark}
\end{figure*}

We select $50$ original-counterfactual video pairs from $5$ multi-object causal-interaction scenarios (\texttt{one\_rolling\_ball\_one\_static\_object}, \texttt{two\_rolling\_balls\_one\_static\_object}, \texttt{fall\_onto\_static\_object}, \texttt{slide\_down}, and \texttt{slide\_collide}).
All pairs are verified with a frame-$0$ seed visibility check and single-object scenes without inter-object interactions are excluded.
In each pair, one obstacle or interacting object is deleted prior to observed $t_0$ while keeping the camera and initial states of all surviving objects identical, isolating downstream physical consequences such as unobstructed rolling, altered secondary collisions, or unsupported free fall.
The benchmark overview is in \cref{suppl_fig:C_synthetic_counterfactual_benchmark}.

\noindent\textbf{Synthetic Multiview Reposing Benchmark.}
We construct $76$ held-out dynamic multiview scenes rendered synchronously from $8$ calibrated cameras ($532$ source-target pairs from source \texttt{view\_01} to target \texttt{views 02--08}).
We retain the scene's initial camera as the source view and select seven target viewpoints from an azimuth--elevation grid around a shared look-at point, keeping the camera-to-target distance fixed.
The grid spans azimuth offsets of $\pm90^\circ$ and elevation offsets from $-25^\circ$ to $15^\circ$ relative to the source, with absolute elevations clipped to $[5^\circ, 55^\circ]$.
All cameras remain stationary throughout each clip.

\subsection{Real-World Pexels Benchmarks}

\begin{figure*}[htbp]
  \centering
\includegraphics[width=\textwidth]{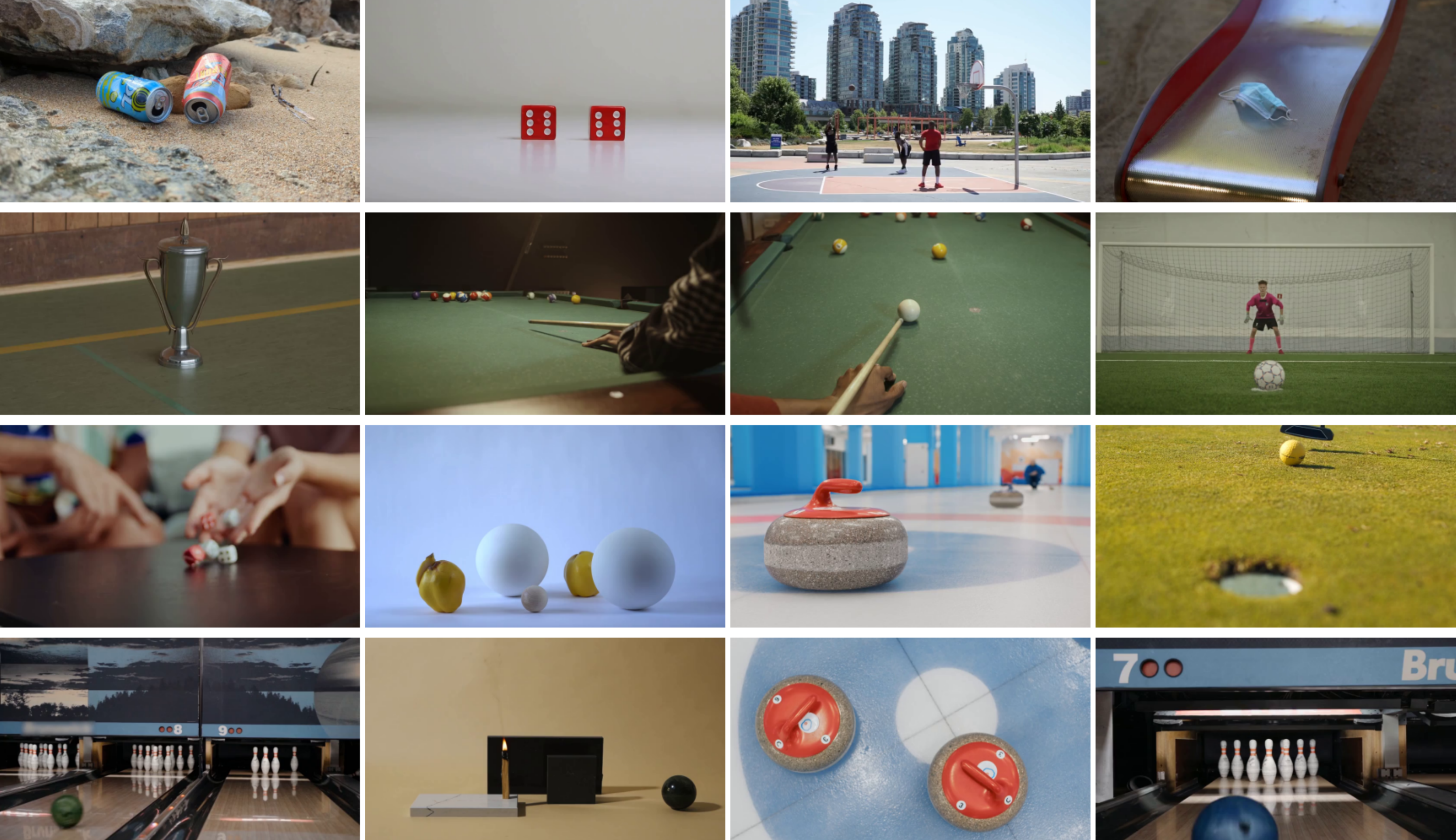}
  \caption{\textbf{An Overview of Real-world Clips Curated from Pexels.}}
  \label{suppl_fig:C_pexels_benchmark}
\end{figure*}

To evaluate zero-shot sim-to-real transfer on natural videos without simulator ground truth, we curate $80$ task-specific real-world clips from Pexels, shown in \cref{suppl_fig:C_pexels_benchmark}.
Source videos are aspect-ratio cover-cropped and resized to $832\times 480$ at $16$\,fps ($81$ frames).

\begin{figure}[t]
  \centering
  \includegraphics[width=\linewidth]{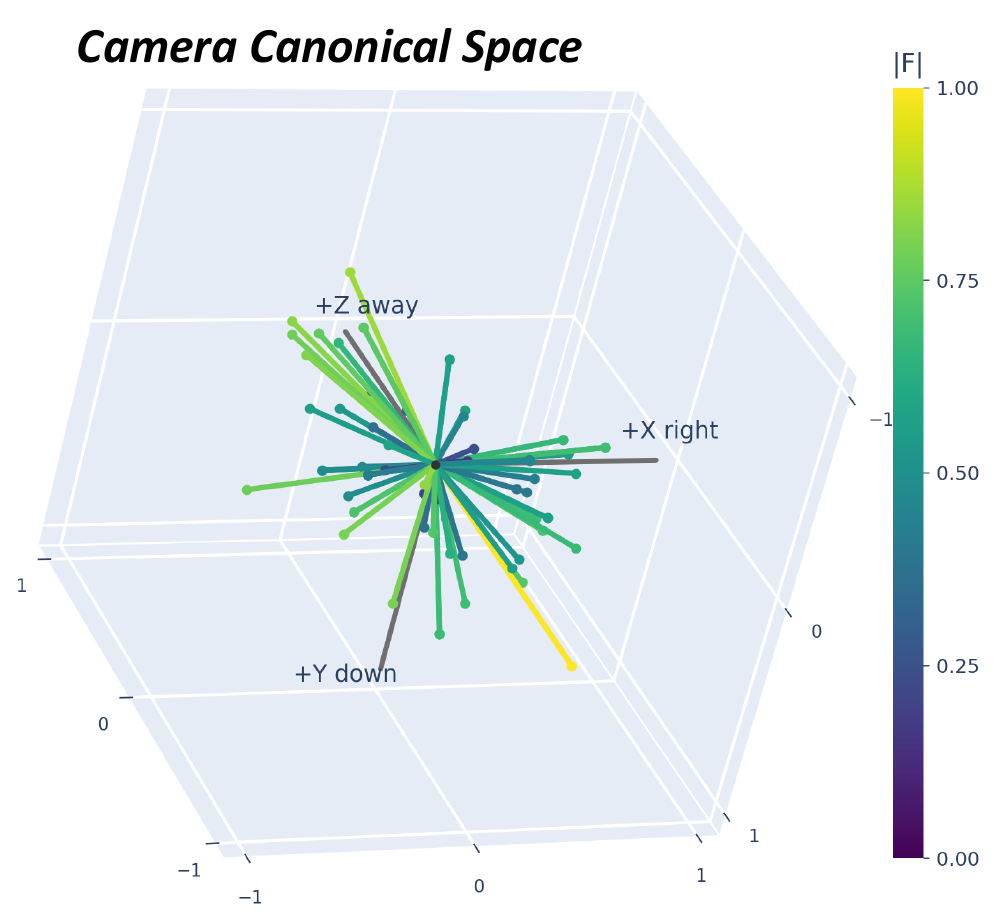}
  \caption{\textbf{Visualization of Force Direction and Intensity used in Pexels Benchmark}. The forces are normalized and shown in camera canonical space.}
  \label{suppl_fig:C_force_direction}
\end{figure}

\begin{figure*}[htbp]
  \centering
\includegraphics[width=\textwidth]{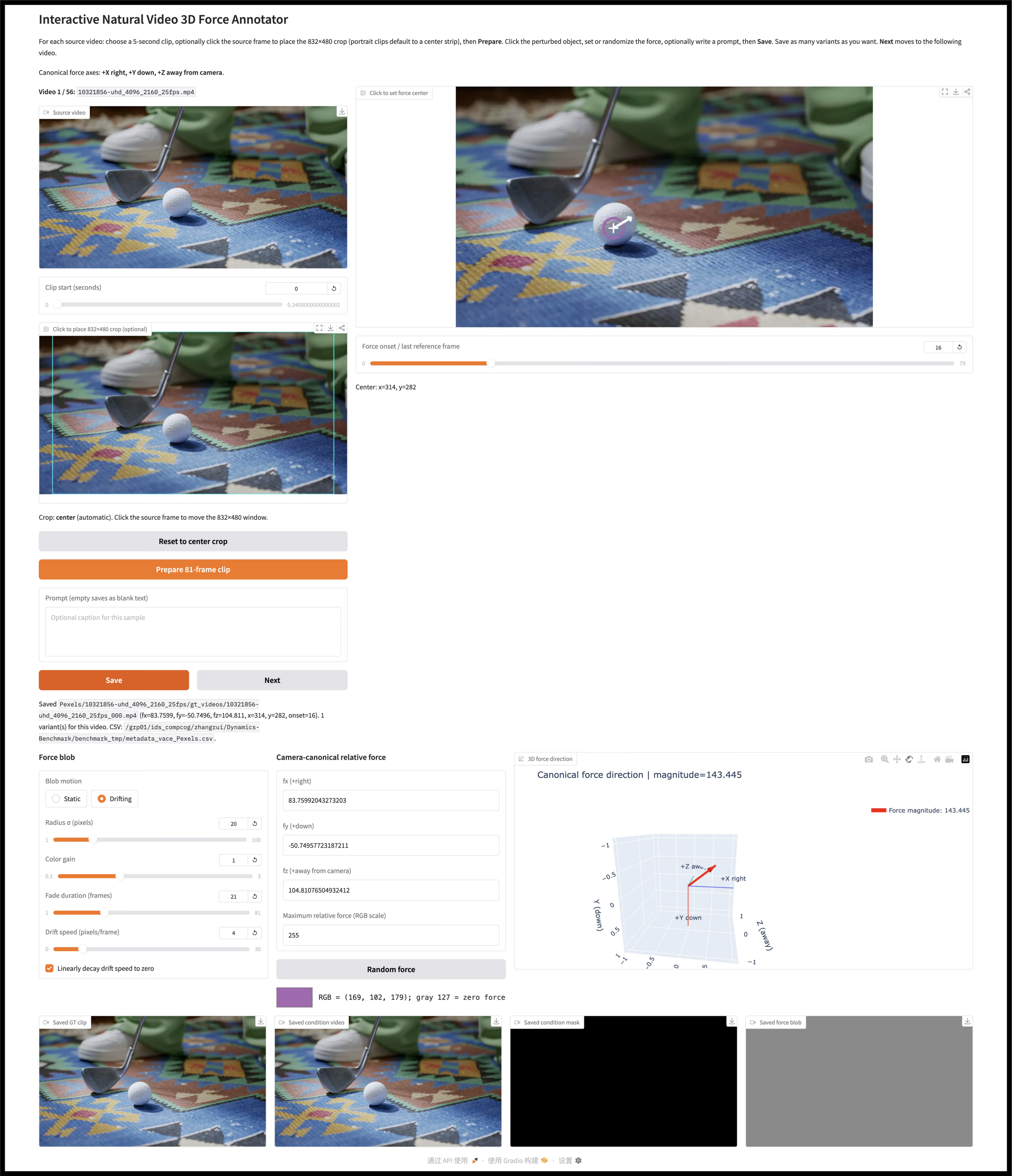}
  \caption{\textbf{Custom Interactive 3D Force Annotation Interface.}}
  \label{suppl_fig:C_force_annotator}
\end{figure*}

\noindent\textbf{Force Intervention Curation.}
We select clips containing clear rigid or articulated objects either at rest or in ongoing motion (e.g., billiard balls, dice, ping-pong balls, golf balls, sliding props).
Using a custom interactive 3D force-annotation interface (\cref{suppl_fig:C_force_annotator}), annotators position the $832\times 480$ crop window, choose the $81$-frame clip window and force onset frame $t_0$, click on the target object at $t_0$ to set the pixel anchor $(u_0, v_0)$ and Gaussian blob radius, and specify (or sample) a 3D camera-canonical force $\mathbf{f}_{\text{cam}} = (f_x, f_y, f_z)$ (\texttt{+x} right, \texttt{+y} down, \texttt{+z} away) with live 3D vector visualization and a motion-neutral scene caption to render the 3D force blob (\cref{suppl:repr}). 
For each clip, we randomly sample one or multiple forces on the same/different onset frame $t_0$, and construct a total of $143$ cases (\cref{suppl_fig:C_force_direction}).

\begin{figure*}[htbp]
  \centering
\includegraphics[width=\textwidth]{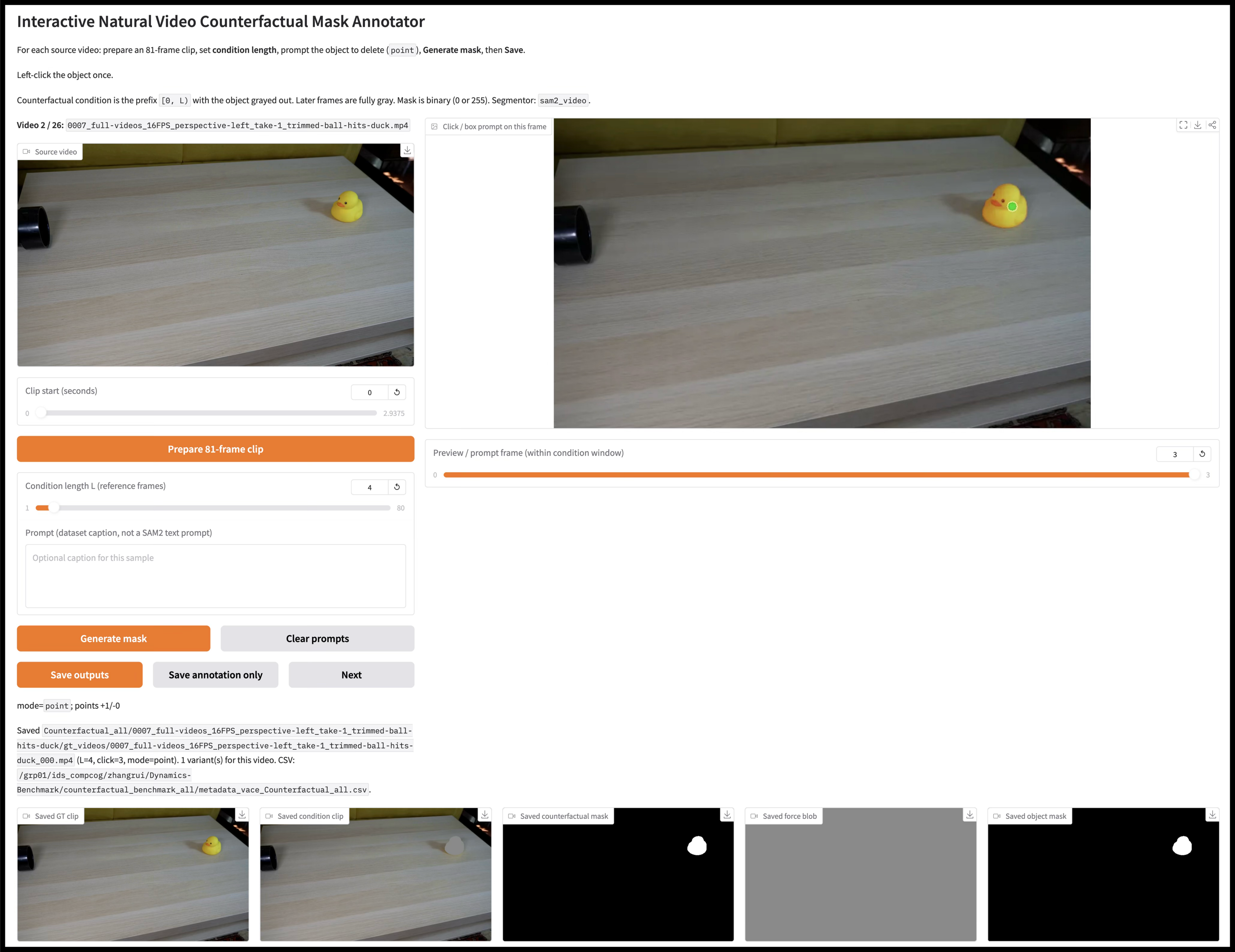}
  \caption{\textbf{Custom Interactive Counterfactual Mask Annotation Interface.}}
  \label{suppl_fig:C_counterfactual_annotator}
\end{figure*}

\noindent\textbf{Counterfactual Removal Curation.}
We collect cases from Pexels and Physics-IQ~\cite{motamed2026generative} and build an interactive counterfactual mask annotation interface (\cref{suppl_fig:C_counterfactual_annotator}).
Specifically, annotators specify a short observed prefix $t_0$ and place positive/negative clicks or bounding boxes on the target object at frame~$0$. SAM\,2 tracks the target segmentation across all $81$ frames, and the resulting mask is 
then fused with the temporal mask to construct the counterfactual mask (\cref{suppl:repr}).

\noindent\textbf{Video Reposing Curation.}
We collect $32$ dynamic Pexels clips spanning diverse rigid, deformable, and fluid motions (e.g., falling straws, splashing waves, rolling objects) and pair each clip with $8$ canonical target camera transformations (pan left/right, tilt up/down, zoom in/out, and compound orbital viewpoints), yielding $256$ target generations per method. 

\subsection{Evaluation Metrics and Formulations}

\noindent\textbf{Object Tracking and Trajectory Accuracy.}
On synthetic benchmarks for force intervention and counterfactual removal, we initialize SAM\,2 using exact ground-truth frame-$0$ instance masks for every evaluated object $k$ (excluding the removed object in counterfactual editing).
At each frame $t \in \{0, \dots, T-1\}$, SAM\,2 predicts a binary mask $\hat{M}_{k,t} \in \{0,1\}^{H\times W}$ with visibility indicator $\hat{v}_{k,t} = \mathbb{I}[|\hat{\Omega}_{k,t}| > 0]$ ($\hat{\Omega}_{k,t}$ is the foreground pixel sets) and 2D foreground centroid $\hat{\mathbf{p}}_{k,t} = (\hat{x}_{k,t}, \hat{y}_{k,t})$, compared against ground-truth mask $M_{k,t}$, visibility $v_{k,t}$, and centroid $\mathbf{p}_{k,t}$.
Metrics are reported separately for \textbf{target} objects (the directly forced object, or surviving objects whose ground-truth trajectories diverge after removal) and \textbf{all} non-removed objects:
\begin{itemize}
    \item \textbf{Visibility-Penalized ATE (\texttt{ATE}):} Conditional trajectory error alone can reward models whose objects vanish during fast late-stage motion. We therefore evaluate a symmetric visibility-aware ATE over the post-intervention window $\mathcal{T}$ ($t \in [t_0, T-1]$ for force; $t \in [0, T-1]$ for counterfactual removal), normalized by the image diagonal $D = \sqrt{H^2 + W^2}$:
    \begin{equation}
      e_{k,t} =
      \begin{cases}
        \min\!\left(\dfrac{\|\hat{\mathbf{p}}_{k,t} - \mathbf{p}_{k,t}\|_2}{D},\, 1\right), & v_{k,t}=1 \land \hat{v}_{k,t}=1, \\[6pt]
        1, & v_{k,t} \neq \hat{v}_{k,t}, \\
        0, & v_{k,t}=0 \land \hat{v}_{k,t}=0,
      \end{cases}
      \label{eq:suppl_ate_vis}
    \end{equation}
    with $\operatorname{ATE}_k = \frac{1}{|\mathcal{T}|}\sum_{t \in \mathcal{T}} e_{k,t}$. This formulation penalizes both premature object disappearance ($v_{k,t}=1, \hat{v}_{k,t}=0$) and false persistence after ground-truth exit ($v_{k,t}=0, \hat{v}_{k,t}=1$).
    \item \textbf{PISA-Scaled ATE (\texttt{ATE PISA}):} Following PISA~\cite{li2025pisa}, on mutually visible frames $\mathcal{T}_{\text{vis}} = \{t : v_{k,t} = \hat{v}_{k,t} = 1\}$, we compute normalized $L_1$ coordinate error:
    \begin{equation}
      \operatorname{ATE}_{\text{PISA},k} = \frac{1}{|\mathcal{T}_{\text{vis}}|} \sum_{t \in \mathcal{T}_{\text{vis}}} \frac{|\hat{x}_{k,t} - x_{k,t}| + |\hat{y}_{k,t} - y_{k,t}|}{2\sqrt{2}\,H}.
    \end{equation}
    \item \textbf{Mask Chamfer Distance (\texttt{Chamfer}):} To measure 2D shape fidelity on $t \in \mathcal{T}_{\text{vis}}$, we compute the bidirectional Euclidean Distance Transform (EDT) distance between foreground pixel sets $\hat{\Omega}_{k,t}$ and $\Omega_{k,t}$, scaled by $\sqrt{2}\,H$:
    \begin{equation}
      \begin{aligned}
        d_{\text{CD}}(\hat{\Omega}, \Omega) = \frac{1}{\sqrt{2}\,H}\!\Bigg(
          &\frac{1}{|\hat{\Omega}|}\!\sum_{\mathbf{u}\in\hat{\Omega}} \min_{\mathbf{v}\in\Omega}\|\mathbf{u}-\mathbf{v}\|_2 \\
          &\quad + \frac{1}{|\Omega|}\!\sum_{\mathbf{v}\in\Omega} \min_{\mathbf{u}\in\hat{\Omega}}\|\mathbf{v}-\mathbf{u}\|_2
        \Bigg).
      \end{aligned}
    \end{equation}
\end{itemize}

\noindent\textbf{Intervention Response Ratio.}
In practice, we compute a calibrated variant~\cref{eq:response_ratio} on a fixed reference support (\cref{eq:suppl_rr}), which (i) uses the same eligible frames for numerator and denominator, (ii) assigns zero credit when the prediction loses the object, and (iii) is bounded in 
$[-1, 1]$. All reported RR values use this variant.
To test whether predictions follow the causal intervention rather than replaying the unperturbed dynamics, let $\mathcal{E}_k$ denote post-onset frames where the intervened ground-truth mask is visible ($t \ge t_0$ for force; $t \ge \max(1, t_{\text{div}})$ for counterfactual removal, where $t_{\text{div}}$ is the first of $3$ consecutive frames with $>10^{-3}$ world-unit trajectory divergence) and mean reference separation satisfies $\frac{1}{|\mathcal{E}_k|}\sum_{t\in\mathcal{E}_k}\|\mathbf{p}^{\text{orig}}_{k,t} - \mathbf{p}^{\text{int}}_{k,t}\|_2 > 10^{-3}H$.
Define per-frame same-support credit:
\begin{equation}
  c_{k,t} =
  \begin{cases}
    \|\hat{\mathbf{p}}_{k,t} - \mathbf{p}^{\text{orig}}_{k,t}\|_2
    - \|\hat{\mathbf{p}}_{k,t} - \mathbf{p}^{\text{int}}_{k,t}\|_2, & \hat{v}_{k,t} = 1, \\
    0, & \hat{v}_{k,t} = 0,
  \end{cases}
  \label{eq:suppl_rr_credit}
\end{equation}
and aggregate into the calibrated Response Ratio:
\begin{equation}
  \mathrm{RR}_k =
  \frac{\sum_{t \in \mathcal{E}_k} c_{k,t}}
       {\sum_{t \in \mathcal{E}_k} \|\mathbf{p}^{\text{orig}}_{k,t} - \mathbf{p}^{\text{int}}_{k,t}\|_2}
  \in [-1, 1].
  \label{eq:suppl_rr}
\end{equation}
By the triangle inequality, $|c_{k,t}| \le \|\mathbf{p}^{\text{orig}}_{k,t} - \mathbf{p}^{\text{int}}_{k,t}\|_2$, guaranteeing $\mathrm{RR}_k \in [-1, 1]$, where $+1$ matches the intervened world and $-1$ replays the non-intervened twin. Assigning zero credit when $\hat{v}_{k,t}=0$ while keeping the denominator intact prevents lost tracks from shrinking the normalization; because frequent track loss can pull negative scores toward zero, $\mathrm{RR}$ is always interpreted alongside visibility-penalized \texttt{ATE}. 

\noindent\textbf{Tracker-Free Motion Masks.}
We also adopt tracker-independent metrics following Physics-IQ~\cite{motamed2026generative} as a complementary evaluation. 
Comparing predicted $\hat{A}_t$ and ground-truth $A_t$ motion masks we report: (i) \textbf{Spatial IoU} on collapsed temporal unions $U = \bigvee_{t=1}^{T-1} A_t$; (ii) \textbf{Spatio-temporal IoU} averaged per frame over $t \ge 1$ (scoring jointly static frames with $\hat{A}_t = A_t = \emptyset$ as $1$); and (iii) \textbf{Weighted Spatial IoU}, weighting union pixels by temporal occupancy $w(\mathbf{u}) = \sum_{t=1}^{T-1} A_t(\mathbf{u})$:
\begin{equation}
  \operatorname{IoU}_{\text{w}} =
  \frac{\sum_{\mathbf{u} \in \hat{U} \cap U} \min\!\big(\hat{w}(\mathbf{u}),\, w(\mathbf{u})\big)}
       {\sum_{\mathbf{u} \in \hat{U} \cup U} \max\!\big(\hat{w}(\mathbf{u}),\, w(\mathbf{u})\big)}.
\end{equation}

\noindent\textbf{Visual Quality and VBench Metrics.}
On synthetic force benchmarks, we report pixel MSE, PSNR (capped at $100$\,dB per frame), SSIM, AlexNet LPIPS, and pooled Fr\'echet Video Distance (FVD) extracted via a Kinetics-400 TorchScript I3D network ($224\times 224$ trilinear resize, $400$-d embeddings).
For uncalibrated real-world video reposing on Pexels, where paired target-view ground truth does not exist, we evaluate all $256$ generated clips per method on five VBench~\cite{huang2024vbench} dimensions using: \emph{Imaging Quality} (MUSIQ), \emph{Motion Smoothness} (AMT frame-interpolation prior), \emph{Subject Consistency} (inter-frame DINO cosine similarity), \emph{Background Consistency} (inter-frame CLIP similarity), and \emph{Aesthetic Quality} (LAION aesthetic predictor).

\clearpage\onecolumn\twocolumn

\section{Baseline Implementation}
\label{suppl:baseline}

To ensure fair comparisons across different architectures, we standardize all baseline inputs from the exact same physical annotations and align all generated outputs to $81$-frame, $832\times 480$, $16$\,fps H.264 clips prior to evaluation.

\noindent\textbf{Force Intervention Baselines.}
Existing force-conditioned generators are single-frame image-to-video (I2V) models that accept only 2D image-plane force encodings and cannot observe pre-intervention momentum on $[0, t_0)$.
For all I2V baselines, we extract the ground-truth onset frame $t_0$ as the conditioning image, project the world-space force $\mathbf{f}_{\text{world}}$ into camera coordinates $(f_x, f_y, f_z)$ via the camera extrinsic matrix ($f_x = \mathbf{f}_{\text{world}}\cdot\mathbf{c}_x$, $f_y = -\mathbf{f}_{\text{world}}\cdot\mathbf{c}_y$, $f_z = -\mathbf{f}_{\text{world}}\cdot\mathbf{c}_z$), and normalize in-plane magnitude to $\tilde{f} = \min(\|(f_x, f_y)\|_2 / F_{\max},\, 1)$ with $F_{\max}=300$ (discarding out-of-plane $f_z$, which 2D baselines cannot represent).
For output alignment, we prepend the ground-truth pre-intervention prefix $[0, t_0)$ to the baseline's generated rollout (retaining generated frame~$0$ as reconstructed frame~$t_0$) then truncating to $81$ frames, or repeating the final generated frame if $t_0 + T_{\text{gen}} < 81$:
\begin{itemize}
    \item \textbf{Force Prompting}~\cite{gillman2026force}: point-force ControlNet built on CogVideoX-5B-I2V. Onset frames are resized to its native $720\times 480$ resolution, with poke coordinates mapped to y-up pixel coordinates and angle $\theta = \operatorname{atan2}(-f_y, f_x) \bmod 360^\circ$. Each $49$-frame generated rollout at $8$\,fps is upsampled to $16$\,fps, bilinearly resized back to $832\times 480$ and stitched onto $[0, t_0)$ (frames beyond $t=80$ are discarded).
    \item \textbf{StreamForce}~\cite{wang2026streaming}: causal streaming force-controlled Wan2.1-I2V student model. We condition on frame $t_0$ at native $832\times 480$ ($16$\,fps) using y-up projected 2D point-force maps ($\theta = \operatorname{atan2}(-f_y, f_x) \bmod 360^\circ$). Its $81$-frame rollout starting at $t_0$ is appended to $[0, t_0)$ and sliced to $81$ frames.
    \item \textbf{PhyCo}~\cite{narayanan2026phyco}: multi-branch physical ControlNet on Cosmos-Predict2-2B-Video2World. Each sample provides onset frame $t_0$, an uncompressed RLE binary target mask (from Kubric segmentation at $t_0$ on synthetic clips, or SAM\,2 on Pexels), normalized force $\tilde{f}$, and y-down image angle $\theta = \operatorname{atan2}(f_y, f_x) \bmod 360^\circ$. Running with \texttt{--dynamic\_controlnet} and \texttt{props\_of\_interest=["force"]} activates only the force/direction branch (\texttt{controlnet\_3}, scale $1.0$) while the friction/bounciness (\texttt{controlnet\_1}) and deformability (\texttt{controlnet\_2}) branches are disabled, so their (default-valued) inputs have no effect.
    Native $24$\,fps, $768\times 432$ outputs ($117$ frames) are nearest-neighbor resampled to $16$\,fps, bilinearly resized to $832\times 480$, and stitched with $[0, t_0)$ to $81$ frames.
    \item \textbf{VACE}~\cite{jiang2025vace}: pretrained \texttt{Wan2.1-VACE-1.3B} supports video completion but lacks native force conditioning. We therefore provide the pre-intervention prefix together with four additional ground-truth frames after intervention onset, forming the conditioning clip $[0, t_0+4)$. This gives VACE access to early post-intervention motion, allowing it to serve as a motion-informed video-completion baseline.
\end{itemize}

\noindent\textbf{Counterfactual Object Removal Baselines.}
\begin{itemize}
    \item \textbf{VACE}~\cite{jiang2025vace}: pretrained \texttt{Wan2.1-VACE-1.3B} given the identical conditioning tensor as \textbf{UATU}---on the observed prefix $[0, t_0)$, target-object pixels are masked white ($255$) and filled with neutral gray ($127$), while frames $[t_0, T)$ are fully masked ($255$) and gray-filled so the model must jointly inpaint the deleted object and roll out the post-prefix dynamics.
    \item \textbf{VOID}~\cite{motamed2026void}: official four-stage VLM-guided counterfactual object and interaction deletion pipeline. We follow the official VOID code to run the four-stage pre-processing pipeline (we use Kimi K3 in the VLM analysis step).
    Because VOID mirror-pads $81$-frame inputs to $85$ frames and writes a $12$\,fps container header, we slice frames $0\text{--}80$ (dropping the $4$ mirror-padded tail frames) and re-stamp timestamps to $16$\,fps lossless H.264 (\texttt{CRF 0}) without temporal resampling so frame indices stay aligned with ground truth.
\end{itemize}

\noindent\textbf{Video Reposing Baselines.}
\begin{itemize}
    \item \textbf{GCD}~\cite{van2024generative}: Stable Video Diffusion-based direct camera-conditioned generator operating in frame-$0$ viewpoint-jump mode (\texttt{move\_time=0}) at its native $384\times 256$ resolution. GCD accepts only spherical $(\Delta\text{azimuth}, \Delta\text{elevation}, \Delta r)$ offsets around a scene look-at point and predicts $14$ frames per pass. We follow its convention and center-crop inputs to $3{:}2$, resize to $384\times 256$, and execute $6$ consecutive $14$-frame windows (overlapping the final window by $3$ frames to avoid frame padding) to form $81$-frame $16$\,fps videos.
    \item \textbf{ReCamMaster}~\cite{bai2025recammaster}: \texttt{Wan2.1}-based trajectory-conditioned video re-renderer generating $81$ frames at $832\times 480$ ($16$\,fps). 
    Because instantaneous frame-$0$ camera jumps are out-of-distribution for trajectory-conditioned re-renderers, on synthetic scenes we construct smooth $21$-step world-space camera orbits from source \texttt{view\_01} to each stationary target view and convert poses into source-relative coordinates $T_{\text{src},0}^{-1} T_{\text{tgt},t}$; on Pexels, we apply matched continuous preset trajectories terminating at the exact same target poses as our direct-jump camera presets.
    \item \textbf{ReDirector}~\cite{park2026redirector}: dense ray-conditioned camera-control model generating $81$ frames at $832\times 480$ ($16$\,fps). 
On synthetic scenes, signed Kubric sensor parameters are converted to calibrated OpenCV intrinsics adjusted for $832\times 480$ resize/center-crop ($910$\,px focal length on both axes), and smooth $\mathrm{SO}(3)$ quaternion SLERP orbits around the world origin are transformed into the source camera frame across all $81$ ray-conditioned frames. 
For uncalibrated Pexels clips, we first run \textbf{ViPE} per clip to estimate source camera-to-world poses and pixel intrinsics, applying the calibrated source intrinsics along the preset target trajectories.
\end{itemize}

\clearpage

\section{Human Study}
\label{suppl:human}

\begin{figure*}[htbp]
  \centering
\includegraphics[width=\textwidth]{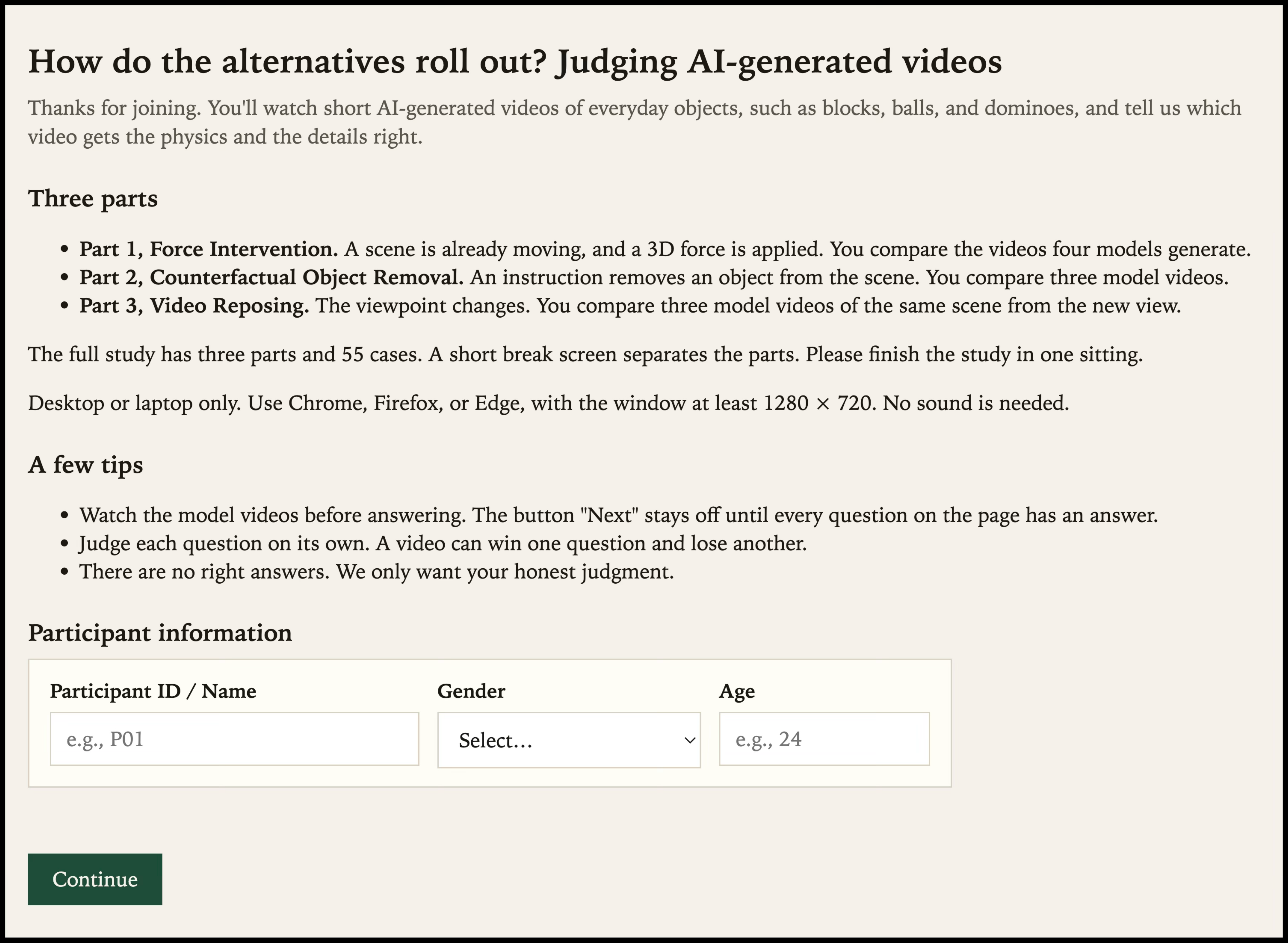}
  \caption{\textbf{Landing Page Instructions in Human Study.}}
  \label{suppl_fig:C_human_study_front_page}
\end{figure*}

\begin{figure*}[htbp]
  \centering
\includegraphics[width=\textwidth]{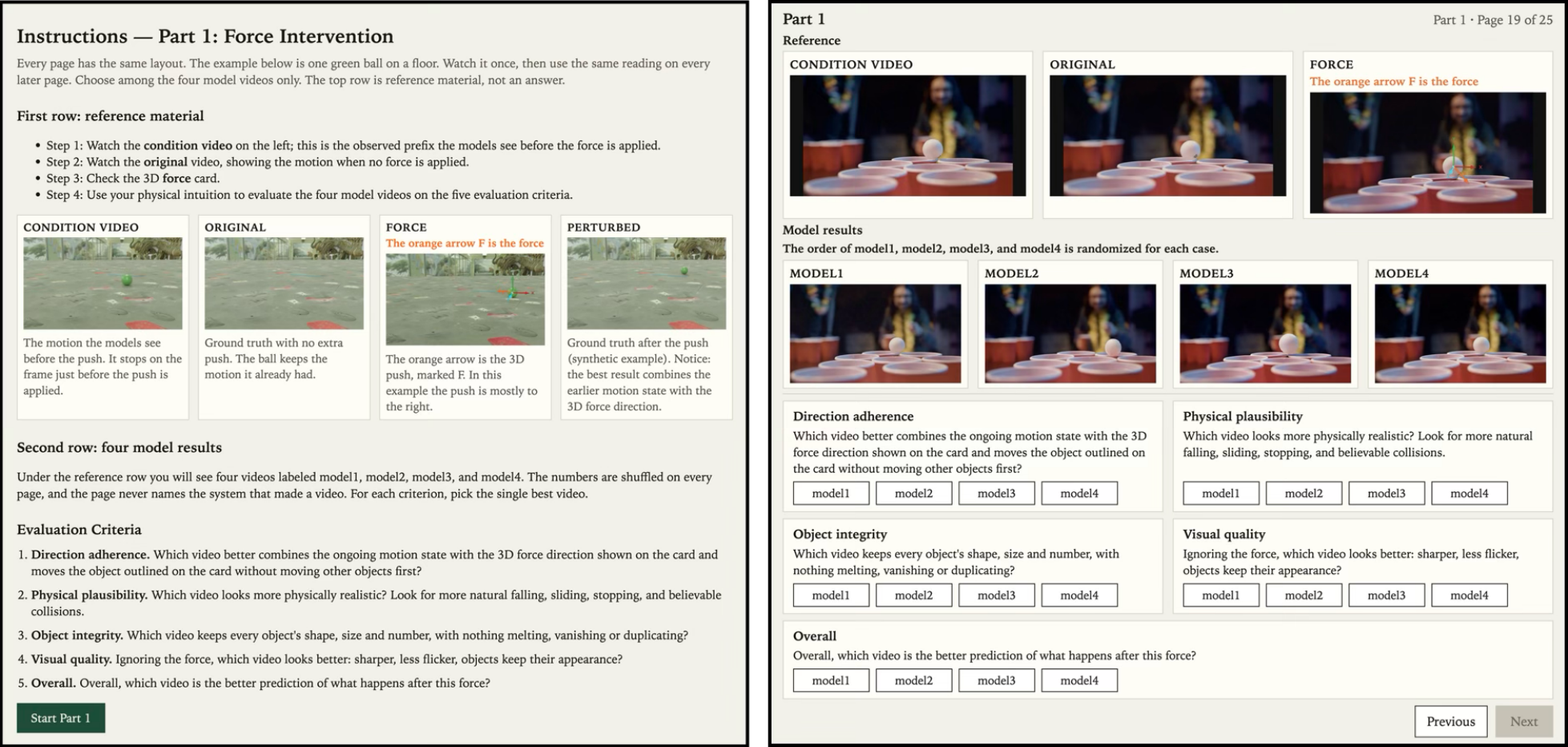}
  \caption{\textbf{Human Study Part $1$: Force Intervention Prediction.}}
  \label{suppl_fig:C_human_study_pt1}
\end{figure*}

\begin{figure*}[htbp]
  \centering
\includegraphics[width=\textwidth]{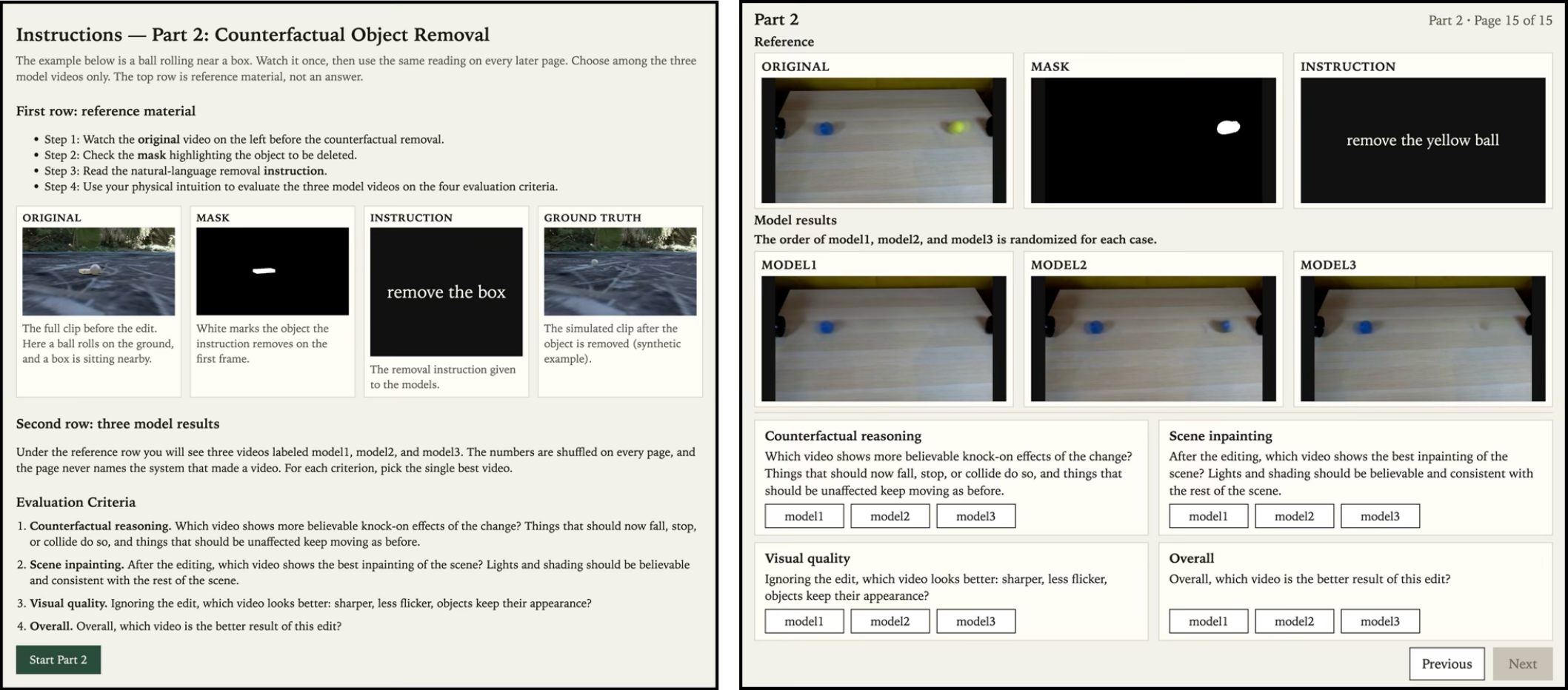}
  \caption{\textbf{Human Study Part $2$: Counterfactual Object Removal.}}
  \label{suppl_fig:C_human_study_pt2}
\end{figure*}

\begin{figure*}[htbp]
  \centering
\includegraphics[width=\textwidth]{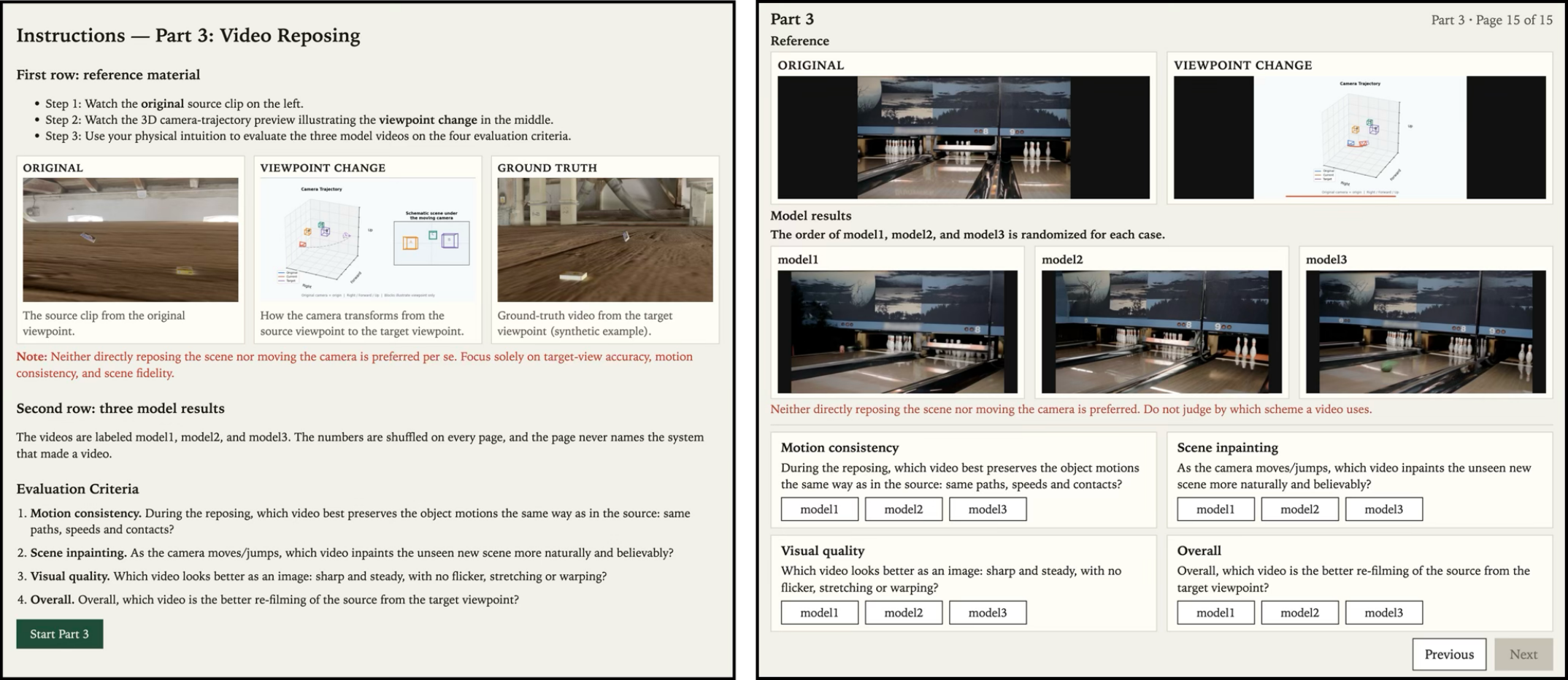}
  \caption{\textbf{Human Study Part $3$: Video Reposing.}}
  \label{suppl_fig:C_human_study_pt3}
\end{figure*}

Automated pixel and tracker metrics cannot fully capture high-level physical plausibility on uncalibrated real-world videos or under severe viewpoint changes. We therefore conduct a blind, multi-alternative forced-choice (mAFC) human preference study via a custom web interface served in a single sitting across all three tasks.

\noindent\textbf{Interface and Instructions.}
On the landing page (\cref{suppl_fig:C_human_study_front_page}), participants read an overview of the three-part evaluation protocol and provide basic participant information by consent (ID/name, gender, and age).
Before beginning the scored trials of each part, participants first read a concise task briefing summarizing the conditioning signal, and then inspect an interactive worked example illustrating the reference inputs, expected physical behavior, and criterion definitions.
The interface enforces full completion on every page, keeping the navigation button disabled until all criteria for the current case have been answered. Participants are asked to finish the evaluation in one sitting. 

\noindent\textbf{Study Composition.}
The study comprises $55$ evaluation cases mixing held-out synthetic scenes and zero-shot Pexels real-world clips across three parts, completed by $30$ participants:
\begin{enumerate}
    \item \textbf{Part~1 --- Force Intervention ($25$ cases, $n=750$ ratings/criterion, 4AFC):} $25$ cases comparing \textbf{Ours}, \textbf{Force Prompting}, \textbf{StreamForce}, and \textbf{PhyCo}. Participants view the observed pre-force conditioning clip alongside a reference card outlining the target object and rendering the 3D force arrow. 
    \item \textbf{Part~2 --- Counterfactual Object Removal ($15$ cases, $n=450$ ratings/criterion, 3AFC):} $15$ cases comparing \textbf{Ours}, \textbf{VACE}, and \textbf{VOID}. Participants view the original unedited video, a highlighted segmentation overlay of the object to be deleted, and a natural-language removal instruction (e.g., \emph{``remove the wall''}). 
    \item \textbf{Part~3 --- Video Reposing ($15$ cases, $n=450$ ratings/criterion, 3AFC):} $15$ cases comparing \textbf{Ours}, \textbf{ReCamMaster}, and \textbf{ReDirector}.
    Participants view the source video alongside a 3D camera-trajectory preview illustrating the target viewpoint transformation, and are explicitly instructed not to favor direct jumps or smooth camera motion per se, and to judge solely by the motion consistency and scene fidelity.
\end{enumerate}

\noindent\textbf{Subject Information.}
We recruited $30$ subjects ($19$ male and $11$ female), aged $21$ to $28$ years (mean $26.3 \pm 1.8$), all of whom had a college education or higher.
The model that produced each video was hidden from the subjects throughout the study, and the order of models was randomized on every screen. All subjects gave informed consent, and responses were stored anonymously.
Detailed subject information is listed in \cref{tab:suppl_subjects}.

\begin{table}[t]
\centering
\caption{\textbf{Subject information of the human study.} M: male; F: female. Ages are in years.}
\label{tab:suppl_subjects}
\setlength{\tabcolsep}{5pt}
\small
\begin{tabular}{@{}ccc c ccc c ccc@{}}
\toprule
ID & Sex & Age & & ID & Sex & Age & & ID & Sex & Age \\
\cmidrule(r){1-3} \cmidrule(lr){5-7} \cmidrule(l){9-11}
1  & M & 25 & & 11 & F & 28 & & 21 & F & 28 \\
2  & M & 26 & & 12 & F & 28 & & 22 & M & 27 \\
3  & M & 25 & & 13 & F & 27 & & 23 & M & 28 \\
4  & M & 28 & & 14 & M & 28 & & 24 & M & 26 \\
5  & F & 28 & & 15 & F & 27 & & 25 & F & 28 \\
6  & M & 26 & & 16 & M & 28 & & 26 & M & 25 \\
7  & F & 24 & & 17 & M & 28 & & 27 & F & 24 \\
8  & F & 23 & & 18 & M & 26 & & 28 & M & 26 \\
9  & M & 26 & & 19 & M & 28 & & 29 & M & 24 \\
10 & M & 28 & & 20 & M & 25 & & 30 & F & 21 \\
\midrule
\multicolumn{11}{c}{Total: 30 subjects (19 M / 11 F); age $26.3$} \\
\bottomrule
\end{tabular}
\end{table}

\noindent\textbf{Randomization and Evaluation Criteria.}
Within every trial, candidate videos are anonymized (\texttt{model1}--\texttt{model4} or \texttt{model1}--\texttt{model3}), played synchronously in loops, and shuffled independently per case and per participant to eliminate positional bias.
Participants select the single best video on task-specific fine-grained criteria (\cref{tab:human}):
\begin{itemize}
    \item \emph{Force Intervention:} \textbf{Direction adherence} (moving the outlined target object following the ongoing motion and the 3D arrow), \textbf{Physical plausibility} (realistic gravity, sliding friction, stopping, and collisions), \textbf{Object integrity} (preserving object shape, size, and count without melting, vanishing, or duplication), \textbf{Visual quality} (sharpness and absence of flicker), and \textbf{Overall} preference.
    \item \emph{Counterfactual Removal:} \textbf{Counterfactual reasoning} (plausible knock-on physical effects such as unsupported falling or unobstructed motion while leaving independent objects unaffected), \textbf{Scene inpainting} (consistent lighting, shadows, and background completion in vacated regions), \textbf{Visual quality}, and \textbf{Overall} preference.
    \item \emph{Video Reposing:} \textbf{Motion consistency} (preserving exact object paths, speeds, and contact timing from the source clip), \textbf{Scene inpainting} (plausible synthesis of newly revealed background regions), \textbf{Visual quality} (sharpness without stretching or warping), and \textbf{Overall} preference.
\end{itemize}
Selection shares for each criterion are computed directly from aggregated valid responses ($750$, $450$, and $450$ per criterion for Parts~1, 2, and~3, respectively).
The human study interfaces are shown in \cref{suppl_fig:C_human_study_pt1,suppl_fig:C_human_study_pt2,suppl_fig:C_human_study_pt3}.

\clearpage\onecolumn\twocolumn

\section{Additional Results}
\label{suppl:exp}

\subsection{Force Intervention Prediction}
\label{supp:results_force}

\noindent\textbf{Additional Trajectory and Kinematic Metrics.}
To complement the evaluations in \cref{tab:wan_dynamics}(a) of the main paper, we report five fine-grained trajectory and kinematic metrics on the synthetic force intervention benchmark (\cref{tab:suppl_force_additional}).
Following the SAM\,2 tracking notation in \cref{suppl:bench}, for each evaluated object $k$ at frame $t \in \{0, \dots, T-1\}$ in an $81$-frame video of pixel height $H$, let $v_{k,t}, \hat{v}_{k,t} \in \{0,1\}$ denote the ground-truth and predicted binary visibility indicators, and let $\mathbf{p}_{k,t}, \hat{\mathbf{p}}_{k,t} \in \mathbb{R}^2$ denote the ground-truth and predicted 2D mask centroids (in pixels):
\begin{itemize}
    \item \textbf{Visibility Mismatch (\texttt{Vis.\ Mismatch}, $\downarrow$):} Computed over the post-intervention window $\mathcal{T} = \{t_0, \dots, T-1\}$ as
    \begin{equation}
      \operatorname{VM}_k = \frac{1}{|\mathcal{T}|}\sum_{t \in \mathcal{T}} \mathbb{I}\!\left[v_{k,t} \neq \hat{v}_{k,t}\right],
      \label{eq:suppl_vis_mismatch}
    \end{equation}
    where $\mathbb{I}[\cdot]$ is the indicator function. $\operatorname{VM}_k$ measures the fraction of post-onset frames where predicted and ground-truth object presence disagree, isolating premature object disappearance ($v_{k,t}=1, \hat{v}_{k,t}=0$) and false persistence after ground-truth scene exit ($v_{k,t}=0, \hat{v}_{k,t}=1$). We report $\operatorname{VM}$ on both perturbed \textbf{target} objects and across \textbf{all} evaluated objects.
    \item \textbf{Final Displacement Error (\texttt{FDE}, $\downarrow$):} Let $\mathcal{T}_{\text{vis}} = \{t : v_{k,t}=1 \land \hat{v}_{k,t}=1\}$ denote mutually visible frames and $t_k^\star = \max \mathcal{T}_{\text{vis}}$ be the final mutually visible frame. Normalized by image height $H$,
    \begin{equation}
      \operatorname{FDE}_k = \frac{\|\hat{\mathbf{p}}_{k,t_k^\star} - \mathbf{p}_{k,t_k^\star}\|_2}{H},
      \label{eq:suppl_fde}
    \end{equation}
    which evaluates terminal resting or exit-position accuracy at the end of the rollout.
    \item \textbf{Speed Profile $L_1$ Error (\texttt{Speed-$L_1$}, $\downarrow$):} Let $s_{k,t} = \|\mathbf{p}_{k,t+1} - \mathbf{p}_{k,t}\|_2 / H$ and $\hat{s}_{k,t} = \|\hat{\mathbf{p}}_{k,t+1} - \hat{\mathbf{p}}_{k,t}\|_2 / H$ denote height-normalized per-frame centroid speeds. Over mutually visible consecutive transitions $\mathcal{S}_k = \{t : v_{k,t}=v_{k,t+1}=\hat{v}_{k,t}=\hat{v}_{k,t+1}=1\}$,
    \begin{equation}
      \operatorname{Speed\text{-}L_1}_{,k} = \frac{1}{|\mathcal{S}_k|}\sum_{t \in \mathcal{S}_k} \big|\hat{s}_{k,t} - s_{k,t}\big|,
      \label{eq:suppl_speed_l1}
    \end{equation}
    penalizing velocity and acceleration/deceleration mismatches even when spatial paths roughly align.
    \item \textbf{Stop-Frame Error (\texttt{Stop Err.}, $\downarrow$):} Given a rest-speed threshold $\tau_{\text{stop}} = 0.002$ (in image heights per frame), an object's stopping frame $t_k^{\text{stop}}$ within the evaluation window is defined as the earliest frame index after which its speed never again exceeds $\tau_{\text{stop}}$ (i.e., $1 + \max\{t : s_{k,t} > \tau_{\text{stop}}\}$, or $0$ if its speed never exceeds $\tau_{\text{stop}}$). We compute the absolute settling-time discrepancy in frames:
    \begin{equation}
      \operatorname{StopErr}_k = \big|\hat{t}_k^{\text{stop}} - t_k^{\text{stop}}\big|,
      \label{eq:suppl_stop_err}
    \end{equation}
\end{itemize}
where $\hat{t}_k^{\text{stop}}$ is the predicted stopping frame.

\begin{table}[t]
\centering
\caption{\textbf{Additional trajectory and kinematic evaluation on force intervention prediction.} Evaluated over 81-frame synthetic benchmark clips ($n=218$). \textbf{Target} denotes the directly perturbed objects and \textbf{all} denotes all evaluated objects in each scene. Best and second-best results are highlighted.}
\label{tab:suppl_force_additional}
\setlength{\tabcolsep}{3pt}
\resizebox{\linewidth}{!}{%
\begin{tabular}{@{}l ccccc@{}}
\toprule
Method & \makecell{Vis. Mismatch\\(target) $\downarrow$} & \makecell{Vis. Mismatch\\(all) $\downarrow$} & \makecell{FDE\\(target) $\downarrow$} & \makecell{Speed-$L_1$\\(target) $\downarrow$} & \makecell{Stop Err.\\(target) $\downarrow$} \\
\midrule
Force Prompting & 0.2654 & 0.1345 & 0.5040 & 0.0110 & \cellcolor{wdsecond}23.75 \\
StreamForce & \cellcolor{wdsecond}0.2650 & \cellcolor{wdsecond}0.1278 & 0.5187 & 0.0107 & 35.99 \\
PhyCo & 0.2779 & 0.1544 & 0.5434 & \cellcolor{wdsecond}0.0095 & 24.59 \\
VACE & 0.2947 & 0.1801 & \cellcolor{wdsecond}0.4716 & 0.0111 & 26.01 \\
\textbf{Ours} & \cellcolor{wdbest}\textbf{0.1980} & \cellcolor{wdbest}\textbf{0.1265} & \cellcolor{wdbest}\textbf{0.3866} & \cellcolor{wdbest}\textbf{0.0082} & \cellcolor{wdbest}\textbf{18.74} \\
\bottomrule
\end{tabular}%
}
\end{table}

As shown in \cref{tab:suppl_force_additional}, our model achieves the best performance across all five metrics on force intervention prediction.
Specifically, our method substantially reduces post-onset target visibility mismatch to \textbf{0.1980} (vs.\ $0.2650$ for StreamForce and $0.2654$ for Force Prompting), confirming stronger object permanence under large impulsive accelerations.
On terminal and kinematic fidelity, our model lowers target FDE to \textbf{0.3866} (vs.\ $0.4716$ for VACE and $0.5040$--$0.5434$ for force baselines), achieves the lowest velocity profile error (\textbf{0.0082} Speed-$L_1$), and reduces stop-frame error to \textbf{18.74} frames (vs.\ $23.75$ for Force Prompting and $35.99$ for StreamForce), demonstrating more faithful force transfer and frictional deceleration.

\begin{figure*}[t!]
  \centering
\includegraphics[width=\textwidth]{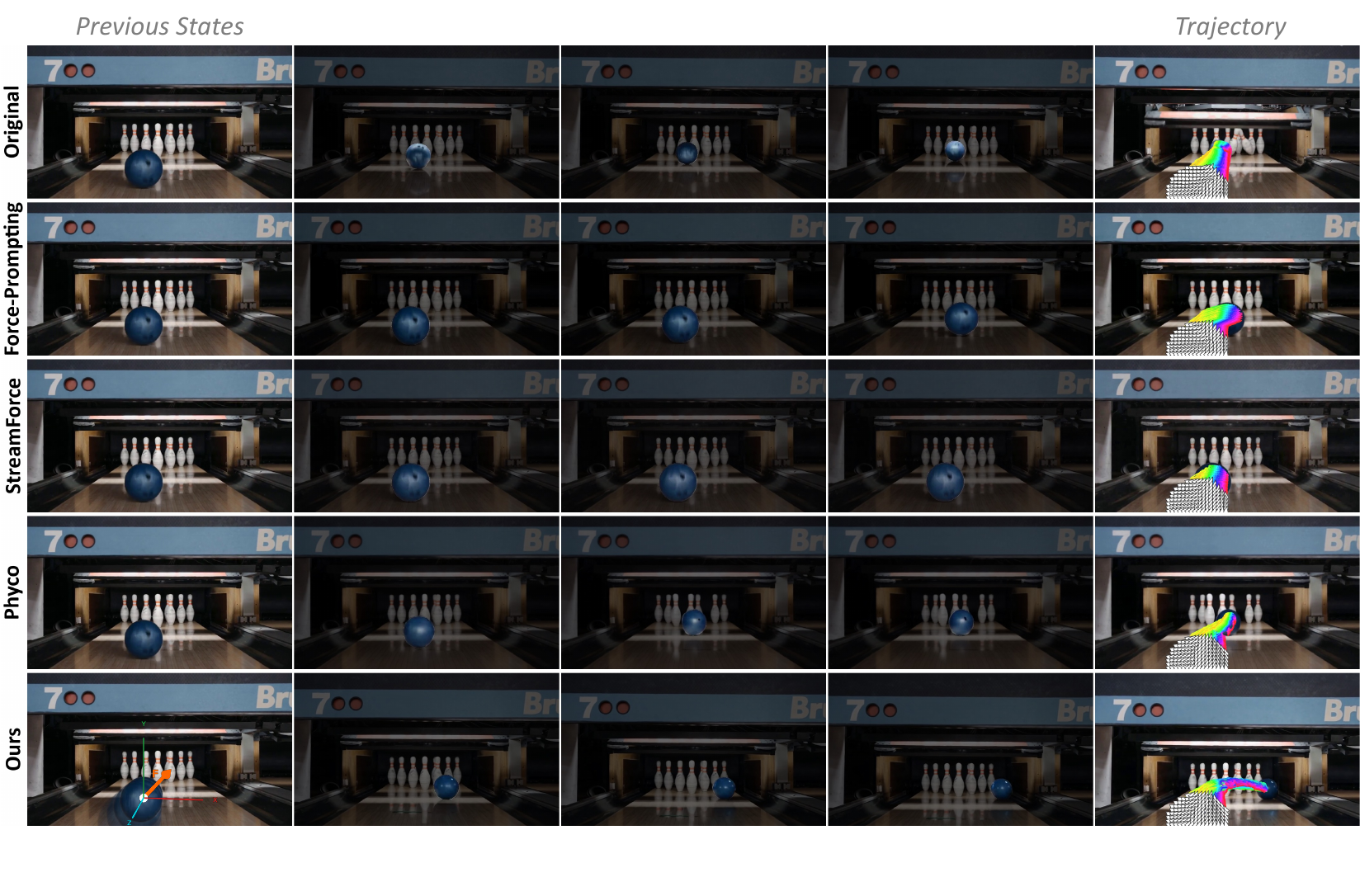}
  \caption{\textbf{Example $1$ of Force Intervention Prediction.} Object trajectory starts are denoted with triangles $\textcolor{black}{\triangleleft}$. The force signal is shown in the last row.}
  \label{suppl_fig:D_force1}
\end{figure*}

\begin{figure*}[t!]
  \centering
\includegraphics[width=0.9\textwidth]{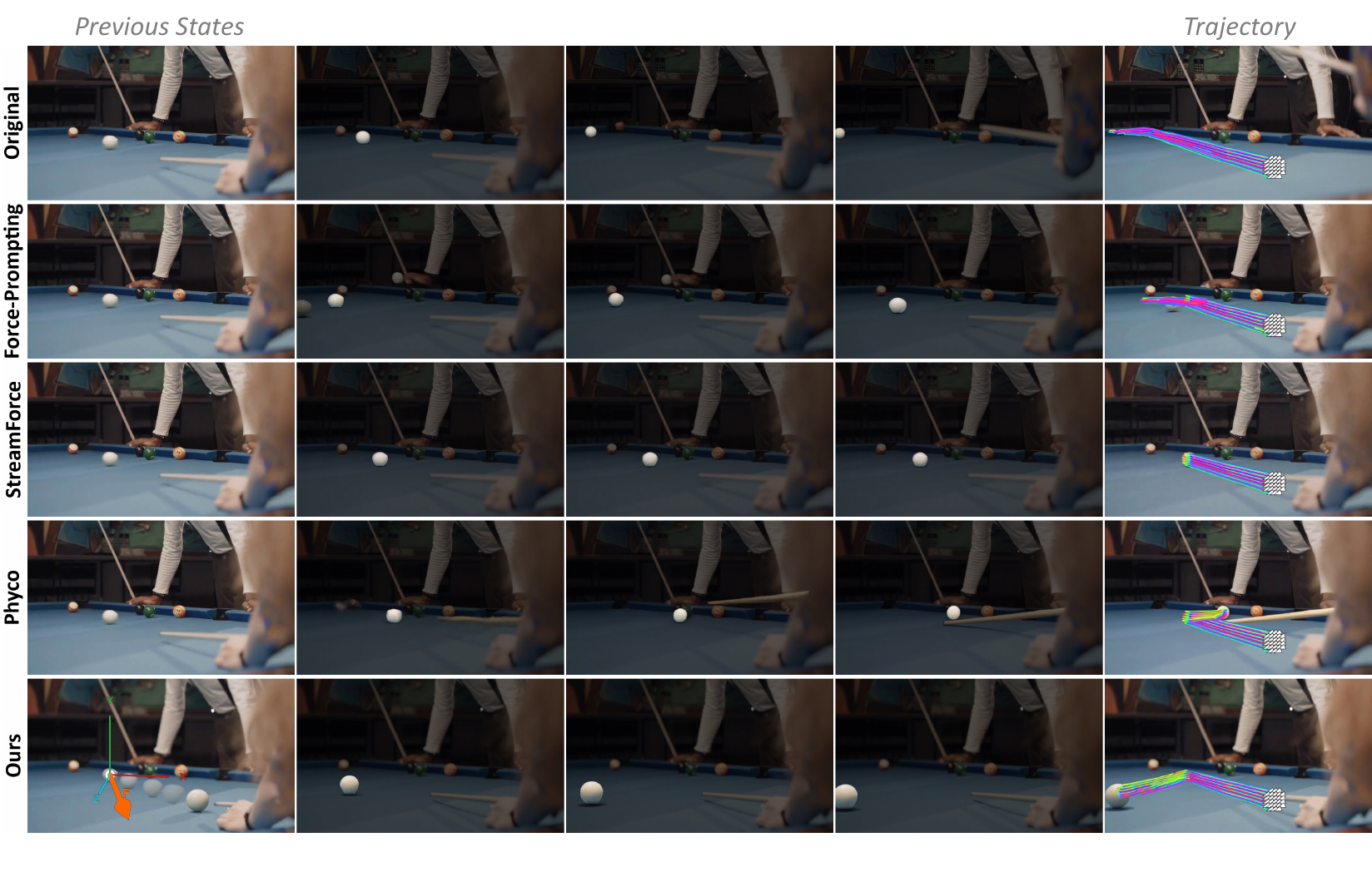}
  \caption{\textbf{Example $2$ of Force Intervention Prediction.} Object trajectory starts are denoted with triangles $\textcolor{black}{\triangleleft}$. The force signal is shown in the last row.}
  \label{suppl_fig:D_force_2}
\end{figure*}

\begin{figure*}[t!]
  \centering
\includegraphics[width=0.9\textwidth]{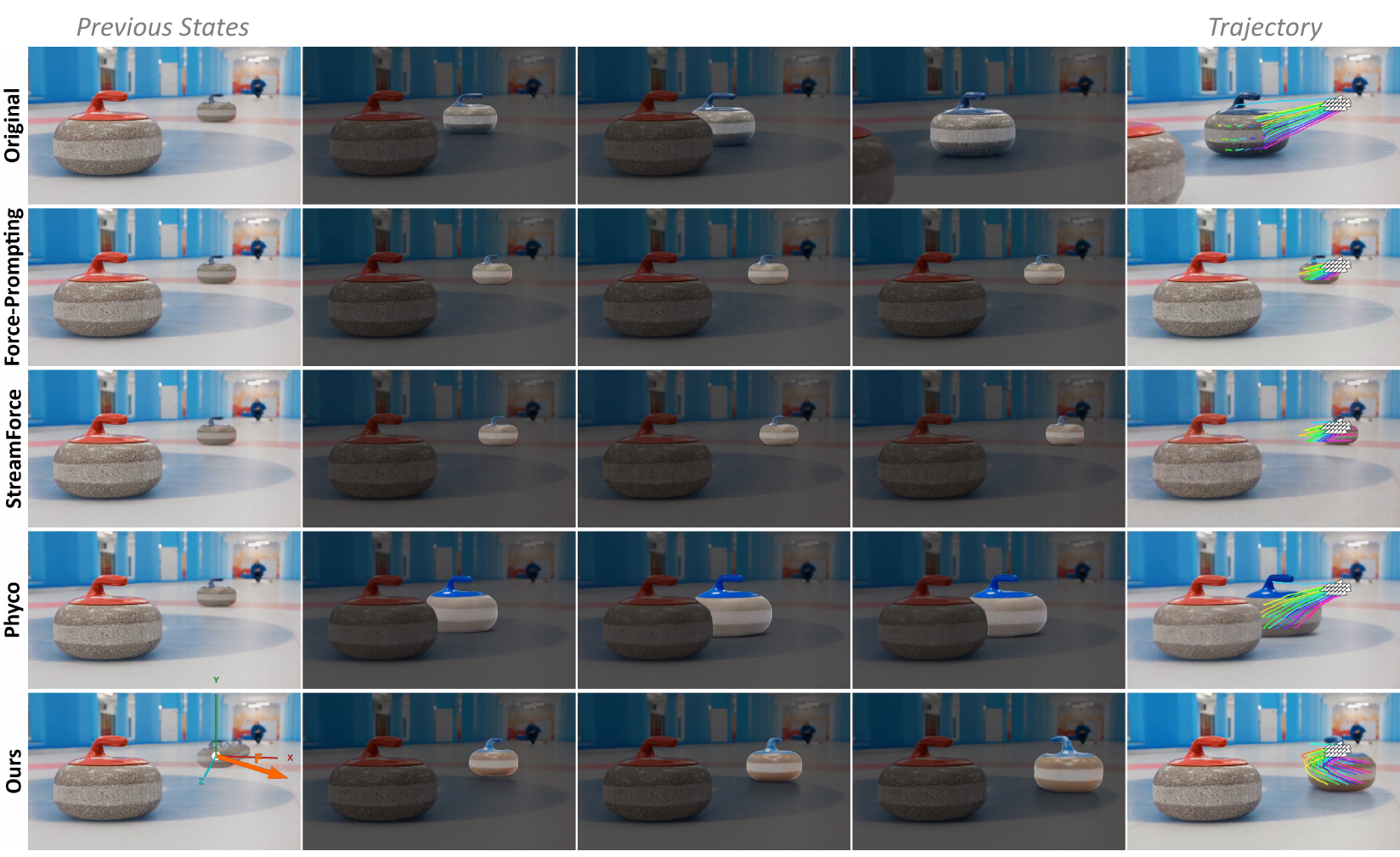}
  \caption{\textbf{Example $3$ of Force Intervention Prediction.} Object trajectory starts are denoted with triangles $\textcolor{black}{\triangleleft}$. The force signal is shown in the last row.}
  \label{suppl_fig:D_force_3}
\end{figure*}

\begin{figure*}[t!]
  \centering
\includegraphics[width=\textwidth]{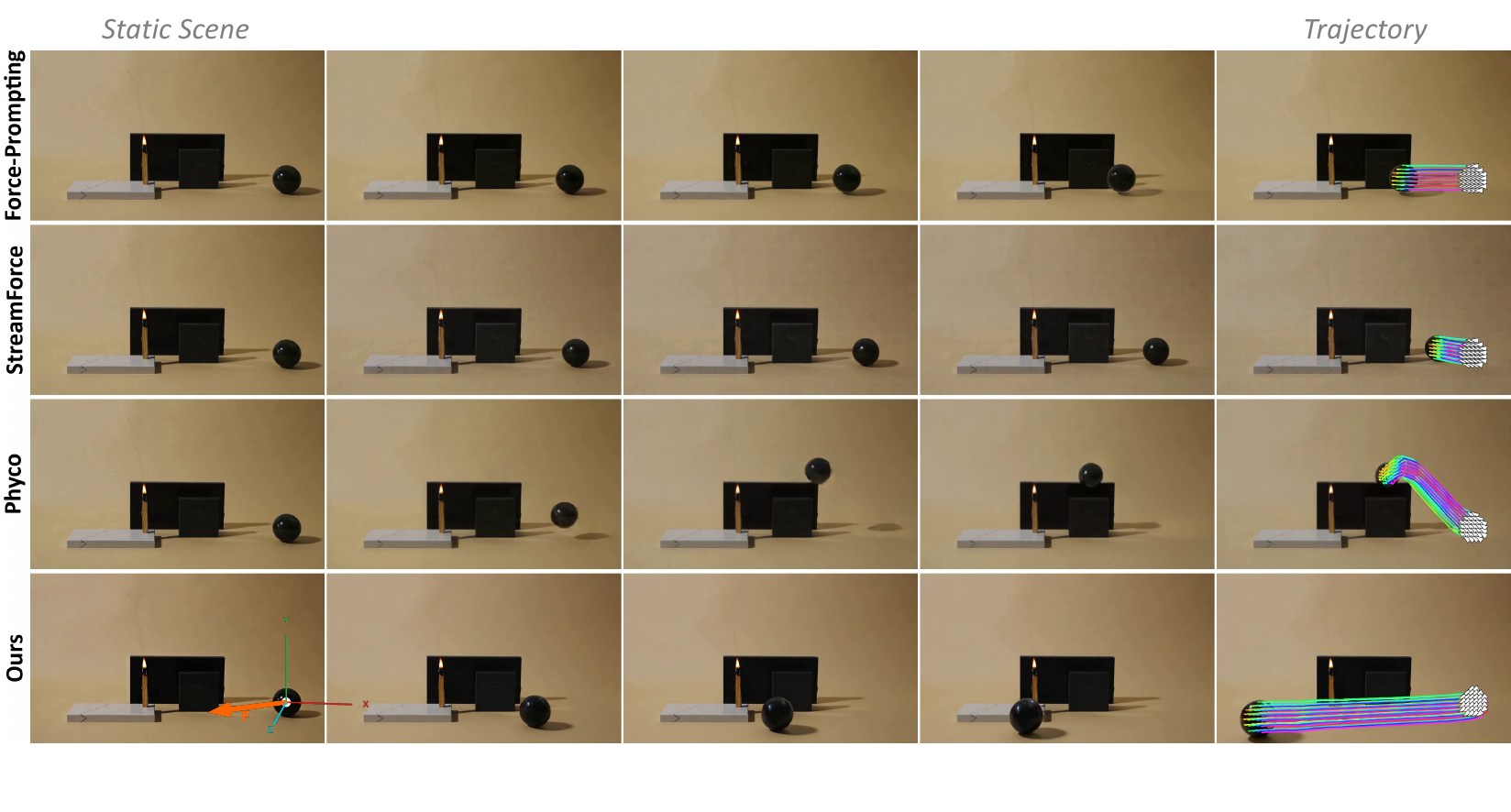}
  \caption{\textbf{Example $4$ of Force Intervention Prediction: Comparison under Image Condition.} We further provide image conditioned force prediction results with baselines for fair comparison. Object trajectory starts are denoted with triangles $\textcolor{black}{\triangleleft}$. The force signal is shown in the last row.}
  \label{suppl_fig:D_force_4}
\end{figure*}

\begin{figure*}[t!]
  \centering
\includegraphics[width=0.9\textwidth]{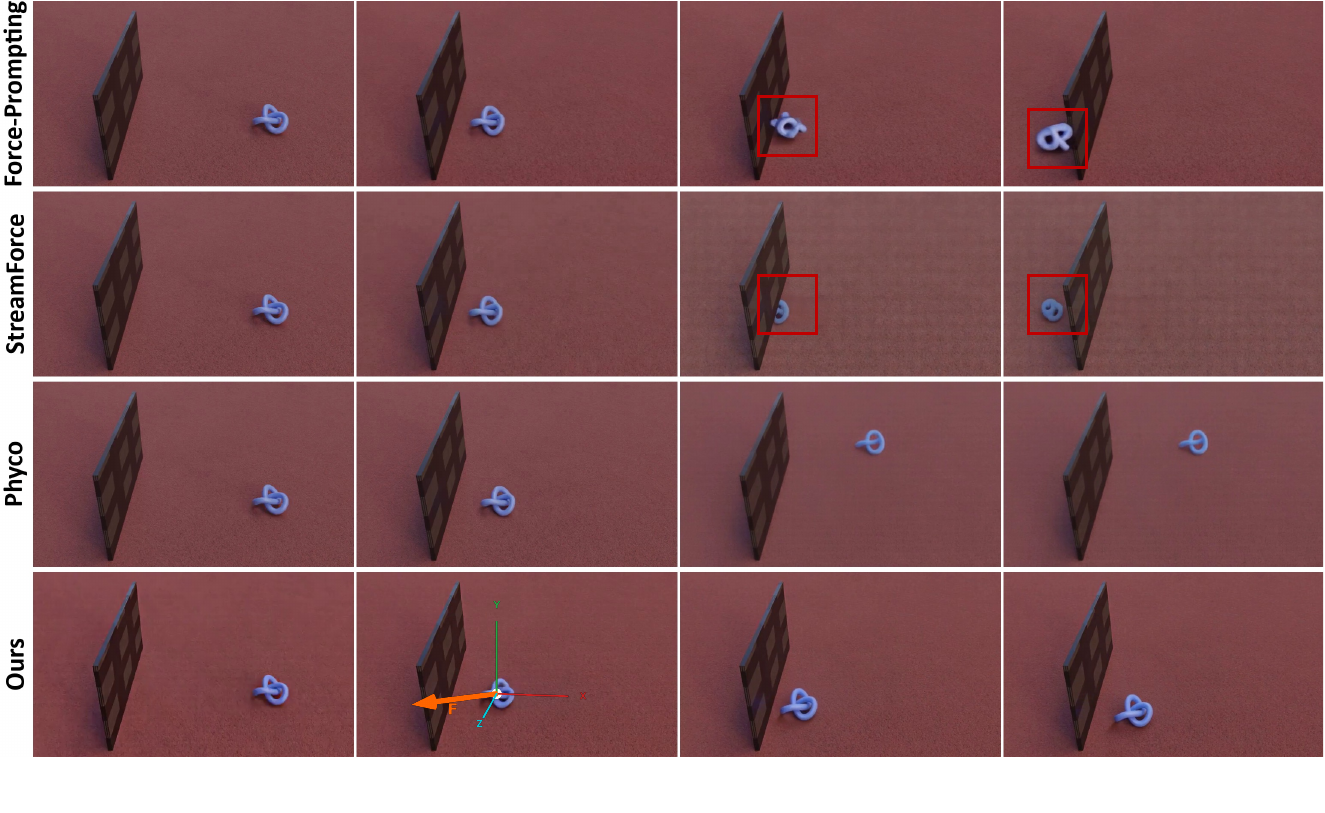}
  \caption{\textbf{Example $5$ of Force Intervention Prediction: Physical Realism.} When applied with a force towards the solid wall, other methods either produce unrealistic penetration or move the object in the wrong direction, while \textbf{UATU} generates a gentle bouncing back effect.}
  \label{suppl_fig:D_force_real}
\end{figure*}

\begin{figure*}[t!]
  \centering
\includegraphics[width=\textwidth]{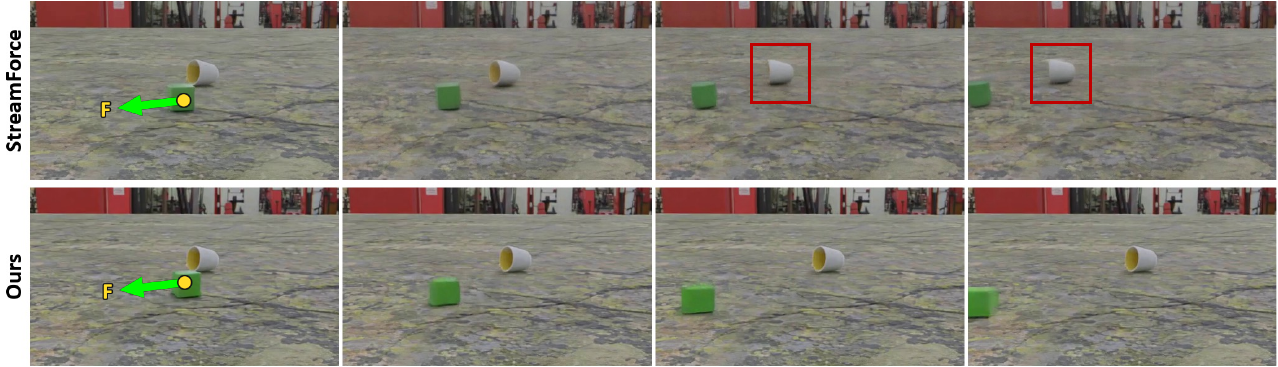}
  \caption{\textbf{Example $6$ of Force Intervention Prediction: Force Localization.} When the intervened object stays adjacent to other objects in the scene, StreamForce is prone to produce synchronous motion while our model perturbs only the desired object.}
  \label{suppl_fig:D_force_localization}
\end{figure*}

\begin{figure*}[t!]
  \centering
\includegraphics[width=0.9\textwidth]{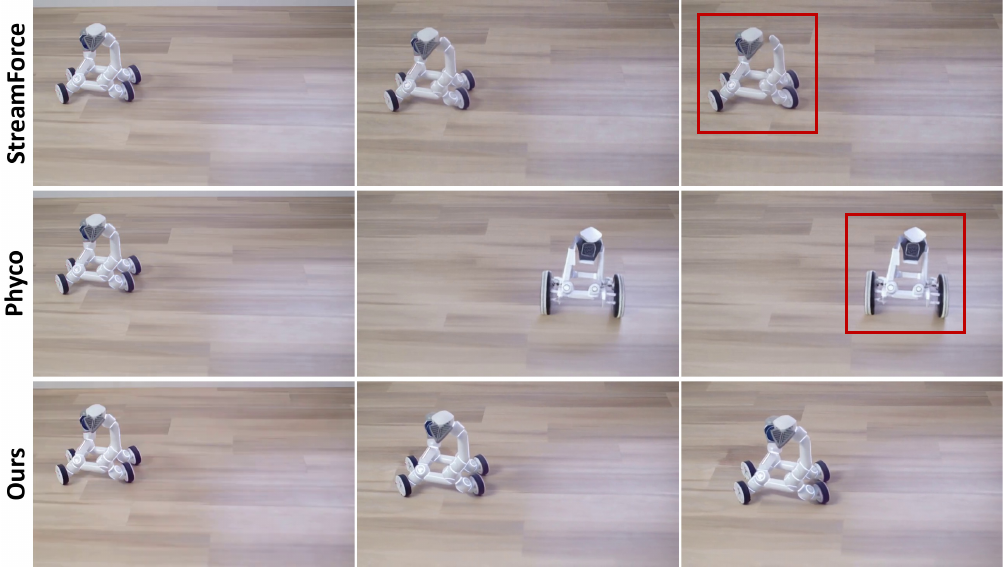}
  \caption{\textbf{Example $7$ of Force Intervention Prediction: Shape Preservation.} Under an applied force, StreamForce moves only individual parts of the articulated four-wheeled toy vehicle, while PhyCo deforms its geometry. Our model preserves the vehicle's shape and maintains coherent motion across its parts.}
  \label{suppl_fig:D_force_shape1}
\end{figure*}

\begin{figure*}[t!]
  \centering
\includegraphics[width=0.9\textwidth]{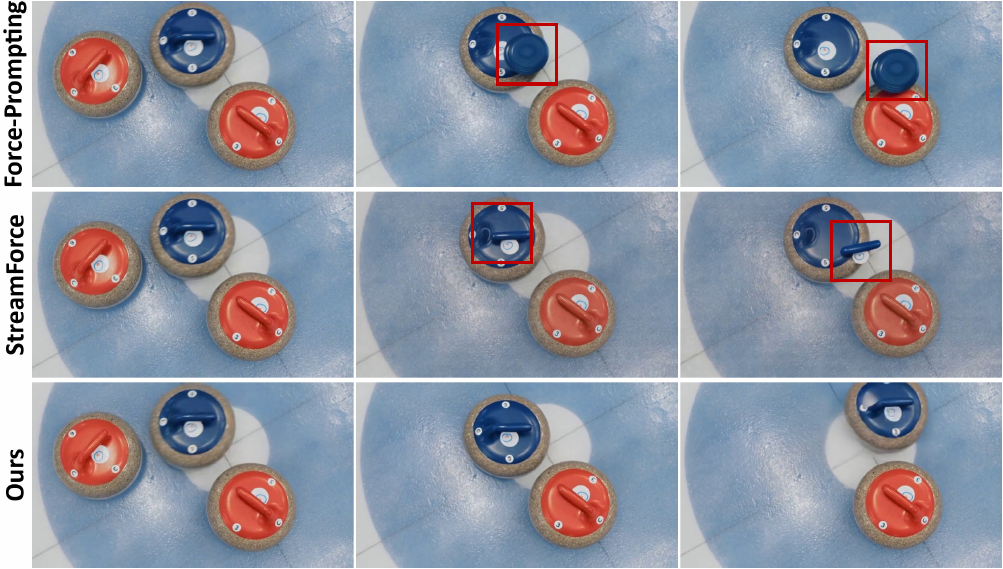}
  \caption{\textbf{Example $8$ of Force Intervention Prediction: Shape Preservation.} In a top-down view of curling stones, both Force-Prompting and StreamForce distort the stone's shape during force-conditioned motion.}
  \label{suppl_fig:D_force_shape2}
\end{figure*}

\noindent\textbf{Additional Qualitative Results.}
First, we expand the qualitative comparisons abstracted in \cref{fig:force} of the main paper with full baseline rollouts (\cref{suppl_fig:D_force1,suppl_fig:D_force_2,suppl_fig:D_force_3}).
We further highlight some key capabilities of our model from complementary aspects:
\begin{itemize}
    \item \textbf{Single-Image (I2V) Comparison (\cref{suppl_fig:D_force_4}):} To evaluate under the exact static-scene setting without an observed motion prefix ($t_0 = 1$), we condition our model on a single initial frame alongside I2V force baselines. Our model translates the leftward force into coherent long-range planar sliding, whereas Force Prompting and StreamForce barely displace the object and PhyCo launches it along an implausible upward arc.
    \item \textbf{Physical Realism (\cref{suppl_fig:D_force_real}):} When a force pushes an object directly toward a solid wall, Force Prompting and StreamForce penetrate through the obstacle and PhyCo drifts in the wrong direction; in contrast, our model respects scene geometry, colliding with the wall and gently rebounding to rest against its base.
    \item \textbf{Shape Preservation (\cref{suppl_fig:D_force_shape1,suppl_fig:D_force_shape2}):} Across non-convex articulated objects (e.g., a four-wheeled toy vehicle) and multi-stone scenes, our model preserves rigid geometry and fine structural details throughout motion, avoiding the severe shape morphing, structural blurring, and ghost artifacts.
    \item \textbf{Force Localization (\cref{suppl_fig:D_force_localization}):} When the forced object sits adjacent to other objects in the scene, StreamForce induces spurious phantom motion on nearby unforced objects, whereas our spatially localized 3D force representation perturbs only the intended target while keeping surrounding objects stationary.
\end{itemize}

\subsection{Counterfactual Object Removal}

\label{supp:results_counterfactual}

\noindent\textbf{Additional Trajectory and Kinematic Metrics.}
We evaluate the same five metrics (\cref{eq:suppl_vis_mismatch,eq:suppl_fde,eq:suppl_speed_l1,eq:suppl_stop_err}) on the synthetic counterfactual object-removal benchmark in \cref{tab:suppl_counterfactual_additional}.
Because counterfactual removal takes effect from the start of generation following the conditioned initial frame $t=0$, all five metrics are computed uniformly over the full rollout window $\mathcal{T} = \{0, \dots, T-1\}$.
Here, \textbf{target} denotes surviving objects whose ground-truth trajectories causally diverge after removing the target obstacle or collider, while \textbf{all} denotes all non-removed scene objects.

\begin{table}[t]
\centering
\caption{\textbf{Additional trajectory and kinematic evaluation on counterfactual object removal.} Evaluated over 81-frame paired counterfactual benchmark clips. \textbf{Target} denotes surviving objects causally affected by the removal and \textbf{all} denotes all non-removed scene objects. Best and second-best results are highlighted.}
\label{tab:suppl_counterfactual_additional}
\setlength{\tabcolsep}{3.5pt}
\resizebox{\linewidth}{!}{%
\begin{tabular}{@{}l ccccc@{}}
\toprule
Method & \makecell{Vis. Mismatch\\(target) $\downarrow$} & \makecell{Vis. Mismatch\\(all) $\downarrow$} & \makecell{FDE\\(target) $\downarrow$} & \makecell{Speed-$L_1$\\(target) $\downarrow$} & \makecell{Stop Err.\\(target) $\downarrow$} \\
\midrule
VACE & 0.3548 & 0.3474 & \cellcolor{wdsecond}0.4421 & 0.0199 & 33.96 \\
VOID & \cellcolor{wdsecond}0.2497 & \cellcolor{wdsecond}0.2445 & 0.5213 & \cellcolor{wdsecond}0.0089 & \cellcolor{wdbest}18.45 \\
\textbf{Ours} & \cellcolor{wdbest}\textbf{0.1707} & \cellcolor{wdbest}\textbf{0.1695} & \cellcolor{wdbest}\textbf{0.2509} & \cellcolor{wdbest}\textbf{0.0083} & \cellcolor{wdsecond}\textbf{18.77} \\
\bottomrule
\end{tabular}%
}
\end{table}

As shown in \cref{tab:suppl_counterfactual_additional}, our method substantially outperforms VACE and VOID on visibility mismatch (\textbf{0.1707} on affected targets and \textbf{0.1695} across all objects, vs.\ $0.2497$/$0.2445$ for VOID and $0.3548$/$0.3474$ for VACE), avoiding collateral erasure or hallucinated disappearance of surviving objects.
Crucially, our model reduces affected-object FDE by nearly half to \textbf{0.2509} (compared with $0.4421$ for VACE and $0.5213$ for VOID) while achieving the lowest Speed-$L_1$ error (\textbf{0.0083}).
On Stop-Frame Error, our method (\textbf{18.77} frames) dramatically improves over VACE ($33.96$ frames) and closely matches VOID ($18.45$ frames).
Notably, VOID's low stop-frame discrepancy stems from replaying the unedited original motion (as reflected by its $-0.874$ Response Ratio in \cref{tab:wan_dynamics}(b)), in which objects come to rest at a plausible physical time, but at the \emph{wrong} resting position ($0.5213$ FDE); in contrast, our model accurately predicts both the new counterfactual endpoint and realistic settling timing.

\begin{figure*}[htbp]
  \centering
\includegraphics[width=0.9\textwidth]{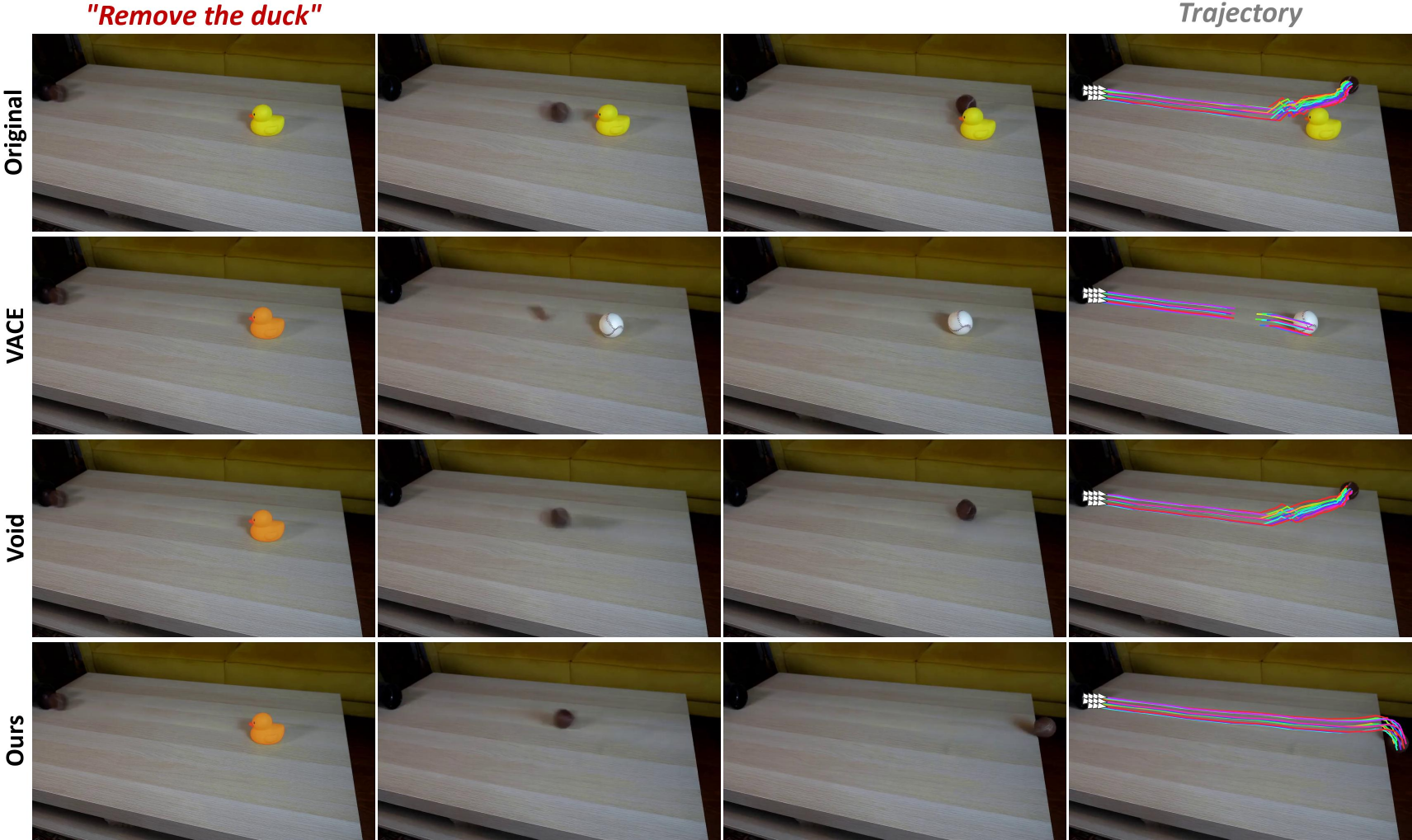}
  \caption{\textbf{Counterfactual Object Removal 1.} Object trajectory starts are denoted with triangles $\textcolor{black}{\triangleleft}$.}
  \label{suppl_fig:D_counterfactual_1}
\end{figure*}

\begin{figure*}[htbp]
  \centering
\includegraphics[width=0.9\textwidth]{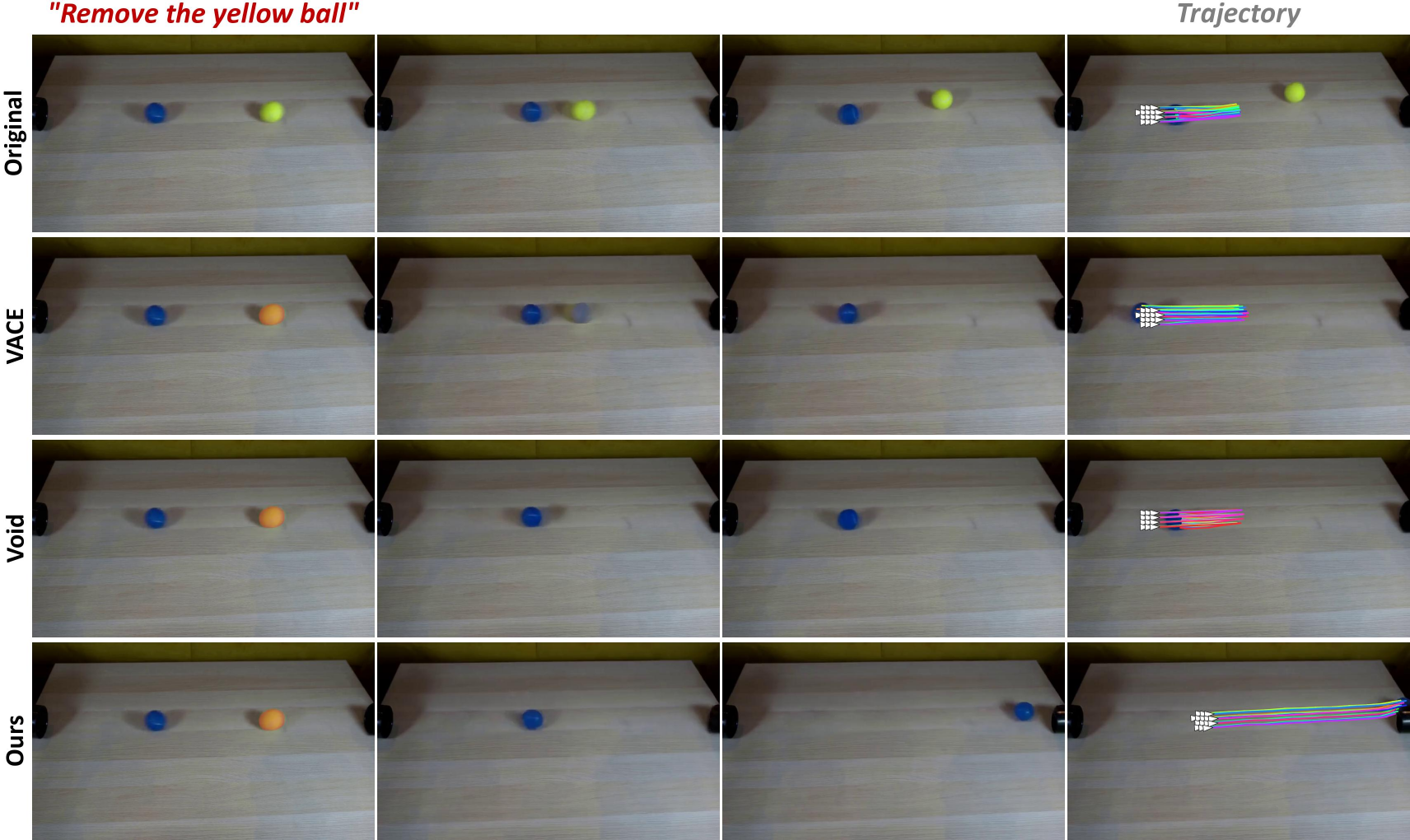}
  \caption{\textbf{Counterfactual Object Removal 2.} Object trajectory starts are denoted with triangles $\textcolor{black}{\triangleleft}$.}
  \label{suppl_fig:D_counterfactual_2}
\end{figure*}

\begin{figure*}[htbp]
  \centering
\includegraphics[width=0.9\textwidth]{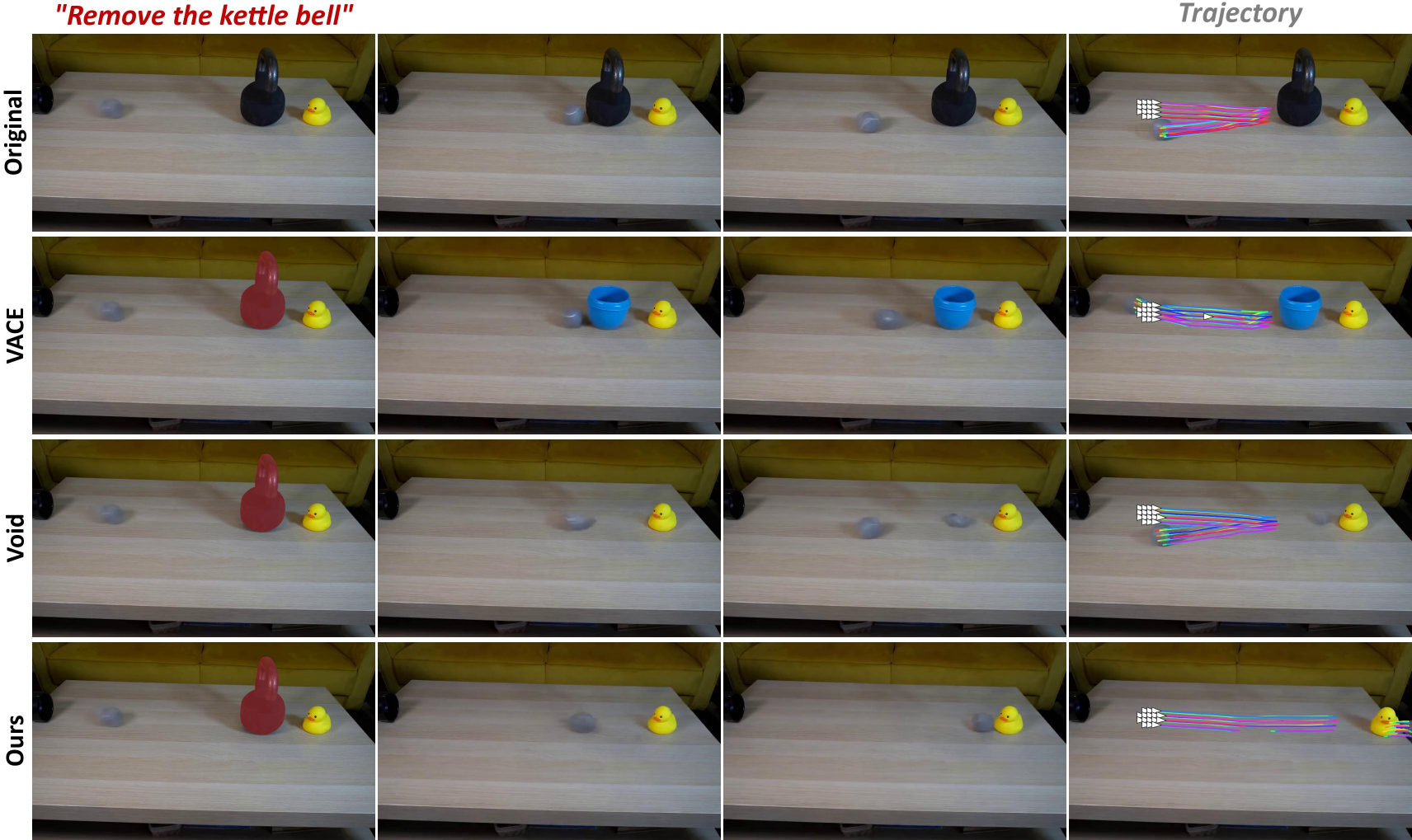}
  \caption{\textbf{Counterfactual Object Removal 3.} Object trajectory starts are denoted with triangles $\textcolor{black}{\triangleleft}$.}
  \label{suppl_fig:D_counterfactual_3}
\end{figure*}

\begin{figure*}[htbp]
  \centering
\includegraphics[width=\textwidth]{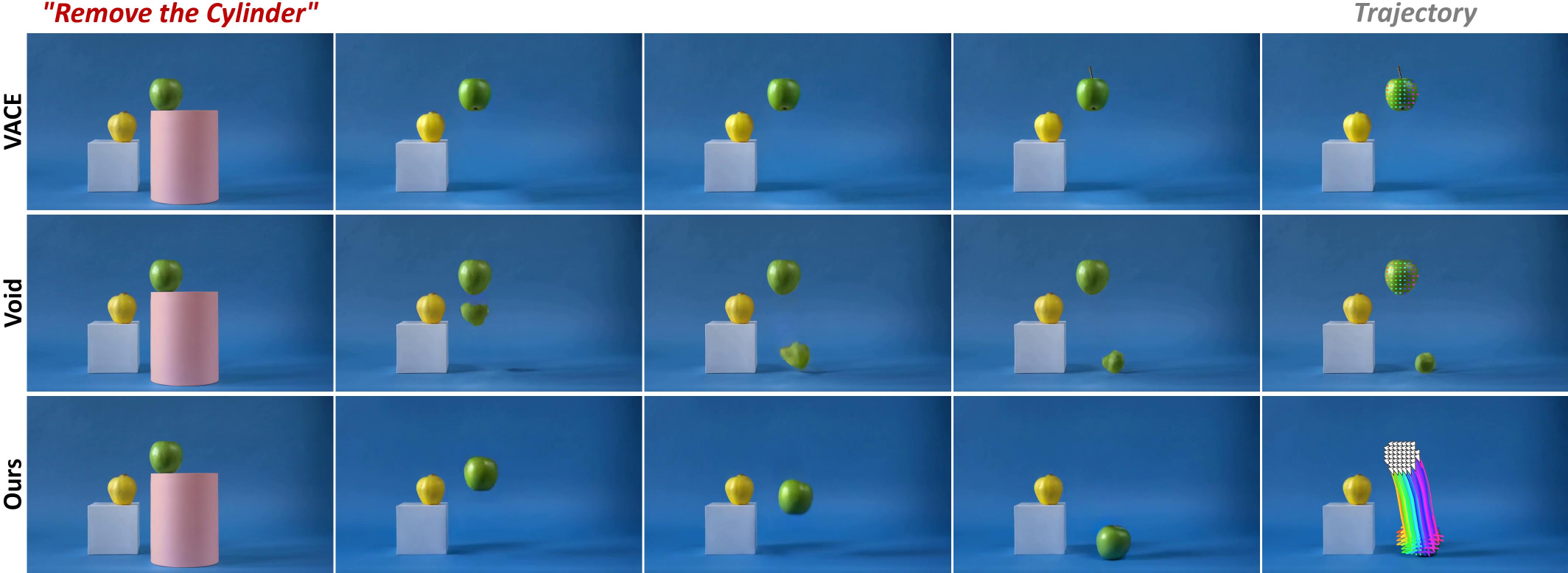}
  \caption{\textbf{Counterfactual Object Removal 4.} Object trajectory starts are denoted with triangles $\textcolor{black}{\triangleleft}$.}
  \label{suppl_fig:D_counterfactual_4}
\end{figure*}

\begin{figure*}[htbp]
  \centering
\includegraphics[width=\textwidth]{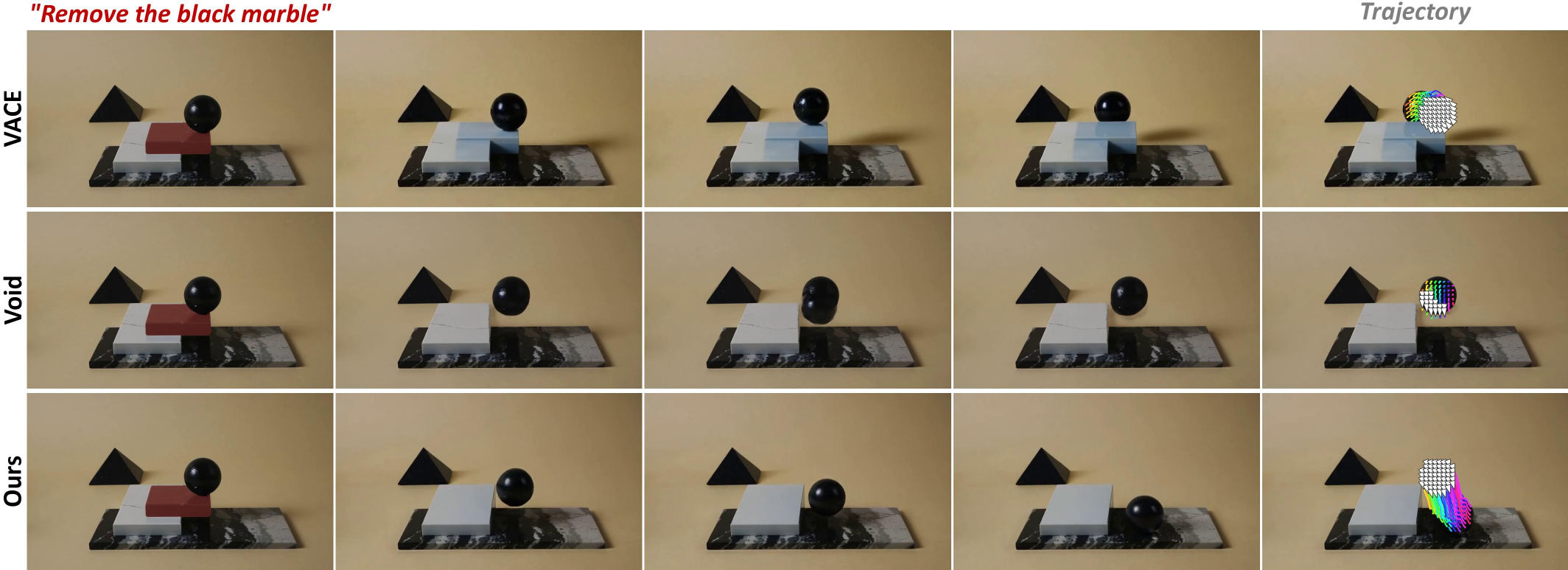}
  \caption{\textbf{Counterfactual Object Removal 5.} Object trajectory starts are denoted with triangles $\textcolor{black}{\triangleleft}$.}
  \label{suppl_fig:D_counterfactual_5}
\end{figure*}

\noindent\textbf{Additional Qualitative Results.}
More visualizations on counterfactual object removal are in \cref{suppl_fig:D_counterfactual_1,suppl_fig:D_counterfactual_2,suppl_fig:D_counterfactual_3,suppl_fig:D_counterfactual_4,suppl_fig:D_counterfactual_5}.

\subsection{Video Reposing}
\label{supp:results_reposing}

While the main paper (\cref{tab:reposing}) evaluates real-world Pexels video reposing under the standard camera transformation scale, we further stress-test viewpoint generalization under $1.5\times$ larger camera transformations in \cref{tab:suppl_vbench}.
Under these larger viewpoint shifts, our model still exhibits strong perceptual fidelity, temporal smoothness, and cross-frame consistency.

\begin{table}[t]
\centering
\caption{\textbf{Additional Evaluation of Dynamic Video Reposing.} We evaluate $256$ reposed videos from the same $32$ real-world Pexels scenes used in the main paper, with viewpoint transformation magnitudes scaled by $1.5\times$. Best and second-best results are highlighted.}
\label{tab:suppl_vbench}
\setlength{\tabcolsep}{3pt}
\resizebox{\linewidth}{!}{%
\begin{tabular}{@{}l ccccc@{}}
\toprule
Method & \makecell{Imaging\\Qual. $\uparrow$} & \makecell{Motion\\Smooth. $\uparrow$} & \makecell{Subj.\\Consist. $\uparrow$} & \makecell{Backgr.\\Consist. $\uparrow$} & \makecell{Aesthetic\\Qual. $\uparrow$} \\
\midrule
ReCamMaster & 0.550 & \cellcolor{wdsecond}0.992 & \cellcolor{wdsecond}0.911 & 0.925 & \cellcolor{wdbest}0.463 \\
ReDirector & \cellcolor{wdsecond}0.564 & 0.991 & 0.888 & 0.926 & 0.456 \\
GCD & 0.426 & 0.987 & 0.849 & \cellcolor{wdsecond}0.929 & 0.381 \\
\textbf{Ours} & \cellcolor{wdbest}\textbf{0.614} & \cellcolor{wdbest}\textbf{0.995} & \cellcolor{wdbest}\textbf{0.941} & \cellcolor{wdbest}\textbf{0.955} & \cellcolor{wdsecond}\textbf{0.460} \\
\bottomrule
\end{tabular}%
}
\end{table}

\begin{table}[t]
\centering
\caption{\textbf{Ablations on Reposing Training Design.} We evaluate temporal RoPE alignment and MSA supervision using motion metrics on the synthetic benchmark and VBench perceptual metrics on Pexels videos.}
\label{tab:suppl_reposing}
\setlength{\tabcolsep}{3pt}
\resizebox{\linewidth}{!}{%
\begin{tabular}{@{}l cccc ccc@{}}
\toprule
\multirow{2}{*}{\textbf{Reposing Designs}} & \multicolumn{4}{c}{Synthetic Benchmark} & \multicolumn{3}{c}{Pexels (VBench)} \\
\cmidrule(lr){2-5} \cmidrule(lr){6-8}
 & \makecell{ ATE $\downarrow$} & \makecell{ FDE $\downarrow$} & \makecell{ Velocity error $\downarrow$} & \makecell{ Mask IoU$\uparrow$} & \makecell{Imaging\\Qual. $\uparrow$} & \makecell{Motion\\Smooth. $\uparrow$} & \makecell{Subj.\\Consist. $\uparrow$} \\
\midrule
Sequential RoPE & 0.297 & 0.430 & \cellcolor{wdbest}0.085 & 0.110 & 0.620 & 0.994 & 0.943 \\
Shared RoPE & 0.277 & 0.416 & 0.093 & 0.114 & 0.621 & 0.994 & 0.946 \\
w/ MSA supervision & \cellcolor{wdbest}\textbf{0.261}  & \cellcolor{wdbest}\textbf{0.372} & \textbf{0.087} & \cellcolor{wdbest}\textbf{0.154} & \cellcolor{wdbest}\textbf{0.633} & \cellcolor{wdbest}\textbf{0.995} & \cellcolor{wdbest}\textbf{0.947} \\
\bottomrule
\end{tabular}%
}
\end{table}

We further ablate key design choices for direct reposing.
We utilize both the synthetic reposing benchmark and VBench metrics to evaluate design choices.

On synthetic benchmark, we evaluate reposing variants against ground-truth renderings of the same scene at the requested target viewpoint. 
We use SAM\,2 to identify objects in the generated videos and match them to ground-truth objects based on their initial location, size, and color.
We evaluate moving objects identified from ground-truth and report penalized average trajectory error (ATE), final displacement error (FDE), velocity-vector error, and mask IoU. 
Trajectories are defined by mask centroids, with spatial errors normalized by image height and velocities expressed in image heights per second. 
ATE assigns an image-diagonal penalty when a predicted mask is absent on a ground-truth-visible frame; FDE applies the same rule at the last ground-truth-visible frame. 
Velocity error uses adjacent frames with valid masks in both videos, while IoU averages framewise overlap wherever either mask is present. 
As shown in \cref{tab:suppl_reposing}, with both shared RoPE and MSA supervision, our model achieves the best results on 6 of 7 metrics.

\end{document}